%% file: tech_report.tex
\documentclass[10pt]{article}
\usepackage[T1]{fontenc}%
\usepackage[margin=1in]{geometry}
\usepackage{amsmath,amssymb,amsthm,mathtools}
\usepackage{xcolor}
\usepackage{tikz}
\usetikzlibrary{positioning,arrows.meta,fit,backgrounds}
\usepackage{algorithm}
\usepackage{algpseudocode}
\usepackage{booktabs}
\usepackage{graphicx}
\usepackage{enumitem}
\usepackage{color}
\usepackage{comment}
\usepackage{hyperref}

\newtheorem{theorem}{Theorem}
\newtheorem{lemma}{Lemma}
\newtheorem{proposition}{Proposition}
\newtheorem{corollary}{Corollary}
\theoremstyle{definition}
\newtheorem{assumption}{Assumption}

\theoremstyle{remark}
\newtheorem{remark}{Remark}
\DeclareMathOperator*{\argmin}{arg\,min}
\newcommand{\E}{\mathbb{E}}
\newcommand{\R}{\mathbb{R}}
\newcommand{\cS}{\mathcal{S}}
\newcommand{\cT}{\mathcal{T}}
\newcommand{\cL}{\mathcal{L}}
\newcommand{\cG}{\mathcal{G}}
\newcommand{\cP}{\mathcal{P}}
\newcommand{\cN}{\mathcal{N}}
\newcommand{\thS}{\theta^{\cS}}

\title{DBOD: Drift-Budgeted Source-Free Few-Shot Object Detection\\[0.5em]\large Technical report}
\author{Duc Thanh Nguyen\\School of Information Technology, Deakin University}
\date{}

\newif\ifcvpr\cvprfalse%
\newif\ifsupp\suppfalse%
\begin{document}
\maketitle

\input{dbod_abstract}
\input{1_intro}
\input{2_related_work}

\input{body}

\bibliographystyle{ieeetr}
\bibliography{refs}

\clearpage
\appendix
\pdfbookmark[0]{Appendix}{appendix}
\begin{center}{\LARGE\bfseries Appendix}\end{center}
\vspace{0.5em}
\input{app_theory}

\input{app_results}

\end{document}

%% file: dbod_abstract.tex
\begin{abstract}
This paper studies \textit{source-free few-shot object detection}: extending a pre-trained object detector to new
object classes from a handful of examples, while its pre-training data can no longer be accessed. Fine-tuning on the
few new examples can erode what the detector has learnt about the old classes, and this loss cannot be measured
directly from the new data. We establish a theoretical framework that makes the trade-off between forgetting the old
classes and learning the new ones explicit and controllable. We show that, with sigmoid classifiers, the
increase in the old-class risk is bounded by the drift of the old-class outputs on the new images, which can be
measured without the old data, plus a source--target discrepancy term. We then propose \textbf{DBOD}, which learns the
new classes under a user-chosen budget on this drift. DBOD starts from the released detector as it is, with no
change to its pre-training. It uses a contrastive guidance loss, built on a frozen
self-supervised encoder, to shape the features of the new classes. Experiments with two widely used detectors, YOLO11 and Deformable DETR, on PASCAL VOC and COCO show that, compared
at equal base-class average precision, DBOD matches or improves on Learning without Forgetting (LwF), a standard baseline, and is
competitive with Incremental-DETR, a method designed for DETR.
The code and pre-trained models can be found at: \url{https://github.com/dtnguyen0304/DBOD}.
\end{abstract}

%% file: 1_intro.tex
\section{Introduction}
\label{sec:intro}

\paragraph{Context and aims.}
Extending a pre-trained object detector to detect new object classes from a few annotated examples is a common
practice in computer vision applications. However, in critical settings, the pre-training data cannot be accessed
because of privacy concerns, may be licensed for one-time use, or may simply be too large to keep next to every
deployed model. What remains is the trained detector itself. We call this problem
\emph{source-free few-shot object detection}. It is also known as the incremental few-shot detection setting of~\cite{perezrua2020once,dong2023idetr}, under the strict condition
that the base-training procedure cannot be changed either. Our problem differs from the source-free few-shot \emph{domain adaptation} in~\cite{sun2023sffsda}, which keeps the same classes but changes the domain.

Our setting has two difficulties that pull against each other. With a few examples, the features of a new class are
under-determined. Every update of the parameters shared with the base classes
can change the base predictions, while the data that would reveal the damage are gone. This is the familiar stability--plasticity trade-off of continual learning~\cite{li2018lwf,kirkpatrick2017ewc}. Without the source data,
however, it cannot even be measured. Existing methods choose a point on it implicitly. Freezing the shared feature extractor preserves the base classes and limits how well the new ones are learnt~\cite{wang2020tfa,choi2023itfa}; fine-tuning it learns them better and forgets; distillation and regularisation terms sit in between with a weight whose effect on
forgetting is only known after training~\cite{li2018lwf,shmelkov2017ilod,dong2023idetr}. There is no account of how much
a detector can forget when the source data are unavailable, of how to keep that amount under control, or of how it shows up in average precision. Our aim is to provide that account and to build a detector adaptation method on it.

\paragraph{Research questions.}
We address three questions.
\begin{itemize}[leftmargin=*, align=left]
    \item [\textbf{RQ1}] \emph{How much can a detector forget about its base classes when it is fine-tuned on a few examples of new classes, and can this be bounded using only the source model and the target data?}

    \item[\textbf{RQ2}] \emph{How can this forgetting be controlled with a guarantee, and how does such control relate to the preservation penalties used by existing methods?}

    \item[\textbf{RQ3}] \emph{How does the drift of the base outputs translate into the drop of base-class average precision that is observed?}
\end{itemize}

For RQ1, we show that with sigmoid classifiers the base classes change only through the parameters shared
with the new classes (Lemma~\ref{lem:rows}), and that the increase in base-class risk is bounded by the \emph{drift} of the base outputs on
the target images plus a source--target discrepancy (Theorem~\ref{thm:drift}). For RQ2, we learn the novel classes under a drift budget set by the user, and every
model that meets the budget inherits the bound (Theorem~\ref{thm:lagr}). With a fixed-weight penalty, the drift is known only
after training and some trade-offs are unreachable (Proposition~\ref{prop:everett}). For RQ3, we split the loss of base AP into a drift part and a part caused by novel
predictions, and bound the drift part by the source model's score margins (Proposition~\ref{prop:margin}), which
explains why equal drift can cost different amounts of AP.

\paragraph{Novelty and contributions.}
\begin{itemize}
\item[(i)] \textbf{A theory of forgetting without source data.} We bound source forgetting by a drift measurable on
the target data, characterise preservation penalties as a subset of the drift-constrained trade-off curve, and relate
drift to the base-AP drop through a drift/interference decomposition and the source model's margin profile. 
\item[(ii)] \textbf{DBOD, a drift-budgeted framework for source-free few-shot detection.} DBOD minimises the novel
detection loss subject to a user-chosen budget on the drift of the base outputs, weighted towards base objects. It
solves the problem by an outer search on the multiplier in which every iterate is a full training run at a fixed
multiplier, so each returned model is a Lagrangian minimiser to which the guarantee applies directly. DBOD shapes the novel features with exemplar guidance from a frozen self-supervised encoder~\cite{he2022mae} through a contrastive loss, which bounds how often background outranks the object (appendix). DBOD can be applied to any released checkpoint of the detector. Existing methods, e.g., ONCE~\cite{perezrua2020once},
iMTFA~\cite{ganea2021imtfa} and Incremental-DETR~\cite{dong2023idetr}, need an extra training step on the base data before adaptation.
\item[(iii)] \textbf{A comprehensive evaluation across detectors, datasets, and few-shot settings.} We run extensive evaluations of our method and relevant baselines, including Learning without Forgetting (LwF) and Incremental-DETR baselines. We report full
trade-off curves of base against novel AP, together with the achieved drift of every run, on the three PASCAL VOC~\cite{everingham2010pascal} splits and COCO~\cite{lin2014coco} 60/20. The evaluation covers two widely used detectors, the convolutional one-stage
YOLO11~\cite{jocher2024yolo11} and the transformer-based Deformable DETR~\cite{zhu2021deformable}.
\end{itemize}

%% file: 2_related_work.tex
\section{Related Work}
\label{sec:related_work}

\paragraph{Few-shot object detection.}
Few-shot detectors learn novel classes from a few boxes per class after training on abundant base data. Meta-learning methods condition the detector on support examples by re-weighting features or heads~\cite{kang2019fsrw,
yan2019metarcnn,zhang2023metadetr}. Fine-tuning methods show that a well-trained base detector with only its last layers adapted is a strong baseline~\cite{wang2020tfa}, and later work improves the novel features through multi-scale
positives~\cite{wu2020mpsr}, contrastive proposal encoding~\cite{sun2021fsce} and decoupled gradients~\cite{qiao2021defrcn}.
Open-vocabulary and foundation-model detectors use pre-trained vision--language or self-supervised features to detect new classes from text or a few image examples~\cite{kohler2023survey, minderer2022owlvit,zhang2023devit}. However, these methods apply fine-tuning on both base and novel class data. They therefore assume that the base data remain available. Generalised few-shot
detection asks that the base accuracy also be kept, and does so with base exemplars and constrained or retentive fine-tuning~\cite{fan2021retentive,guirguis2022cfa,ma2023digeo}. None of these methods bounds how much the base classes can lose, and the amount of forgetting is a by-product of their hyperparameters rather than something the user sets.

\paragraph{Source-free and incremental few-shot object detection.}
Incremental few-shot detection adds novel classes without revisiting the base data. ONCE~\cite{perezrua2020once} and Sylph~\cite{yin2022sylph} generate class-specific weights from support examples with a meta-trained hypernetwork. iMTFA~\cite{ganea2021imtfa} and iTFA~\cite{choi2023itfa} freeze the base detector and adapt only the classifier. Incremental-DETR~\cite{dong2023idetr} distills the base model while fine-tuning on the novel classes. NIFF~\cite{guirguis2023niff} replaces base images with features forged from statistics stored during base training. Except for frozen fine-tuning, these methods change base training (meta-training, a self-supervised base stage or stored statistics), so they cannot be applied to a detector that is simply handed over. They also control forgetting only indirectly, through
architecture or the weight of a preservation penalty, without a statement of how much the base classes may lose. The term \emph{source-free} comes from domain adaptation, where a source model is adapted without its training data, for
classification~\cite{liang2020shot} and detection~\cite{li2021sed}. With a few labelled target images it gives source-free few-shot domain adaptation~\cite{sun2023sffsda}, but there the label space is fixed and only the domain
changes. Data-free distillation reconstructs pseudo-source data from the model~\cite{yin2020deepinversion}, at a cost
that grows with the detector and without guarantees on what is preserved. Our setting combines the strictest constraints of these lines: new classes with few examples, a fixed source model (from a released checkpoint), and no source data.

\paragraph{Forgetting control and constrained learning.} Continual learning limits forgetting by keeping the outputs of the new model close to those of the old one on the new data (output distillation, as in LwF~\cite{li2018lwf,shmelkov2017ilod}), by parameter regularisation~\cite{kirkpatrick2017ewc}, or by constraints on the base loss computed on stored
exemplars~\cite{lopezpaz2017gem}. Each of these either needs old data or turns preservation into a weighted penalty. Constrained learning instead states requirements as constraints and solves them by primal--dual methods with generalisation and near-optimality guarantees~\cite{chamon2020pacc,chamon2023constrained}. The link between penalties and constraints goes back to Everett's generalised Lagrange multipliers~\cite{everett1963}. Our forgetting bound is in the spirit of domain adaptation bounds~\cite{bendavid2010theory}, but it relates the \emph{same} model's behaviour on
source and target through its output drift rather than bounding a target error from a source error. To our knowledge, DBOD is the first to bound forgetting in few-shot detection by a quantity measured without the source data, and to allow the level of forgetting to be set directly as a constraint.

%% file: body.tex
\section{Theoretical foundation}\label{sec:foundations}

\subsection{Problem formulation}
\paragraph{Detector.} A detector $f$ with parameters $\theta$ maps an image $x$ to $A$ per-location outputs (anchors
for YOLO, queries for DETR; we write ``anchors'' for both). Let $C_B$ and $C_N$ be the numbers of base and novel
classes, respectively. We denote $f_{\theta}(x)=\big(s_{B}(x),\,b(x),\,s_{N}(x)\big)$ with base-class logits
$s_B\in\R^{A\times C_B}$, box outputs $b$ shared by all classes, and novel-class logits $s_N\in\R^{A\times C_N}$.
The backbone $\psi$ is frozen, and the trained parameters split as $\theta=(\phi,W_B,W_N)$: a shared trunk $\phi$
that maps the backbone features $\psi(x)$ to the features $h_\phi(x)$, and
the base and novel rows of the last classification layer, $s_{B,c}=\langle W_{B,c},h_\phi\rangle$ and
$s_{N,k}=\langle W_{N,k},h_\phi\rangle$, each followed by its own sigmoid. We write $f_{\theta;B}=(s_B,b)$ for the
\emph{base outputs}.

\paragraph{Data.} The source model $\thS$ was trained on base-labelled images from a source distribution $\cS$,
which is not available. Adaptation sees only the target set $\cT$: $K$ annotated boxes per novel class and the
images that contain them. Base objects in these images, if any, are not labelled.

\paragraph{Objective.} Let $\cL_{N}^{\cT}$ be the detection loss of the novel classes on $\cT$, $\cL_{\rm con}$ the
exemplar-guidance loss that pulls the features of novel objects towards their exemplars (Sec.~\ref{sec:guidance}), and
\begin{equation}\label{eq:drift}
U_P(\theta)=\E_{x\sim P}\sum_{a}\omega_a(x)\,d_a\big(f_{\theta;B}(x)-f_{\thS;B}(x)\big),
\end{equation}
the \emph{drift} of the base outputs on a distribution $P$. Here, for a difference $\Delta$ of base outputs,
$d_a(\Delta)=\frac{1}{C_B}\|\Delta^{\rm cls}_a\|_1+\frac{1}{D}\|\Delta^{\rm box}_a\|_1$
sums the mean absolute changes of the $C_B$ base-class logits and the $D$ box-regression outputs of anchor $a$
($D=64$ for YOLO, $4$ for DETR). The anchor weights $\omega_a$ sum to one over the anchors;
$\omega_a(x)=\pi_a(x)/\sum_{a'}\pi_{a'}(x)$ with $\pi_a(x)=\max_{c}\sigma\big(s^{\cS}_{B,a,c}(x)\big)$,
where $s^{\cS}_B$ are the base logits of the source model $f_{\thS}$ and $\sigma$ is the logistic sigmoid; $\pi_a(x)$ therefore represents the source model's
confidence that anchor $a$ contains an object of some base class $c$. The weights depend only on the source model and the image, not on $\theta$.

We learn the novel classes under a drift budget $\epsilon$:
\begin{equation}\label{eq:P}
\begin{split}
P^\star(\epsilon)&=\min_\theta\; F(\theta)\quad\text{s.t.}\quad U_\cT(\theta)\le\epsilon,\\
F(\theta)&:=\cL^{\cT}_{N}(\theta)+\alpha\,\cL_{\rm con}(\theta),
\end{split}
\end{equation}
where $\alpha$ weights the guidance loss. $\epsilon=0$ freezes everything the base classes use; larger budgets allow for more change in exchange for better
novel classes. Our goal is not one solution of \eqref{eq:P} but the whole family $\epsilon\mapsto
\theta^\star(\epsilon)$, the \emph{trade-off curve}, from which a user picks the point that matches the forgetting
they can accept (Sec.~\ref{sec:theory}).

\subsection{Key findings}\label{sec:theory}
We state the results that motivate the design; proofs are in the appendix.

\begin{lemma}[Where forgetting can come from]\label{lem:rows}
Consider minimising $F(\theta)$ on the $K$-shot set $\cT$, whose boxes are only of novel classes. With a per-class
sigmoid classifier, if $\cL^{\cT}_{N}(\theta)$ and $\cL_{\rm con}(\theta)$ depend on $\theta$ only through $s_N$, $b$
and $h_\phi$, then $\nabla_{W_B}F=0$: the base rows receive no gradient from the novel data, and the base outputs
can change only through the shared trunk $\phi$ and the drift term itself.
\end{lemma}
\noindent\emph{Rationale.} Forgetting is confined to one place, the shared trunk; freezing it (the $\epsilon=0$ end
of \eqref{eq:P}) provably preserves the base outputs. Everything between ``freeze'' and ``fine-tune freely'' is a
question of how much the trunk may move, which is what $\epsilon$ controls.

\begin{assumption}[Lipschitz loss]\label{ass:lip}
Let $\ell$ be a per-image detection loss on the base outputs and $y$ the base-class labels of an image $x$. Then
$\forall(x,y)$, $\ell(\cdot,y)$ is $L$-Lipschitz in the weighted norm $\sum_a\omega_a(x)\,d_a(\cdot)$:
$|\ell(z,y)-\ell(z',y)|\le L\sum_a\omega_a(x)\,d_a(z-z')$ for all base outputs $z,z'$ of $x$.
\end{assumption}

\begin{theorem}[Forgetting is bounded by measurable drift]\label{thm:drift}
Let $R_\cS(\theta)=\E_{(x,y)\sim\cS}\,\ell(f_{\theta;B}(x),y)$ be the base-class risk on the source distribution.
Under Assumption~\ref{ass:lip}, $\forall\theta$,
\begin{equation}
R_\cS(\theta)-R_\cS(\thS)\;\le\;L\,U_\cS(\theta)\;\le\;L\big(U_\cT(\theta)+D_\cG(\cS,\cT)\big),
\end{equation}
where the left-hand side is the \emph{forgetting} (the increase of the base-class risk), $U_\cS(\theta)$ the drift on
source images, which cannot be measured, $U_\cT(\theta)$ the \emph{measurable drift} on the target images, and $D_\cG(\cS,\cT)=\sup_{g\in\cG}|\E_\cS g-\E_\cT g|$ the
source--target discrepancy seen through the drift
functions $\cG=\{x\mapsto\sum_a\omega_a(x)\,d_a(f_{\theta;B}(x)-f_{\thS;B}(x))\}$. A finite-sample version is in the
appendix.
\end{theorem}
\noindent\emph{Rationale.} The base-class loss cannot be measured without the source data, but the drift on the new
images can, and it bounds that loss up to $D_\cG$, which is small when the target images exercise the base outputs as
the source images do. Hence we measure drift on the $K$-shot images, which contain unlabelled base objects, and
weight it by $\omega$: with uniform weights, a large change on the few base-object anchors is averaged away by the
background, $D_\cG$ grows and the bound loosens. The cost is a larger constant: a loss that is $L_0$-Lipschitz in the
unweighted norm, such as the binary cross-entropy, satisfies Assumption~\ref{ass:lip} with $L$ equal to $L_0$ times
the largest ratio of mean to minimum anchor weight (appendix). $D_\cG$ is the price of using nothing
from the source beyond $\thS$: releasing source backbone features would remove it (appendix), and we
measure the realised gap $U_\cS-U_\cT$ on held-out source images (Sec.~\ref{sec:results}).
Theorem~\ref{thm:drift} bounds a surrogate risk, but detection is evaluated by average precision, a ranking
metric. Under joint decoding every box takes its arg-max class over the base and novel rows, so the loss of base AP
splits into
\begin{equation}\label{eq:split}
\begin{split}
\mathrm{bAP}(\thS)-\mathrm{bAP}(\theta)={}&\big[\mathrm{bAP}(\thS)-\mathrm{bAP}_B(\theta)\big]\\
&+\big[\mathrm{bAP}_B(\theta)-\mathrm{bAP}(\theta)\big]:
\end{split}
\end{equation}
a \emph{drift} part, measured by scoring every box with the base rows only ($\mathrm{bAP}_B$), and an
\emph{interference} part, caused by novel scores that outrank base scores. With independent sigmoids and class-wise suppression, $\mathrm{bAP}_B$ depends on the
base outputs alone, so the drift part vanishes at $\epsilon=0$ whatever the novel rows do. The drift part is governed
by the source model's score margins:

\begin{proposition}[Ranking stability under logit drift]\label{prop:margin}
For a base class $c$, fix its candidate detections with source logits $z_i$ and labels (true positives $\cP$, false
positives $\cN$), let adaptation change the logits to $z_i+\eta_i$, and let
$m_c(\gamma)=|\{(p,n)\in\cP\times\cN:z_p-z_n\le\gamma\}|/(|\cP||\cN|)$ be the source margin profile. Let
$\mathrm{AUC}(\theta)$ be the area under the ROC curve of class $c$, i.e., the fraction of pairs
$(p,n)\in\cP\times\cN$ that $\theta$ ranks correctly. Then $\forall t>0$,
$\mathrm{AUC}(\thS)-\mathrm{AUC}(\theta)\le m_c(2t)-m_c(0)+(\bar\eta_\cP+\bar\eta_\cN)/t$, where
$\bar\eta_\cP,\bar\eta_\cN$ are the mean $|\eta_i|$ over the true and false positives.
\end{proposition}
\noindent\emph{Rationale.} The same drift costs little where the source model separates objects from false positives
by wide margins and much where the margins are thin, so a drift budget translates into base AP through a property of
the source model that can be measured once. It also explains why the same drift costs different methods different
amounts of AP: what matters is the drift on the few close pairs, not the average. We use \eqref{eq:split} and the
margin profile to interpret $\epsilon$ in the appendix.

\begin{theorem}[What the constrained solution guarantees]\label{thm:lagr}
Let $\Lambda(\theta,\mu)=F(\theta)+\mu\,(U_\cT(\theta)-\epsilon)$ and $\hat\theta$ a $\delta$-minimiser of
$\Lambda(\cdot,\mu)$ for some $\mu\ge0$, with slack $\xi=\epsilon-U_\cT(\hat\theta)$. Without any convexity:
(a) $F(\hat\theta)\le P^\star(\epsilon)+\delta+\mu\xi$;
(b) if $\hat\theta$ violates the budget, the violation is at most $(P^\star(\epsilon)-\inf F+\delta)/\mu$;
(c) if $\hat\theta$ is feasible, $R_\cS(\hat\theta)-R_\cS(\thS)\le L(\epsilon+D_\cG(\cS,\cT))$.
\end{theorem}
\noindent\emph{Rationale.} Part (c) is the practitioner's guarantee: forgetting is controlled by the chosen budget.
Part (a) gives its cost: a solution ending with a large multiplier and unused budget is suboptimal by up to $\mu\xi$.
Both concern one fixed $\mu$; online dual ascent changes $\mu$ during training and returns a model that minimises no
single Lagrangian. We therefore search over $\mu$ outside training and return the feasible run with the least slack
(Sec.~\ref{sec:budget}).

\begin{proposition}[Budget versus penalty]\label{prop:everett}
Let $\theta_\lambda$ minimise the penalised objective $F+\lambda U_\cT$ and $\epsilon_\lambda=U_\cT(\theta_\lambda)$.
(a) $\theta_\lambda$ solves \eqref{eq:P} at $\epsilon=\epsilon_\lambda$~\cite{everett1963}.
(b) $\lambda\mapsto\epsilon_\lambda$ is non-increasing and $\lambda\mapsto F(\theta_\lambda)$ non-decreasing.
(c) A solution of \eqref{eq:P} is a penalised minimiser for some $\lambda$ only if $(\epsilon,P^\star(\epsilon))$ lies on
the lower convex hull of the trade-off curve.
\end{proposition}
\noindent\emph{Rationale.} \ifcvpr By (a), each penalised solution carries the guarantee of Theorem~\ref{thm:lagr}(c),
but at a drift $\epsilon_\lambda$ known only after training. A fixed-weight method such as LwF therefore sits at a
drift it does not choose, so we compare methods at equal base AP. The budget form reaches every point of the
trade-off curve, including the non-convex parts that no penalty weight reaches (c), and is set in units of drift,
which enter the guarantee directly. These statements hold for exact minimisers; for trained networks, up to
optimisation error.
\else By (a), each penalised solution carries the guarantee of Theorem~\ref{thm:lagr}(c) at its
own drift $\epsilon_\lambda$, known only after training. Any method that adds a fixed-weight preservation term, such as LwF, sits somewhere on the
trade-off curve, at a drift it does not choose, so comparing two methods at one setting each compares two amounts of
forgetting. We therefore compare methods on the plane of base-class AP against novel-class AP and report the achieved
drift $\hat U_\cT$ of every run. The budget form reaches every point of the curve, including non-convex parts that no
penalty weight reaches, and is set in units of drift, which enter the guarantee directly; a penalty weight has no
units. These statements concern exact minimisers; for trained networks they hold up to optimisation error, which we
measure.\fi

\section{DBOD}\label{sec:methodpart}
Figure~\ref{fig:pipeline} shows the pipeline. Starting from the source detector, we add one classification row per
novel class and train on the $K$-shot images with three terms: the novel detection loss, an exemplar-guidance loss
that shapes the novel features, and a drift budget that protects the base classes. Only the source model and the
$K$-shot data are used.

\input{pipeline_fig}%

\paragraph{Novel classes in the head.} The last classification layer gains $C_N$ rows, initialised to zero weights
with the usual prior bias so that they predict almost nothing at first. The backbone $\psi$ and batch-normalisation
statistics stay frozen; the shared trunk and the novel rows are trained. The novel detection loss is the
detector's own loss (task-aligned assignment for YOLO, Hungarian matching for DETR) computed on the novel rows
only, which leaves the base rows untouched (Lemma~\ref{lem:rows}).

\paragraph{Exemplar guidance.}\label{sec:guidance} With $K$ examples, the novel features are under-determined.
To address this issue, we use a contrastive (InfoNCE~\cite{oord2018cpc}) loss to guide the model towards object-specific features provided by
a generic image encoder. We use a frozen masked autoencoder (MAE) ViT-B/16, trained without labels, as a source of object descriptions
that are independent of the detector. Each annotated novel object is cropped, rescaled with its aspect ratio kept
so that its longer side is 224 pixels, and centred on a neutral $224\times224$ canvas; only the patches covered by
the crop are encoded, so the description contains the object region and nothing else. A small token-guidance
transformer $g$ (a linear projection of the 768-d patch tokens, a learnt summary token and two pre-norm transformer
layers) maps the patch tokens of object $k$ of class $c$ to a guided vector $u_{c,k}$ in the detector's feature
space. Each object is its own positive set: its positives are the detector features at the anchors assigned to that
object; its negatives $\mathcal{Q}_c$ are the highest-scoring unassigned anchors and the positives of the other novel
classes:
\begin{equation}
\begin{split}
\cL_{\rm con}&=\frac1{|\mathcal C|}\sum_{c}\frac1{|O_c|}\sum_{k\in O_c}\frac{1}{|P_{c,k}|}\sum_{p\in P_{c,k}}\ell_{c,k}(p),\\
\ell_{c,k}(p)&=-\log\frac{e^{\zeta_{c,k}(p)}}{e^{\zeta_{c,k}(p)}+\sum_{n\in\mathcal{Q}_c}e^{\zeta_{c,k}(n)}},
\end{split}
\end{equation}
with $\zeta_{c,k}(z)=\cos(u_{c,k},z)/\tau$ and temperature $\tau$.
Because the $K$-shot images contain unlabelled base objects, which would otherwise dominate the highest-scoring
negatives and be pushed away from the novel exemplars, anchors that the source detector scores as a base object
(confidence $\ge0.25$) are excluded from $\mathcal{Q}_c$.
The guidance module $g$ and the detector are updated in alternation to lower the same loss:
$g$ is fitted to the current object features, then the loss pulls the detector's features
towards the exemplars. This minimises $\Lambda$ over $\theta$ and $g$; $U_\cT$ does not involve $g$, so
Theorems~\ref{thm:drift}--\ref{thm:lagr} still hold.
An alignment loss without negatives, $1-\cos(u_{c,k},\cdot)$, is clearly worse (appendix).

\paragraph{Drift budget.}\label{sec:budget} During training, a frozen copy of the source detector processes every
batch alongside the adapted detector, and the drift \eqref{eq:drift} compares their base outputs anchor by anchor
(DETR: query by query). We solve \eqref{eq:P} by an outer search over the multiplier $\mu$. Each training run
minimises the Lagrangian $\Lambda(\theta,\mu)$ at a fixed $\mu$, so every returned model is a Lagrangian minimiser to
which Theorem~\ref{thm:lagr} applies directly. Since the drift decreases with $\mu$
(Proposition~\ref{prop:everett}(b)), a search of four runs finds the smallest $\mu$ that meets the budget: the model
that uses the most of the budget and, by Theorem~\ref{thm:lagr}(a), has the smallest sub-optimality bound $\mu\xi$
(details and pseudo-code in the appendix).

\paragraph{Choosing the budget.} The budget is the user's choice of how much base forgetting to accept
(Proposition~\ref{prop:everett}). We report several budgets per benchmark, from tight to loose, and compare every method
at equal base AP against the full curve of each baseline (Sec.~\ref{sec:exp}).

\paragraph{Two detectors.} For YOLO11, anchors are the dense prediction locations, the object feature is the input
of the final classification convolution (128-d), and positives are the anchors chosen by the task-aligned assigner.
For Deformable DETR, anchors are the 300 decoder queries, the object feature is the 256-d decoder output, and
positives are the queries matched to the objects by the Hungarian matcher computed on the novel rows. Both use
sigmoid classifiers, so Lemma~\ref{lem:rows} applies to both.

\section{Experiments}\label{sec:exp}

\paragraph{Benchmarks.} We followed the few-shot detection protocol of TFA~\cite{wang2020tfa} in its incremental,
source-free form. \emph{PASCAL VOC}~\cite{everingham2010pascal}: three splits of the 20 classes into 15 base and 5 novel classes. The source
detector of each split was trained on VOC07+12 trainval with the novel boxes removed and images left without any base
box dropped. Adaptation used $K\in\{1,2,3,5,10\}$ annotated objects per novel class from the standard $K$-shot lists.
Evaluation was on VOC2007 test (4{,}952 images) with all 20 classes. For VOC, we report AP at IoU
0.5, averaged over the base classes (bAP), the novel classes (nAP) and all classes
(mAP). Every run was repeated with three training seeds, and we report the mean (standard deviations in the appendix).
\emph{COCO 60/20}~\cite{lin2014coco}: the 20 classes shared with VOC are novel and the other 60 are base. The source detector was trained on
COCO train2017 with the novel boxes removed; adaptation used the $K$-shot lists with $K\in\{1,5,10,30\}$,
and evaluation was on val2017 with all 80 classes. For COCO, we report AP
(IoU 0.50:0.95) over the base (bAP) and novel (nAP) classes. Deformable DETR,
whose COCO runs cost about six times those of YOLO11, was evaluated on VOC split 1 and COCO with $K\in\{1,5,10\}$.

\paragraph{Source detector training.} \emph{YOLO11s} (backbone initialised on ImageNet-1k) was trained with binary cross-entropy classification on the base data of each
split for 100 epochs. \emph{Deformable DETR} (ResNet-50 initialised on ImageNet-1k) was trained with the sigmoid
focal loss on the base data of split 1 for 50 epochs with AdamW (lr $2\times10^{-4}$, backbone $2\times10^{-5}$, decay
at 80\% of training) and a total batch of 32. On COCO, YOLO11s was trained for 100 epochs at batch 32 from the same
ImageNet backbone, and Deformable DETR for 50 epochs at a total batch of 16 with the VOC recipe otherwise.
No COCO-trained weights were used anywhere, since COCO contains every VOC novel class.

\paragraph{Adaptation.} Our method and the baselines shared the same source model, $K$-shot data and schedule.
We used AdamW (learning rate $4\times10^{-4}$, weight decay $5\times10^{-4}$, $\beta=(0.937,0.999)$) with batch 16
for 750 iterations for every $K$, linear warm-up and decay and gradient clipping at 10, with
mosaic (switched off for the last 250 iterations), scaling 0.5--1.5, translation $\pm0.1$ and colour jitter.
For our method, $\alpha=0.5$ and $\tau=0.1$ were set once, before any benchmark experiment, and kept for every
benchmark, detector, split and $K$. The guidance module (two layers, four heads) was fitted with AdamW (lr $10^{-3}$)
for 500 steps before training and 100 steps every 25 iterations afterwards; the MAE encoder was pre-trained on
ImageNet-1k~\cite{he2022mae}.
\emph{Deformable DETR} followed its own base recipe: AdamW with learning rate $10^{-4}$ and weight decay $10^{-4}$,
batch 8, gradient clipping at 0.1, 100 warm-up iterations and linear decay, 750 iterations on VOC; the COCO schedule and the trained parameters are given in the appendix.

\paragraph{Baselines.}\label{sec:baselines}
\begin{itemize}
\item \emph{Fine-tune all}:  all parameters except the backbone were fine-tuned on the novel loss.
\item \emph{Frozen} (the incremental form of TFA~\cite{wang2020tfa}, iTFA~\cite{choi2023itfa}): only the final classification layer was trained, and its base
rows were reset after every step, so the base outputs were exactly preserved ($\epsilon=0$).
\item \emph{LwF}~\cite{li2018lwf}:{} the Kullback--Leibler divergence (KL) between the source and adapted models' sigmoid
class outputs, summed over the base classes and averaged over anchors,
as a fixed penalty  of weight{} $\lambda\in\{1,10,100,1000\}$ on VOC, $\{10,100,1000,10000\}$ on COCO and $\{10,100,1000\}$ for DETR.
\item \emph{iDETR-KD}: the incremental-stage distillation of Incremental-DETR~\cite{dong2023idetr}, run
source-free, with its masked feature distillation, class distillation on the source's pseudo-labels and its
trainable parts. Its base stage was not used, as it requires the source data.{}
A common scale $s$ on its two distillation weights
was swept{} (Table~\ref{tab:detr}).
\item \emph{Budget without guidance}: ours without the guidance loss, isolating the contribution of the exemplars.
\end{itemize}
\ifcvpr\else The fixed-weight form of our objective, $\lambda U$ in place of the budget (a penalty of the same kind as that of
LwF, and by Proposition~\ref{prop:everett} the same curve), is reported in the ablation, not as a baseline.\fi{}
No method's hyperparameters were tuned on the test sets\ifcvpr.\else: every baseline is reported over its whole sweep, and
ours at the budgets fixed above.\fi{} Published methods that change base training (NIFF~\cite{guirguis2023niff}, iMTFA~\cite{ganea2021imtfa}, ONCE~\cite{perezrua2020once}, Sylph~\cite{yin2022sylph}, the full
Incremental-DETR) are listed with their own detectors and base
models in the appendix.

\paragraph{Comparison at equal base AP.} By Proposition~\ref{prop:everett}, a single setting of a method is one point of its
trade-off curve, and two methods at one setting each forget different amounts. We therefore compared each of our models
against the baseline's curve at the same base AP. The curve is the Pareto front of the baseline's settings (mean over
seeds), interpolated linearly in (bAP, nAP). The \emph{gain} of a model is its nAP minus
the curve's nAP at the model's bAP. Below the curve's lowest bAP the curve's first point was used, which counts against
us when that point has more base AP; above its highest bAP there is no baseline at that level of forgetting and no gain
is reported. YOLO11 budgets: $\epsilon\in\{0.25,0.5,1,2\}$ on VOC and $\{0.25,0.5\}$ on COCO, whose larger label space makes
the same drift cost more base AP. Drift is measured in model-specific units: unconstrained fine-tuning reaches $U_\cT\approx85$ for YOLO11
but only $\approx2$ for Deformable DETR\ifcvpr.\else, so a YOLO budget has no meaning for DETR.\fi{} \ifcvpr Since AdamW keeps moving the weights whatever the
gradient, the DETR drift stays above a floor of about $0.06$--$0.2$ that no multiplier removes; for DETR we therefore
report the trade-off curve over $\mu\in\{0.1,0.316,1,3.16,10\}$.\else DETR is also trained with AdamW,
whose updates have roughly the size of the learning rate whatever the gradient, so the trainable weights keep moving
and the drift stays above a floor of about $0.06$--$0.2$ that no multiplier removes. For DETR we therefore report the
trade-off curve over $\mu\in\{0.1,0.316,1,3.16,10\}$ and compare at equal base AP, as for the baselines.\fi

\paragraph{Compute.} A YOLO11s adaptation run took about 6 GPU-minutes on VOC and about 35 on COCO at $K=10$
(single RTX A4000 or RTX 4000/4500 Ada GPUs); a Deformable DETR run on COCO\ifcvpr\else{} (3000 iterations)\fi{} took about 3.5 GPU-hours. For our method, the outer search
over the multiplier $\mu$ (Sec.~\ref{sec:methodpart}) took four training runs per budget on one seed, as many as
sweeping LwF over its four weights; each other seed then took one run at the selected $\mu$ (two if it exceeded the
budget). All adaptation runs of this paper, including the searches, the ablations and
preliminary runs, took about 620 GPU-hours (YOLO11s: 250 on VOC and 85 on COCO; Deformable DETR: 100 on VOC and 190
on COCO)\ifcvpr.\else, not counting evaluation or the training of the source detectors.\fi

\section{Results}\label{sec:results}

\begin{table*}[t]
\centering\footnotesize%
\caption{YOLO11s: bAP / nAP on PASCAL VOC (AP at IoU 0.5), mean over the three splits and three seeds (per split in the
appendix). The source detectors reach bAP 80.2 on average. LwF is shown at every weight we ran, which traces its
trade-off between base and novel AP (Sec.~\ref{sec:exp}).}\label{tab:voc}
\input{tab_voc}
\end{table*}

\begin{table*}[t]
\centering\footnotesize\setlength{\tabcolsep}{3pt}
\caption{YOLO11s: nAP gain on PASCAL VOC over the LwF curve at the same bAP
(Sec.~\ref{sec:exp}), per split and $K$. Wins: cells with a positive gain. A dash marks a model with more base AP than
any LwF setting.}\label{tab:vocgain}
\input{tab_voc_gain}
\end{table*}

\paragraph{PASCAL VOC.} Table~\ref{tab:voc} gives the operating points and Table~\ref{tab:vocgain} the comparison at
equal base AP.%
At $\epsilon=0.25$ our models keep 79.5--80.1 bAP, more than any LwF setting, and still learn the
novel classes (nAP 14.7--27.2, against 4.5--9.1 for Frozen at the same base AP). At $\epsilon=0.5$, our models keep 76--79 of the source's 80 bAP and gain
$+3.8$ nAP on average over the LwF curve at the same bAP, in 13 of the 15 split/$K$ cells. At $\epsilon=1$ the
models give up 7--10 bAP and gain $+1.8$ (11/15). At $\epsilon=2$ they give up 15--18 bAP and are
below the LwF curve on average ($-1.5$, 5/15); they are also below $\epsilon=1$ in both bAP and nAP at every $K$, so
drift beyond $\epsilon=1$ buys no novel AP.\ifcvpr\else{} The gain is largest on split 1 (up to $+11.4$ at $K=5$) and
smallest on split 2, whose two losses ($-0.6$, $-1.4$) are at $K=1$ and $K=10$.\fi{} The budget without guidance is below
the LwF curve almost everywhere ($-4.0$ and $-6.7$): the drift budget alone controls forgetting but does not by itself
learn the novel classes better than LwF, and the improvement comes from the exemplar guidance, which is what
the budget leaves room for. Every returned model meets its budget on the $K$-shot images by construction; which base
AP a budget buys depends on the split and $K$ (Sec.~\ref{sec:theory})\ifcvpr.\else, so we report both.\fi

\begin{table*}[t]
\centering\footnotesize%
\caption{YOLO11s: bAP / nAP on COCO 60/20 (COCO AP), mean over three seeds. The source
detector reaches bAP 42.2.}\label{tab:coco}
\input{tab_coco}
\end{table*}

\paragraph{COCO.} Table~\ref{tab:coco} shows that the LwF curve is short: raising $\lambda$ beyond 1000 lowers novel AP and, except at $K=30$, also
base AP, so no LwF setting keeps more than 40.1 of the source's 42.2 bAP. Where the bAP ranges overlap,
ours at $\epsilon=0.5$ matches the curve ($-0.2$ and $0.0$ nAP at $K=1,5$); at $K=10$ and $30$ it has slightly more
bAP than LwF $\lambda=1000$ at the same nAP (39.2/11.1 vs.\ 39.0/10.8 and 40.2/15.7 vs.\ 39.9/15.7). The tight budget,
$\epsilon=0.25$, reaches a part of the trade-off that LwF does not: it keeps 40.7--41.9 bAP at every $K$, more than any
LwF setting, while still learning the novel classes (nAP 4.3 at $K=1$, 10.6 at $K=10$). At the same budget,
the guidance adds 0.5--2.0 bAP over the budget without guidance at a cost of at most 0.5 nAP, raising the AP over all
80 classes by 0.4--1.4. The tight budget gives the highest 80-class AP
of all methods at $K\ge5$ (Frozen at $K=1$).\ifcvpr\else{} An alignment loss without
negatives does no better than no guidance (appendix).\fi

\begin{table*}[t]
\centering\footnotesize%
\caption{Deformable DETR: bAP / nAP on VOC split 1 (AP at IoU 0.5) and COCO 60/20 (COCO AP), mean over three seeds.
All methods train the same parameters (encoder input projections and class layers). The
source detectors reach bAP 75.9 (VOC) and 36.3 (COCO).}\label{tab:detr}
\input{tab_detr}
\end{table*}

\paragraph{Deformable DETR.} Table~\ref{tab:detr} shows that the objective transfers to a query-based detector
without change; only $\mu$ was swept instead of $\epsilon$ (Sec.~\ref{sec:exp}). At the same base AP, every one of our
models within LwF's bAP range is above the LwF curve at $K=5,10$, by 0.7--1.9 nAP on VOC and 0.3--1.2 on COCO; at
$K=1$ none separates: on VOC the most preserving settings (LwF $\lambda{=}1000$, our $\mu{=}10$) also have
nearly the highest nAP, so there is little to trade ($-0.7$ to $+0.9$), and on COCO every method is at nAP $\approx1.5$. Against iDETR-KD, whose
distillation is designed for DETR, our curve is level on COCO (within 0.1 nAP) and at most 0.6 nAP behind on VOC, and at $K=1$ it is 1.6 nAP above
iDETR-KD $s{=}10$. Our objective is the same for both detectors, so DETR shows that the drift budget and the
guidance need no detector-specific design to match one. Frozen fine-tuning is a strong point on VOC at $K=10$
(75.8/15.3) but far behind at $K\le5$ and on COCO. On DETR the guidance matters less than on YOLO11: without it, at the same $\mu$, nAP
changes by $-0.5$ to $+0.8$ on VOC split 1, and the budget alone is already above the LwF curve.

\paragraph{Where the drift goes.} Theorem~\ref{thm:drift} bounds forgetting by the drift on the $K$-shot images plus
the source--target term. To relate the budget to base AP we evaluated, without any training,
(i) base-only decoding, $\mathrm{bAP}_B$, which splits each base-AP loss into its drift and interference parts
\eqref{eq:split}; (ii) the drift on 500 fixed held-out VOC2007 test images, which estimates the source--target term,
for every split-1 model; and (iii) the margin profiles $m_c$ of the source models on VOC2007 test. The held-out
images were used for this analysis only: a source-free deployment would not have them, and the method never does.
Results of (i) and (iii) are detailed in the appendix. For our models the source drift is 1.5--2.7 times the drift on the $K$-shot images, with the
ratio falling as $K$ grows (2.5 at $K=1$, 1.5 at $K=10$) and the same at both budgets, so halving $\epsilon$ halves the
source drift. Each method controls what it penalises: LwF keeps the KL to the source small on the $K$-shot images, but
its KL on source images is 2--5 times larger, while its output drift is similar on both and, at $\lambda=100$, 5--6 times ours at a lower base AP.%
\begin{table}[t]
\centering\footnotesize\setlength{\tabcolsep}{3pt}
\caption{Spearman correlation between drift measures and the loss of base AP over 75 VOC models (splits 1--3,
every $K$, seed 0; number of models in brackets). Unsure: class logits the source scores at $-5$ or above.
$^*$On held-out VOC2007 test images, for analysis only: logit drift on the source model's false positives with score
$\ge0.05$, and the AP lost when the source detections are re-scored by the adapted model.}\label{tab:driftrank}
\begin{tabular}{@{}lcccc@{}}
\toprule
Drift measure & Ours (25) & No guid.\ (20) & LwF (30) & All (75)\\
\midrule
$U_\cT$ & 0.82 & 0.50 & 0.69 & $-0.19$\\
Class logits, unsure & 0.80 & 0.69 & 0.72 & 0.67\\
False positives$^*$ & 0.78 & 0.73 & 0.88 & 0.90\\
AP loss, re-scored$^*$ & 0.94 & 0.91 & 0.94 & 0.98\\
\bottomrule
\end{tabular}
\end{table}
Theorem~\ref{thm:drift} gives an upper limit on forgetting, not an estimate of it; how much base AP a given drift
costs depends on the score margins of the source detections, as stated in Proposition~\ref{prop:margin}. \ifcvpr To answer RQ3, Table~\ref{tab:driftrank}
ranks 75 VOC models by their loss of base AP: the drift $U_\cT$ ranks the loss within each method but not across
methods. LwF drifts\else To answer RQ3, Table~\ref{tab:driftrank} relates drift to the loss of base AP. Within a method, the drift ranks the loss of base AP: over 75 VOC models (splits
1--3, every $K$, two budgets or two values of $\lambda$), the Spearman correlation between $U_\cT$ and the bAP loss is
0.82 for ours, 0.50 without guidance and 0.69 for LwF. Across methods it is $-0.19$: LwF drifts\fi{} 4--6 times more than
ours for a similar loss, because its drift lies where it cannot reorder detections, in the box logits and in class
logits that the source already scores near zero. Proposition~\ref{prop:margin} explains the gap: if the drift is counted only on the remaining class
logits, it tracks the loss of base AP across all three methods\ifcvpr. The two measures that need held-out
images (marked $^*$) track it even more closely.\else{} (Spearman $\rho=0.67$). On the held-out images, the
loss is tracked even more closely by the logit drift on the source model's false positives that enter the ranking
(score $\ge0.05$) and by the AP lost when the source detections are re-scored by the adapted model ($\rho=0.90$ and $0.98$), both of which need held-out images (Table~\ref{tab:driftrank}).\fi

\section{Conclusion}\label{sec:conclusion}
\ifcvpr
To our knowledge, our work is the first to establish a theoretical foundation to explain the forgetting of old
classes and the learning of new ones in source-free few-shot object detection. Without the source data, forgetting cannot be measured, but it
can be bounded and controlled. With sigmoid classifiers, the increase in base-class risk is bounded by the drift of
the base outputs on the few new images plus a source--target term (RQ1). Our DBOD turns this bound into a control:
every returned model meets a user-set drift budget, and within it the contrastive guidance decides how well the new
classes are learnt (RQ2). Drift costs base AP where it reorders the source model's close true and false positives,
and it ranks the loss of base AP within a method (RQ3).
\else
To our knowledge, our work is the first to establish a theoretical foundation to explain the forgetting of old
classes and the learning of new ones in source-free few-shot object detection. Without the source data, forgetting cannot be measured, but it can be bounded and controlled. For RQ1,
with sigmoid classifiers the base classes can change only through the shared parameters, and the increase
in base-class risk is bounded by the drift of the base outputs on the few new images plus a source--target term. For
RQ2, DBOD turns this bound into a control: the user sets a budget on the drift and every returned model meets it,
whereas a fixed-weight penalty such as LwF reaches only part of the trade-off curve, at a drift known only after
training. Within the budget, the contrastive guidance decides how well the new classes are learnt. On PASCAL VOC with
YOLO11, DBOD is 3.8 nAP ahead of LwF at equal base AP (13 of 15 settings), whereas the budget without guidance is
4.0 behind. On COCO it matches LwF at equal base AP and, under a tight budget, keeps more base AP than any LwF setting;
with Deformable DETR it is ahead of LwF at $K=5,10$, level at $K=1$, and within 0.6 nAP of
Incremental-DETR in every setting. For RQ3, drift costs base AP where it reorders the close pairs of true and false positives of the source
model: it ranks the loss of base AP within a method, and on held-out images the AP loss from re-scoring the source
detections ranks it across methods.
\fi

\paragraph{Limitations.} \ifcvpr The guarantee holds for the drift on the $K$-shot images; the source--target term
cannot be computed without source data.\else The guarantee holds for the drift on the $K$-shot images; the source--target term cannot be
computed without source data, and we estimate it only for analysis, on held-out images.\fi\ifcvpr\else{} How much base AP a budget
costs depends on the margins of the source model (Proposition~\ref{prop:margin}), so the budget is set in units of
drift, not of AP.\fi{} \ifcvpr The base AP a budget costs depends on the source model's margins
(Proposition~\ref{prop:margin}), so the budget is set in drift, not AP. On COCO and with DETR, the guidance adds little and the gains over LwF are small.\else On COCO and with Deformable DETR the guidance adds little and the gains over LwF are small.\fi\ifcvpr\else{} For DETR,
the optimiser leaves a drift floor that makes small budgets unreachable, so we report a sweep of $\mu$ instead.
Finally, the search over $\mu$ costs four training runs per budget.\fi

%% file: pipeline_fig.tex
\begin{figure*}[t]
\centering
\definecolor{pfrozen}{HTML}{8ECFEA}
\definecolor{ptrain}{HTML}{F5C6A5}
\definecolor{ploss}{HTML}{CDEBC4}
\definecolor{parrow}{HTML}{1F5F7F}
\newcommand{\ptrap}[7]{%
  \fill[#7] ({#2-#4/2},{#3-#5/2}) -- ({#2+#4/2},{#3-#6/2}) -- ({#2+#4/2},{#3+#6/2}) -- ({#2-#4/2},{#3+#5/2}) -- cycle;
  \coordinate (#1) at (#2,#3); \coordinate (#1-w) at ({#2-#4/2},#3); \coordinate (#1-e) at ({#2+#4/2},#3);
  \coordinate (#1-n) at (#2,{#3+(#5+#6)/4}); \coordinate (#1-s) at (#2,{#3-(#5+#6)/4});}
\def\TW{2.0}\def\TH{1.3}\def\TS{0.75}
\def\SW{1.9}\def\SH{1.0}\def\SS{0.6}
\begin{tikzpicture}[x=1cm, y=1cm, font=\small,
  arr/.style={-{Latex[length=2mm]}, parrow, line width=0.7pt},
  lossbox/.style={draw=parrow!60, fill=ploss, rounded corners=2pt, align=center, inner sep=3pt},
  rowbox/.style={minimum width=2.2cm, minimum height=0.55cm, inner sep=1pt},
  note/.style={font=\scriptsize, text=black!65, align=center},
  frame/.style={draw=black!70, dashed, rounded corners=3pt}]
  \node[inner sep=0] (k0) at (0.55,0.55) {\includegraphics[width=1.65cm]{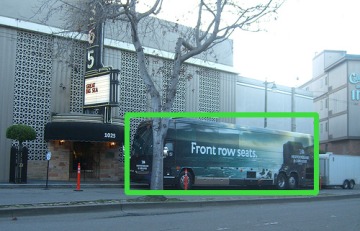}};
  \node[inner sep=0, draw=white, line width=0.8pt] (k1) at (1.45,0.0) {\includegraphics[width=1.65cm]{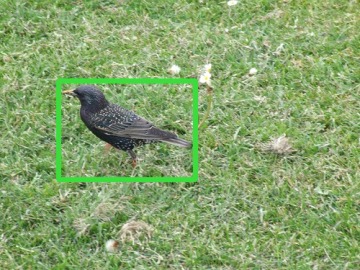}};
  \node[inner sep=0, draw=white, line width=0.8pt] (k2) at (0.75,-0.65) {\includegraphics[width=1.65cm]{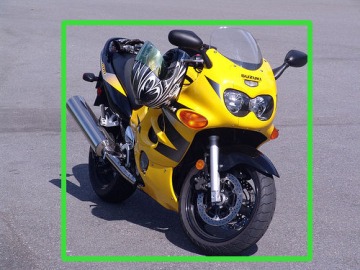}};
  \node[align=center, anchor=north] at (1.0,-1.3) {$K$-shot set $\mathcal{T}$\\[-1pt]\scriptsize images + novel boxes};
  \node[inner sep=0, draw=black!40] (crop) at (3.8,2.15) {\includegraphics[width=0.95cm]{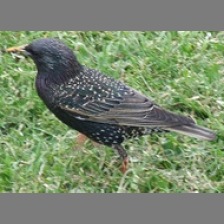}};
  \node[note, anchor=north, inner sep=1pt] at (crop.south) {object crop\\$k$-th sample, class $c$};
  \ptrap{mae}{5.9}{2.15}{\TW}{\TH}{\TS}{pfrozen}
  \node at (mae) [xshift=-3pt] {MAE ViT};
  \ptrap{gd}{8.6}{2.15}{\TW}{\TH}{\TS}{ptrain}
  \node at (gd) [xshift=-3pt] {Guidance $g$};
  \node[lossbox] (lcon) at (13.6,2.15) {$\mathcal{L}_{\rm con}$\\[-1pt]\scriptsize contrastive (InfoNCE)};
  \ptrap{bb}{4.3}{0}{\TW}{\TH}{\TS}{pfrozen}
  \node at (bb) [xshift=-3pt] {Backbone $\psi$};
  \ptrap{tr}{7.0}{0}{\TW}{\TS}{\TH}{ptrain}
  \node[align=center] at (tr) [xshift=3pt] {Shared\\[-2pt]trunk $\phi$};
  \node[rowbox, fill=ptrain, anchor=south west] (wn) at (8.35,0.03) {Novel rows $W_N$};
  \node[rowbox, fill=pfrozen, anchor=north west] (wb) at (8.35,-0.03) {Base rows $W_B$};
  \draw[frame] (3.05,-1.15) rectangle (10.8,0.95);
  \node[anchor=south west, inner sep=2pt] at (3.1,-1.13) {Adapted detector $f_\theta$};
  \node[lossbox] (ln) at (13.6,0.31) {$\mathcal{L}^{\mathcal{T}}_{N}$\\[-1pt]\scriptsize novel detection loss};
  \ptrap{sbb}{4.3}{-2.4}{\SW}{\SH}{\SS}{pfrozen}
  \ptrap{str}{6.75}{-2.4}{\SW}{\SS}{\SH}{pfrozen}
  \node[font=\footnotesize] at (sbb) [xshift=-1pt] {Backbone $\psi$};
  \node[font=\footnotesize] at (str) [xshift=3pt] {Trunk $\phi^{\mathcal{S}}$};
  \node[rowbox, fill=pfrozen] (swb) at (9.45,-2.4) {Base rows $W_B^{\mathcal{S}}$};
  \draw[frame] (3.05,-3.35) rectangle (10.8,-1.6);
  \node[anchor=south west, inner sep=2pt] at (3.1,-3.33) {Source detector $f_{\theta^{\mathcal{S}}}$ (frozen copy)};
  \node[lossbox] (dr) at (13.6,-1.4) {Drift $U_{\mathcal{T}}(\theta)\le\epsilon$\\[-1pt]\scriptsize base-output change, budget $\epsilon$};
  \draw[arr] (k1.east) -- (bb-w);
  \draw[arr] (bb-e) -- (tr-w);
  \draw[arr] (tr-e) -- (8.35,0);%
  \draw[arr] (wn.east) -- (ln.west);
  \draw[arr] (1.0,1.25) |- (crop.west);
  \draw[arr] (crop.east) -- (mae-w);
  \draw[arr] (mae-e) -- (gd-w);
  \draw[arr] (gd-e) -- node[above, font=\footnotesize, align=center, inner sep=1pt]{exemplar vectors\\[-2pt]$u_{c,k}$} (lcon.west);
  \draw[arr] (tr-n) |- (12.9,1.2) -| (lcon.south);
  \node[font=\footnotesize, text=parrow, anchor=south, inner sep=1pt] at (11.3,1.2) {object features $h_\phi$};
  \draw[arr] (wb.south) |- (dr.west);
  \draw[arr] (1.0,-2.05) |- (sbb-w);
  \draw[arr] (sbb-e) -- (str-w);
  \draw[arr] (str-e) -- (swb.west);
  \draw[arr] (swb.east) -| (dr.south);
  \node[anchor=west, font=\scriptsize] at (11.55,-3.05) {%
    \tikz\fill[pfrozen] (0,0) rectangle (0.3,0.2);~frozen\quad
    \tikz\fill[ptrain] (0,0) rectangle (0.3,0.2);~trained\quad
    \tikz{\fill[ploss] (0,0) rectangle (0.3,0.2); \draw[parrow!60] (0,0) rectangle (0.3,0.2);}~training signal};
\end{tikzpicture}
\caption{Pipeline of DBOD. The adapted detector $f_\theta$, with parameters $\theta=(\phi,W_B,W_N)$, starts as a copy of the
source detector $f_{\theta^{\mathcal{S}}}$ with added novel rows. $\psi$: the frozen backbone, shared by both; $\phi$: the shared trunk (neck or transformer); $W_B$, $W_N$: the base and novel classification rows; $h_\phi$: trunk features at the anchors
of an object; $u_{c,k}$: the guided vector of the $k$-th exemplar of novel class $c$, computed from its crop
by the frozen MAE encoder and the guidance module $g$. The novel rows learn from $\mathcal{L}^{\mathcal{T}}_{N}$; the shared trunk
is shaped by $\mathcal{L}_{\rm con}$ and limited by the drift $U_{\mathcal{T}}$ of the base outputs against the source detector,
which must stay within the budget $\epsilon$. The base rows receive no
gradient from $\mathcal{L}^{\mathcal{T}}_{N}$ or $\mathcal{L}_{\rm con}$ (Lemma~\ref{lem:rows}); the guidance module $g$ and the
detector are updated in alternation.}
\label{fig:pipeline}
\end{figure*}

%% file: tab_voc.tex
\begin{tabular}{lccccc}
\toprule
Method & $K{=}1$ & $K{=}2$ & $K{=}3$ & $K{=}5$ & $K{=}10$ \\
\midrule
Fine-tune all & 2.9 / 14.7 & 6.4 / 15.3 & 7.6 / 22.9 & 7.6 / 25.4 & 8.8 / 32.6 \\
Frozen (iTFA) & 80.2 / 8.4 & 80.2 / 4.5 & 80.2 / 9.1 & 80.2 / 4.7 & 80.2 / 6.2 \\
LwF $\lambda{=}1$ & 64.4 / 16.6 & 64.5 / 17.6 & 61.5 / 24.3 & 61.1 / 29.3 & 61.0 / 35.6 \\
LwF $\lambda{=}10$ & 71.5 / 16.8 & 70.5 / 19.0 & 68.0 / 24.7 & 67.4 / 28.6 & 67.5 / 35.0 \\
LwF $\lambda{=}100$ & 77.3 / 15.8 & 76.9 / 17.0 & 76.2 / 23.1 & 76.2 / 28.7 & 76.1 / 35.6 \\
LwF $\lambda{=}1000$ & 79.2 / 15.2 & 79.1 / 13.1 & 79.1 / 20.2 & 79.2 / 22.0 & 79.5 / 33.3 \\
\midrule
Budget w/o guidance, $\epsilon{=}1$ & 69.4 / 11.0 & 66.0 / 13.3 & 64.4 / 18.0 & 66.9 / 23.0 & 69.6 / 30.5 \\
Budget w/o guidance, $\epsilon{=}0.5$ & 76.6 / 11.9 & 76.7 / 12.7 & 74.9 / 19.7 & 77.7 / 22.6 & 78.9 / 29.3 \\
\textbf{Ours}, $\epsilon{=}2$ & 63.6 / 16.5 & 63.1 / 15.1 & 62.0 / 23.9 & 63.8 / 30.2 & 65.0 / 36.6 \\
\textbf{Ours}, $\epsilon{=}1$ & 70.8 / 17.8 & 71.9 / 19.5 & 70.1 / 27.8 & 72.0 / 32.4 & 73.2 / 38.2 \\
\textbf{Ours}, $\epsilon{=}0.5$ & 77.7 / 20.8 & 77.1 / 19.4 & 76.4 / 27.6 & 77.9 / 30.9 & 78.6 / 35.0 \\
\textbf{Ours}, $\epsilon{=}0.25$ & 79.5 / 20.0 & 79.7 / 14.7 & 79.6 / 22.8 & 80.0 / 20.8 & 80.1 / 27.2 \\
\bottomrule
\end{tabular}

%% file: tab_voc_gain.tex
\begin{tabular}{lccccccccccccccccc}
\toprule
 & \multicolumn{5}{c}{Split 1} & \multicolumn{5}{c}{Split 2} & \multicolumn{5}{c}{Split 3} & & \\
\cmidrule(lr){2-6} \cmidrule(lr){7-11} \cmidrule(lr){12-16}
$K$ & 1 & 2 & 3 & 5 & 10 & 1 & 2 & 3 & 5 & 10 & 1 & 2 & 3 & 5 & 10 & Mean & Wins \\
\midrule
\textbf{Ours}, $\epsilon{=}0.25$ & +3.9 & -- & -- & -- & -- & -- & -- & -- & -- & -- & -- & -- & -- & -- & -- & +3.91 & 1/1 \\
\textbf{Ours}, $\epsilon{=}0.5$ & +7.0 & +9.2 & +8.4 & +11.4 & +3.5 & -0.6 & +0.2 & +2.6 & +4.2 & -1.4 & +5.6 & +0.4 & +2.9 & +2.3 & +0.7 & +3.76 & 13/15 \\
\textbf{Ours}, $\epsilon{=}1$ & +2.2 & +6.8 & +5.5 & +5.3 & +3.5 & -3.0 & -1.6 & +0.1 & +3.5 & +1.8 & +0.1 & -1.7 & +3.3 & -1.0 & +2.1 & +1.79 & 11/15 \\
\textbf{Ours}, $\epsilon{=}2$ & +1.9 & -4.4 & -0.7 & -4.1 & -0.7 & -5.8 & -4.1 & -6.1 & +0.5 & -0.1 & -0.8 & -3.5 & +1.6 & +1.9 & +1.8 & -1.50 & 5/15 \\
w/o guidance, $\epsilon{=}0.5$ & -9.3 & -8.9 & -6.1 & -4.3 & -4.1 & -2.7 & +0.2 & -0.6 & -1.5 & -- & -4.1 & -4.5 & -3.1 & -4.2 & -3.0 & -4.01 & 1/14 \\
w/o guidance, $\epsilon{=}1$ & -10.9 & -11.6 & -10.2 & -9.6 & -6.3 & -3.7 & -1.6 & -4.5 & -5.3 & -6.8 & -6.8 & -4.2 & -8.3 & -7.8 & -3.4 & -6.73 & 0/15 \\
\bottomrule
\end{tabular}

%% file: tab_coco.tex
\begin{tabular}{lcccc}
\toprule
Method & $K{=}1$ & $K{=}5$ & $K{=}10$ & $K{=}30$ \\
\midrule
Fine-tune all & 5.9 / 3.5 & 5.6 / 9.7 & 6.6 / 11.7 & 6.2 / 16.8 \\
Frozen (iTFA) & 42.2 / 2.2 & 42.2 / 4.4 & 42.0 / 5.4 & 42.1 / 7.5 \\
LwF $\lambda{=}10$ & 29.6 / 3.5 & 29.1 / 9.9 & 28.3 / 11.3 & 26.9 / 17.1 \\
LwF $\lambda{=}100$ & 35.4 / 4.1 & 36.4 / 10.2 & 35.7 / 12.0 & 35.4 / 17.3 \\
LwF $\lambda{=}1000$ & 38.4 / 4.3 & 39.1 / 9.3 & 39.0 / 10.8 & 39.9 / 15.7 \\
LwF $\lambda{=}10000$ & 37.1 / 3.4 & 38.4 / 6.8 & 37.7 / 7.3 & 40.1 / 8.1 \\
\midrule
Budget w/o guidance, $\epsilon{=}0.5$ & 35.9 / 4.4 & 36.8 / 10.1 & 37.2 / 11.3 & 39.2 / 16.0 \\
\textbf{Ours}, $\epsilon{=}0.5$ & 36.5 / 4.1 & 38.3 / 9.6 & 39.2 / 11.1 & 40.2 / 15.7 \\
\textbf{Ours}, $\epsilon{=}0.25$ & 40.7 / 4.3 & 41.5 / 9.2 & 41.5 / 10.6 & 41.9 / 11.1 \\
\bottomrule
\end{tabular}

%% file: tab_detr.tex
\begin{tabular}{lcccccc}
\toprule
 & \multicolumn{3}{c}{VOC split 1 (bAP / nAP)} & \multicolumn{3}{c}{COCO (bAP / nAP)} \\
\cmidrule(lr){2-4}\cmidrule(lr){5-7}
Method & $K{=}1$ & $K{=}5$ & $K{=}10$ & $K{=}1$ & $K{=}5$ & $K{=}10$ \\
\midrule
Frozen (iTFA) & 75.9 / 6.3 & 75.9 / 9.0 & 75.8 / 15.3 & 36.3 / 1.2 & 36.2 / 2.2 & 36.2 / 3.0 \\
\midrule
LwF $\lambda{=}10$ & 73.7 / 8.6 & 74.3 / 15.3 & 74.3 / 16.3 & 34.3 / 1.6 & 34.2 / 4.1 & 34.0 / 5.9 \\
LwF $\lambda{=}100$ & 75.1 / 7.4 & 75.3 / 13.3 & 75.3 / 15.5 & 35.7 / 1.4 & 35.9 / 3.0 & 35.7 / 4.0 \\
LwF $\lambda{=}1000$ & 75.8 / 8.7 & 75.9 / 9.0 & 75.8 / 13.4 & 36.1 / 1.3 & 36.2 / 2.5 & 36.1 / 3.3 \\
iDETR-KD $s{=}1$ & 75.2 / 9.4 & 75.1 / 15.6 & 74.9 / 16.8 & 33.7 / 1.6 & 34.0 / 4.6 & 33.5 / 6.4 \\
iDETR-KD $s{=}10$ & 75.6 / 7.4 & 75.5 / 14.3 & 75.3 / 16.2 & 35.4 / 1.5 & 35.5 / 4.0 & 35.3 / 5.4 \\
\midrule
\textbf{Ours} $\mu{=}0.1$ & 73.6 / 9.5 & 74.5 / 16.3 & 74.4 / 17.3 & 30.8 / 1.6 & 31.5 / 4.9 & 31.6 / 6.8 \\
\textbf{Ours} $\mu{=}0.316$ & 74.9 / 8.6 & 74.9 / 15.9 & 74.6 / 16.9 & 31.9 / 1.6 & 32.5 / 4.9 & 32.2 / 6.7 \\
\textbf{Ours} $\mu{=}1$ & 75.4 / 8.0 & 75.3 / 15.3 & 75.1 / 16.3 & 34.3 / 1.5 & 34.2 / 4.6 & 34.0 / 6.4 \\
\textbf{Ours} $\mu{=}3.16$ & 75.7 / 7.9 & 75.6 / 12.6 & 75.6 / 15.2 & 35.6 / 1.5 & 35.6 / 3.9 & 35.6 / 5.4 \\
\textbf{Ours} $\mu{=}10$ & 75.8 / 9.0 & 75.8 / 10.4 & 75.9 / 13.7 & 36.0 / 1.4 & 36.1 / 2.9 & 36.0 / 4.0 \\
\bottomrule
\end{tabular}

%% file: app_theory.tex
\section{Proofs}\label{A:theory}
\makeatletter
\newcommand{\appnumber}[1]{\setcounter{#1}{0}\expandafter\def\csname the#1\endcsname{A\arabic{#1}}%
  \expandafter\def\csname theH#1\endcsname{A.\arabic{#1}}}
\newcommand{\mainnumber}[2]{\addtocounter{#1}{-1}\begingroup\expandafter\def\csname the#1\endcsname{#2}%
  \expandafter\def\csname theH#1\endcsname{main.#2}}
\newcommand{\mainref}[2]{\phantomsection\protected@edef\@currentlabel{#2}\label{#1}}%
\makeatother
\appnumber{theorem}\appnumber{lemma}\appnumber{proposition}\appnumber{corollary}\appnumber{assumption}%
\appnumber{definition}\appnumber{remark}

{Here, we provide proofs for the results stated in Sec.~\ref{sec:theory}. For each proof, we restate
conditions if they are necessary and/or implicitly assumed in the main text. We also introduce additional corollaries and
propositions that support the proofs, and remarks that discuss the results further.}\mainref{A:eq:P}{2}

{}
\subsection{Where forgetting can come from}

\begin{proof}[Proof of Lemma~1]\leavevmode\mainref{A:lem:rows}{1}%
{If $\cL^{\cT}_{N}$ depends on $\theta$ only through $(s_N,b)$ with the anchor assignment computed without
gradient, and $\cL_{\rm con}$ depends on $\theta$ only through $h_\phi$, then $W_B$ itself moves only through the drift
term $U$, which pulls it towards $W_B^{\cS}$, and through weight decay if applied to it.}
$F$ is a function of $(s_N,b,h_\phi)$, and none of them depends on $W_B$: $s_N$ and $h_\phi$ are computed from
$(\phi,W_N)$ and $b$ from $\phi$. Hence $\partial F/\partial W_B=0$, and in a step on
$F+\mu U$ with decoupled weight decay the only updates of $W_B$ are $-\eta\mu\nabla_{W_B}U$ and the decay.
\end{proof}
{}

\begin{corollary}[Hard freeze]\label{A:cor:freeze}
{In addition, if the shared trunk} $\phi$ is frozen (only $W_N$ trains), then $f_{\theta;B}(\cdot)=f_{\thS;B}(\cdot)$
everywhere, so $U_\cS=U_\cT=0$ and $R_\cS(\theta)=R_\cS(\thS)$, {where $R_\cS$ is the base-class risk introduced
in Theorem~\ref{thm:drift}}. Hard freezing is the $\epsilon=0$ end of \eqref{A:eq:P}.
\end{corollary}

\subsection{Output drift controls base forgetting}

{}
\noindent\mainref{A:ass:lip}{1}{The box outputs $b\in\R^{A\times D}$ are the distribution-focal box logits for YOLO11
(four coordinates with 16 bins each, so $D=64$) and the four box coordinates for Deformable DETR ($D=4$).} {}{Assumption~\ref{A:ass:lip} holds for the losses we use; we give the constant $L$ for each part of the
loss, first for the unweighted norm $\|z\|=\frac1A\sum_a d_a(z)$, the drift averaged uniformly over the anchors.
In particular, for the classification loss, with the assignment of anchors to objects held fixed, the binary
cross-entropy of a logit changes by at most the change of that logit, since its derivative $\sigma(z)-y$ lies in
$[-1,1]$; hence $L=1$. For the box regression loss (YOLO11), the distribution-focal loss is a cross-entropy over the
bins of each coordinate; its gradient with respect to the bin logits is $p-e_y$, the predicted bin probabilities minus
the one-hot target, whose $\ell_1$ norm is at most 2, so the loss changes by at most twice the change of the logits;
hence $L=2$. For IoU-type box losses (Deformable DETR), $L$ is finite only on boxes of a minimum size and grows as that
size shrinks. Finally, for the weighted norm, a loss with constant $L_0$ in the unweighted norm satisfies
Assumption~\ref{A:ass:lip} with $L=L_0\sup_x\kappa(x)$ (Remark~\ref{A:rem:weighted}).}

{}

\begin{proof}[Proof of Theorem~1]\leavevmode\mainref{A:thm:drift}{1}\mainref{A:eq:drift}{3}%
{Let $g_\theta(x)=\|f_{\theta;B}(x)-f_{\thS;B}(x)\|_{\omega(x)}$ be the drift of $\theta$ on image $x$, so that
$\cG=\{g_\theta:\theta\in\Theta\}$.} For each $(x,y)$, Assumption~\ref{A:ass:lip} gives
{$|\ell(f_{\theta;B}(x),y)-\ell(f_{\thS;B}(x),y)|\le L\|f_{\theta;B}(x)-f_{\thS;B}(x)\|_{\omega(x)}=L\,g_\theta(x)$,
and therefore, since $a\le|a|$,} $\ell(f_{\theta;B}(x),y)-\ell(f_{\thS;B}(x),y)\le L\,g_\theta(x)$.
Taking the expectation over $\cS$ gives the first inequality in \eqref{A:eq:drift}, {
\[R_\cS(\theta)-R_\cS(\thS)=\E_{(x,y)\sim\cS}\big[\ell(f_{\theta;B}(x),y)-\ell(f_{\thS;B}(x),y)\big]\le L\,\E_\cS g_\theta=L\,U_\cS(\theta).\]}%
The second follows from
\[U_\cS(\theta)=\E_\cS g_\theta\le\E_\cT g_\theta+|\E_\cS g_\theta-\E_\cT g_\theta|\le U_\cT(\theta)+D_\cG(\cS,\cT).\qedhere\]
\end{proof}

\par\medskip\noindent\textbf{Theorem~1, finite sample.} \emph{Under Assumption~\ref{A:ass:lip}, {let the drift be
bounded by a constant $M$ independent of $\theta$ and $x$, $0\le g_\theta(x)\le M$ for all $\theta$ and $x$.} If
$\hat U_n$ is the empirical drift on $n$ i.i.d.\ draws from $\cT$, then with probability at least $1-\delta$,
simultaneously for all $\theta\in\Theta$,}
\begin{equation}\label{A:eq:drift-n}
R_\cS(\theta)-R_\cS(\thS)\;\le\;L\Big(\hat U_n(\theta)+2\,\mathfrak R_n(\cG)+M\sqrt{\tfrac{\log(1/\delta)}{2n}}
+D_\cG(\cS,\cT)\Big),
\end{equation}
\emph{where $\mathfrak R_n(\cG)$ is the Rademacher complexity of $\cG$ under $\cT$ {\cite{bartlett2002rademacher}
and $D_\cG(\cS,\cT)=\sup_{g\in\cG}|\E_\cS g-\E_\cT g|$ is the source--target discrepancy of Theorem~1}.}
\begin{proof}[Proof of the finite-sample form]
{By \eqref{A:eq:drift}, $R_\cS(\theta)-R_\cS(\thS)\le L\big(\E_\cT g_\theta+D_\cG(\cS,\cT)\big)$, and} the standard uniform deviation bound for $[0,M]$-valued classes
({e.g., Theorem~3.3 in~\cite{mohri2018foundations}}) gives, with probability at least $1-\delta$,
$\E_\cT g_\theta\le\hat U_n(\theta)+2\mathfrak R_n(\cG)+M\sqrt{\log(1/\delta)/(2n)}$ for all $\theta$; substitute this bound.
\end{proof}
{}

\begin{remark}\label{A:rem:thm1}
(i) The bound controls the surrogate base risk, not mAP: ranking metrics are not Lipschitz in the outputs.
(ii) $D_\cG$ vanishes when $\cT=\cS$ and is small when the target images exercise the same base-output behaviour as
the source images. {The bound holds whatever $\cT$ is; what $\cT$ changes is how tight it is. The drift on
$\cT$ constrains the base outputs only on the kinds of input that $\cT$ contains. In our benchmarks the $K$-shot images
are natural images that also contain unlabelled base objects, so the base outputs are exercised on base objects. If the
$K$-shot images contained no base objects, $U_\cT$ would constrain the base outputs mainly on background and novel
objects, $D_\cG$ could be large, and a small budget would then guarantee little about the base classes. {In
practice the drift on background and novel objects already constrains the base outputs substantially: in VOC
split~1 at $K=1$, the $K$-shot images contain no base object (Table~\ref{tab:neg_audit}), yet at $\epsilon=0.5$ the adapted
models keep 77.6 of the source's 79.9 bAP50 (Table~\ref{tab:voc_splits}).} {$D_\cG$ cannot be computed without source
data, as for any source-free method, so the guarantee remains conditional on it.}}
(iii) The drift is measured on $\cT$ only, {so the budget can be enforced without source data: $\thS$ is the
only source information used. The bound itself still contains $D_\cG$, which depends on $\cS$.}
(iv) Joint decoding adds a second failure mode that \eqref{A:eq:drift} does not cover: novel boxes that outrank base boxes
(``hallucinations''). {Section~\ref{A:sec:nce} shows that the guidance loss bounds how often a negative,
which can be a base object, outranks the object in the guidance's feature space; this is related to, but not the same
as, the ranking of detection scores.}
{(v) Parameter-space penalties such as $\ell_2$-SP~\cite{li2018l2sp} bound the change of the outputs for
every input, and so avoid the $D_\cG$ term. However, their bound is multiplied by the product of the spectral norms of
all layers (Lemma~2 in~\cite{neyshabur2018pacbayes}). For a deep detector this product is
very large. For our YOLO11s source model (VOC split~1), it is about $10^{11}$ over the 26 trained convolutions on the
deepest path of the neck and head, with batch normalisation folded in. The bound then allows almost any change of the
outputs. The output-drift budget instead constrains a quantity that is small and measurable on $\cT$.}
\end{remark}

\begin{corollary}[Source-feature access]\label{A:cor:features}
Suppose the backbone $\psi$ is frozen during adaptation, as in our detectors, so that the base outputs
$f_{\theta;B}(x)$ depend on $x$ only through $\psi(x)$, and the source owner releases the features
$\psi(x_1),\dots,\psi(x_m)$ of $m$ i.i.d.\ source images, but no image. Let
$\hat U^{\cS}_m(\theta)=\frac1m\sum_{i}\|f_{\theta;B}(x_i)-f_{\thS;B}(x_i)\|_{\omega(x_i)}$ (computable from
$\psi(x_i)$ alone, as are the weights, which are functions of the source outputs). If {the drift is
bounded by a constant $M$ independent of $\theta$ and $x$, $0\le g_\theta(x)\le M$ for all $\theta$ and $x$,} then with probability at least $1-\delta$, simultaneously for all $\theta\in\Theta$,
\begin{equation}\label{A:eq:drift-feat}
R_\cS(\theta)-R_\cS(\thS)\;\le\;L\Big(\hat U^{\cS}_m(\theta)+2\,\mathfrak R^{\cS}_m(\cG)+M\sqrt{\tfrac{\log(1/\delta)}{2m}}\Big),
\end{equation}
with $\mathfrak R^{\cS}_m(\cG)$ the Rademacher complexity of $\cG$ under $\cS$. The discrepancy $D_\cG(\cS,\cT)$ no
longer appears, and every term on the right is computable without source images. Budgeting $\hat U^{\cS}_m$ instead
of $\hat U_n$ in \eqref{A:eq:P} gives a guarantee of the form of Theorem~\ref{A:thm:lagr} with no source--target term.
\end{corollary}
\begin{proof}
$g_\theta(x)$ depends on $x$ only through $\psi(x)$, so $\hat U^{\cS}_m(\theta)$ is the empirical mean of
$g_\theta$ on an i.i.d.\ sample of $\cS$. Apply the first inequality of \eqref{A:eq:drift} and the uniform deviation
bound used for \eqref{A:eq:drift-n}, now under $\cS$.
\end{proof}
\noindent Releasing features is weaker than releasing nothing (features can be partly inverted, and they must be
stored), but no image leaves the source.

\begin{remark}[Weighted drift]\label{A:rem:weighted}
The unnormalised weights $\pi_a(x)=\max_c\sigma\big(s^{\cS}_{B,a,c}(x)\big)\in(0,1)$ are the source model's
confidence that an anchor is a base object. {They are computed from the outputs of the frozen source
model on image $x$, so they stay fixed during adaptation: the adapted model $\theta$ cannot lower its drift by moving
weight to the anchors where it changes least. The weights are also strictly positive, so $\|\cdot\|_{\omega(x)}$ is a
norm for every $x$, and the drift is a weighted distance between the base outputs of $\theta$ and those of the source
model.}
{With uniform weights, $\omega_a=1/A$, the weighted drift equals the unweighted one, $\|z\|=\frac1A\sum_ad_a(z)$;
the two also agree when the drift is the same at every anchor, so $\epsilon$ is in the same units as an unweighted
budget. In practice the two differ, because the weighted drift reflects mainly the anchors of base objects.
To compare the two norms, let $\kappa(x)=\overline{\omega(x)}/\min_a\omega_a(x)$, the mean weight over the minimum weight.
Since the weights sum to one, $\overline{\omega(x)}=1/A$, and
\[\|z\|_{\omega(x)}=\sum_a\omega_a(x)\,d_a(z)\;\ge\;\min_a\omega_a(x)\sum_a d_a(z)=A\min_a\omega_a(x)\,\|z\|=\frac{\|z\|}{\kappa(x)},\]
so $\|z\|\le\kappa(x)\,\|z\|_{\omega(x)}$, and} a loss that is $L_0$-Lipschitz in $\|\cdot\|$ is
$L_0\kappa(x)$-Lipschitz in $\|\cdot\|_{\omega(x)}$. {The weighting therefore has a cost
and a benefit. The cost is a larger constant: $L$ grows by the factor $\kappa(x)$, which is large when some anchors, typically
background ones, have very small weights; this is one reason the bound is loose. The benefit is that a large drift on
the few anchors of base objects is not averaged away by the many background anchors, as it is under uniform weights.

In our implementation, the weights are normalised over a training mini-batch rather than per image. For a
training mini-batch $\mathcal B$, with weight mass $m_i=\sum_a\pi_a(x_i)$ and per-image weighted drift $U_i$ for each
$x_i\in\mathcal B$, the computed drift is $\sum_{i\in\mathcal B}m_iU_i/\sum_{i\in\mathcal B}m_i$, an average of the
per-image drifts weighted by their mass, whereas $U_P$ averages them uniformly; the two coincide when all images have
the same weight mass. The drift that is checked against the budget is computed in the same way over blocks of 16
un-augmented $K$-shot images (4 for Deformable DETR), and the blocks are then averaged over images.}
\end{remark}

\paragraph{From drift to ranking.} Theorem~\ref{A:thm:drift} controls a surrogate risk, whereas AP is a ranking metric.
Two facts connect $\epsilon$ to the ranking. First, under joint decoding each box takes its arg-max class over base and
novel rows, so the base-AP loss splits exactly into a \emph{drift} part and an \emph{interference} part,
\begin{equation}\label{A:eq:split}
\mathrm{bAP}(\thS)-\mathrm{bAP}(\theta)=\underbrace{\mathrm{bAP}(\thS)-\mathrm{bAP}_{B}(\theta)}_{\text{drift}}
+\underbrace{\mathrm{bAP}_{B}(\theta)-\mathrm{bAP}(\theta)}_{\text{interference}},
\end{equation}
where $\mathrm{bAP}_B$ scores every box with the base rows only. With independent sigmoids and class-wise NMS,
$\mathrm{bAP}_B(\theta)$ is a function of the base outputs $f_{\theta;B}(\cdot)$ alone, so the drift part vanishes when
$f_{\theta;B}$ is unchanged (Corollary~\ref{A:cor:freeze}), whatever the novel rows do; the interference part is caused by novel
scores that outrank base scores and is what the guidance acts on ({Section~\ref{A:sec:nce}}). Second, the drift part is controlled by
the source model's score margins:

\begin{proof}[Proof of Proposition~1]\leavevmode\mainref{A:prop:margin}{1}%
{As in Proposition~1, $z_i$ is the source logit of candidate detection $i$ for class $c$ and adaptation
changes it to $z_i+\eta_i$; $\bar\eta_\cP$ and $\bar\eta_\cN$ are the mean $|\eta_i|$ over the true positives $\cP$ and the
false positives $\cN$. A pair $(p,n)\in\cP\times\cN$ is ranked correctly when the true positive scores strictly higher than the false
positive, and wrongly otherwise (a tie counts as wrong). The source therefore ranks it correctly when $z_p>z_n$, so
$\mathrm{AUC}(\thS)=|\{(p,n):z_p-z_n>0\}|/(|\cP||\cN|)$. Every pair satisfies exactly one of $z_p-z_n>0$ and
$z_p-z_n\le0$, hence
\[m_c(0)=\frac{|\{(p,n):z_p-z_n\le0\}|}{|\cP||\cN|}=1-\frac{|\{(p,n):z_p-z_n>0\}|}{|\cP||\cN|}=1-\mathrm{AUC}(\thS).\]
The bound to prove is
\begin{equation}\label{A:eq:margin}
\mathrm{AUC}(\thS)-\mathrm{AUC}(\theta)\;\le\;m_c(2t)-m_c(0)\;+\;\frac{\bar\eta_\cP+\bar\eta_\cN}{t}.
\end{equation}}%
{Let $\mathcal W$ be the set of pairs that the source ranks correctly and the adapted model ranks wrongly,
and $\mathcal I$ the set of pairs that the source ranks wrongly and the adapted model ranks correctly. All other pairs keep
their ranking, so
\[\mathrm{AUC}(\thS)-\mathrm{AUC}(\theta)=\frac{|\mathcal W|-|\mathcal I|}{|\cP||\cN|}\le\frac{|\mathcal W|}{|\cP||\cN|}.\]
A pair $(p,n)\in\mathcal W$ has $z_p>z_n$ and $z_p+\eta_p\le z_n+\eta_n$, hence
\[0<z_p-z_n\le\eta_n-\eta_p\le|\eta_p|+|\eta_n|.\]
Fix $t>0$ and split $\mathcal W$ into $\mathcal W_1$, the pairs with $|\eta_p|\le t$ and $|\eta_n|\le t$, and $\mathcal W_2$, the pairs
with $|\eta_p|>t$ or $|\eta_n|>t$. A pair in $\mathcal W_1$ has $0<z_p-z_n\le2t$, so
\[|\mathcal W_1|\le|\{(p,n):0<z_p-z_n\le2t\}|=\big(m_c(2t)-m_c(0)\big)\,|\cP||\cN|.\]
A pair in $\mathcal W_2$ has a true positive with $|\eta_p|>t$ or a false positive with $|\eta_n|>t$, so
$|\mathcal W_2|\le|\{p:|\eta_p|>t\}|\,|\cN|+|\cP|\,|\{n:|\eta_n|>t\}|$. Markov's inequality states that a nonnegative random variable $X$ satisfies
$\Pr[X\ge t]\le\E X/t$ for every $t>0$ (e.g., Appendix~C.4 in \cite{mohri2018foundations}). Applied to $X=|\eta_p|$
with $p$ drawn uniformly at random from the true positives $\cP$, so that $\E X=\bar\eta_\cP$, it gives
$|\{p:|\eta_p|>t\}|\le|\cP|\,\bar\eta_\cP/t$. Directly: every $p$ with $|\eta_p|>t$ contributes more than $t$ to
$\sum_p|\eta_p|=|\cP|\,\bar\eta_\cP$, so there are at most $|\cP|\,\bar\eta_\cP/t$ of them. Likewise $|\{n:|\eta_n|>t\}|\le|\cN|\,\bar\eta_\cN/t$; hence
$|\mathcal W_2|\le|\cP||\cN|\,(\bar\eta_\cP+\bar\eta_\cN)/t$. Since $|\mathcal W|=|\mathcal W_1|+|\mathcal W_2|$,
\[\mathrm{AUC}(\thS)-\mathrm{AUC}(\theta)\le\frac{|\mathcal W_1|+|\mathcal W_2|}{|\cP||\cN|}\le m_c(2t)-m_c(0)+\frac{\bar\eta_\cP+\bar\eta_\cN}{t}.\qedhere\]}%
\end{proof}
{}

\begin{remark}[{What the margin profile explains}]
{As stated in \eqref{A:eq:margin}, the loss of ranking quality of class $c$, i.e.,
$\mathrm{AUC}(\thS)-\mathrm{AUC}(\theta)$, is bounded by $m_c(2t)-m_c(0)+(\bar\eta_\cP+\bar\eta_\cN)/t$ for every $t>0$.
The bound has two ingredients. The drift on the detections, $\bar\eta_\cP$ on the true positives and
$\bar\eta_\cN$ on the false positives, is a class-logit drift on the anchors that become detections, which are the
anchors the weighted drift of Remark~\ref{A:rem:weighted} emphasises. The margin profile $m_c$ is a property of the
source model only: $m_c(2t)-m_c(0)$ is the fraction of pairs $(p,n)$ that the source ranks correctly with a margin
$z_p-z_n$ of at most $2t$. When neither logit of a pair moves by more than $t$, only such pairs can change their
ranking, since the margin can shrink by at most $|\eta_p|+|\eta_n|\le2t$; a pair with a larger margin can change
its ranking only if one of its two logits moves by more than $t$, which the second term bounds. Since \eqref{A:eq:margin} holds for every $t>0$, $\mathrm{AUC}(\thS)-\mathrm{AUC}(\theta)$ is at most the minimum over
$t>0$ of its right-hand side. For given drifts $\bar\eta_\cP$ and $\bar\eta_\cN$, this minimum is small when
$m_c(2t)-m_c(0)$ is small for small $t$, i.e., when few pairs are ranked correctly by the source with a small margin,
and larger when many are. The same drift therefore gives a smaller bound on the loss of AUC for a source model with
large margins than for one with small margins.
The bound is stated in terms of $\bar\eta_\cP$ and $\bar\eta_\cN$, not of the budget $\epsilon$.}
\end{remark}

\begin{remark}[What is guaranteed, and what is measured]\label{A:rem:scope}
{The analysis does not bound the loss of base AP; it bounds a surrogate risk and explains how drift costs ranking.
We separate four levels. (i) \emph{Guaranteed.} The search returns a model that meets $U_\cT(\theta)\le\epsilon$: the drift is
measured on the trained model itself, not assumed (the few seeds that end slightly over the budget after the extra
search step are reported in Sec.~\ref{A:budgetimpl} and Sec.~\ref{A:size}). Theorem~\ref{thm:drift} then bounds the increase of the base
surrogate risk of that model by $L(\epsilon+D_\cG(\cS,\cT))$; it holds for any $\theta$ and needs no optimality of the
training. The surrogate risk includes the localisation loss, which is why $U_\cT$ includes the box outputs.
(ii) \emph{Exact.} The loss of base AP splits exactly into a drift part and an interference part \eqref{A:eq:split}, and
the drift part vanishes at $\epsilon=0$, whatever the novel rows do. Measured over the 75 VOC models of
Sec.~\ref{A:where}, the interference part is at most 0.9 points in every setting (Table~\ref{tab:interf}).
(iii) \emph{Explained.} Proposition~\ref{A:prop:margin} shows how drift on the detections turns into a loss of ranking.
Its bound is worst-case over the direction of the drift, while adaptation shifts the logits of the true and false
positives of a class together: the mean logit change is about 2, yet only 1.5--4.5\% of the pairs are reordered
(Sec.~\ref{A:where}). The bound is therefore loose in size (0.83--0.98 against a measured loss of AUC of
0.015--0.045), but it orders the loss of base AP: Spearman 0.82, 0.70 and 0.85 within the three methods and 0.90
across all 75 models (Table~\ref{tab:driftap}). The proposition holds the detections fixed; re-scoring the source
model's fixed detections with the adapted model orders the true loss of base AP with correlations 0.91--0.98
(Table~\ref{tab:driftap}), so changes of candidates, boxes and suppression are second-order in our experiments.
(iv) \emph{Measured.} At every $K$, for both detectors, base AP rises as the drift on the $K$-shot images falls
(Sec.~\ref{A:mucontrol}, Fig.~\ref{fig:mucontrol}), and halving $\epsilon$ halves the drift on held-out source images
(Sec.~\ref{sec:results}). DBOD thus certifies the drift and the surrogate risk, and controls base AP
empirically; predicting the size of the AP loss would need a bound that uses the direction of the drift.}
\end{remark}

\subsection{The constrained problem}
Let $\Lambda(\theta,\mu)=F(\theta)+\mu\,(U_\cT(\theta)-\epsilon)$, $\mu\ge0$. The following holds without any convexity.

\begin{proof}[Proof of Theorem~2]\leavevmode\mainref{A:thm:lagr}{2}%
{Here $\hat\theta$ is a $\delta$-minimiser, i.e.\ $\Lambda(\hat\theta,\mu)\le\inf_\theta\Lambda(\theta,\mu)+\delta$, with
slack $\xi(\hat\theta)=\epsilon-U_\cT(\hat\theta)$. Let $\theta$ be any feasible point, $U_\cT(\theta)\le\epsilon$. Since $\hat\theta$ is a $\delta$-minimiser and
$\mu(U_\cT(\theta)-\epsilon)\le0$,
\begin{equation}\label{A:eq:lagr-star}
F(\hat\theta)+\mu\big(U_\cT(\hat\theta)-\epsilon\big)\le F(\theta)+\mu\big(U_\cT(\theta)-\epsilon\big)+\delta\le F(\theta)+\delta.
\end{equation}
\noindent\emph{(a)} The outer inequality of \eqref{A:eq:lagr-star} is $F(\hat\theta)+\mu\big(U_\cT(\hat\theta)-\epsilon\big)\le F(\theta)+\delta$.
Moving the term $\mu\big(U_\cT(\hat\theta)-\epsilon\big)$ to the right-hand side and using $\xi(\hat\theta)=\epsilon-U_\cT(\hat\theta)$ gives
\[F(\hat\theta)\le F(\theta)+\delta-\mu\big(U_\cT(\hat\theta)-\epsilon\big)=F(\theta)+\delta+\mu\,\xi(\hat\theta).\]
This holds for
every feasible $\theta$, and the infimum of $F(\theta)$ over feasible $\theta$ is $P^\star(\epsilon)$ in \eqref{A:eq:P}, so
$F(\hat\theta)\le P^\star(\epsilon)+\delta+\mu\,\xi(\hat\theta)$.

\noindent\emph{(b)} Moving instead $F(\hat\theta)$ to the right-hand side of the outer inequality of \eqref{A:eq:lagr-star}, and
using $F(\hat\theta)\ge\inf_\theta F$, gives
\[\mu\big(U_\cT(\hat\theta)-\epsilon\big)\le F(\theta)-F(\hat\theta)+\delta\le F(\theta)-\inf_\theta F+\delta.\] The left-hand side does not depend on $\theta$, so we can take the infimum of the
right-hand side over feasible $\theta$; the infimum of $F(\theta)$ is again $P^\star(\epsilon)$, hence
\[\mu\big(U_\cT(\hat\theta)-\epsilon\big)\le P^\star(\epsilon)-\inf_\theta F+\delta.\]
For $\mu>0$, dividing by $\mu$ gives $U_\cT(\hat\theta)-\epsilon\le\big(P^\star(\epsilon)-\inf_\theta F+\delta\big)/\mu$, which is (b).
For $\mu=0$ the last inequality reads $0\le P^\star(\epsilon)-\inf_\theta F+\delta$, which always holds and says nothing
about $U_\cT(\hat\theta)$: without a penalty, the drift of $\hat\theta$ is not controlled.

\noindent\emph{(c)} By Theorem~\ref{A:thm:drift}, $R_\cS(\hat\theta)-R_\cS(\thS)\le L\big(U_\cT(\hat\theta)+D_\cG(\cS,\cT)\big)\le
L\big(\epsilon+D_\cG(\cS,\cT)\big)$, since $\hat\theta$ is feasible. With the finite-sample bound \eqref{A:eq:drift-n} and
$\hat U_n(\hat\theta)\le\epsilon$, the same holds, with the probability stated there, up to the Rademacher and deviation
terms of \eqref{A:eq:drift-n}.}
\end{proof}

\begin{remark}[Why the search runs outside training]
{Parts (a) and (b) of Theorem~\ref{A:thm:lagr} hold for a $\delta$-minimiser of $\Lambda(\cdot,\mu)$ at one fixed $\mu$.
A common way to solve a budget problem such as \eqref{A:eq:P} without choosing $\mu$ by
hand is online dual ascent, as used in constrained learning~\cite{chamon2020pacc,chamon2023constrained}: during
training it alternates a gradient step on $\Lambda(\cdot,\mu)$ in $\theta$ with the update
$\mu\gets\max\{0,\mu+\nu\,(U_\cT(\theta)-\epsilon)\}$, with a step size $\nu>0$, so that $\mu$ increases while the drift
exceeds the budget, $U_\cT(\theta)>\epsilon$, and decreases, but not below zero, while the drift is below the
budget, $U_\cT(\theta)<\epsilon$. Since $\mu$ changes during training, the model it returns is not a
$\delta$-minimiser of $\Lambda(\cdot,\mu)$ for any single $\mu$, and neither part applies to it directly. We therefore solve \eqref{A:eq:P} with Algorithm~\ref{alg:train}
(Sec.~\ref{A:budgetimpl}), which trains each model to completion at a fixed $\mu$, so that Theorem~\ref{A:thm:lagr} applies
to every model it trains.}
\end{remark}

\begin{proof}[Proof of Proposition~2]\leavevmode\mainref{A:prop:everett}{2}%
{Here $\theta_\lambda\in\argmin_\theta F(\theta)+\lambda U_\cT(\theta)$ and $\epsilon_\lambda=U_\cT(\theta_\lambda)$.
We note that, for a fixed $\mu$, $\Lambda(\cdot,\mu)$ and $F+\mu U_\cT$ differ by the constant $\mu\epsilon$, so the exact
minimisers of $\Lambda(\cdot,\mu)$ in Theorem~\ref{A:thm:lagr} are the penalised minimisers $\theta_\lambda$ with $\lambda=\mu$.}

{\noindent\emph{(a)} At $\epsilon=\epsilon_\lambda$, problem \eqref{A:eq:P} asks for a point that
minimises $F$ over the feasible set $\{\theta:U_\cT(\theta)\le\epsilon_\lambda\}$. First, $\theta_\lambda$ is feasible,
since $U_\cT(\theta_\lambda)=\epsilon_\lambda$. Second, let $\theta$ be any feasible point, $U_\cT(\theta)\le\epsilon_\lambda$.
Since $\theta_\lambda$ minimises $F+\lambda U_\cT$ and $\lambda\ge0$,
\[F(\theta_\lambda)+\lambda\epsilon_\lambda=F(\theta_\lambda)+\lambda U_\cT(\theta_\lambda)\le F(\theta)+\lambda U_\cT(\theta)
\le F(\theta)+\lambda\epsilon_\lambda,\]
so $F(\theta_\lambda)\le F(\theta)$. Hence $\theta_\lambda$ is feasible and has the smallest $F$ among all feasible
points, i.e., it solves \eqref{A:eq:P} at $\epsilon=\epsilon_\lambda$, and
$F(\theta_\lambda)=P^\star(\epsilon_\lambda)$.}

{\noindent\emph{(b)} Let $\lambda\mapsto\epsilon_\lambda$ denote the function that maps each penalty weight $\lambda\ge0$
to the drift $\epsilon_\lambda$ of its minimiser $\theta_\lambda$, and $\lambda\mapsto F(\theta_\lambda)$ the function that maps
$\lambda$ to the objective $F(\theta_\lambda)$. We show that $\lambda\mapsto\epsilon_\lambda$ is non-increasing and
$\lambda\mapsto F(\theta_\lambda)$ is non-decreasing, i.e., that $\lambda<\lambda'$ implies $\epsilon_{\lambda'}\le\epsilon_\lambda$
and $F(\theta_\lambda)\le F(\theta_{\lambda'})$. Let $0\le\lambda<\lambda'$. Since $\theta_\lambda$ minimises
$F+\lambda U_\cT$, it does at least as well as $\theta_{\lambda'}$, and vice versa:
\begin{align*}
F(\theta_\lambda)+\lambda\epsilon_\lambda&\le F(\theta_{\lambda'})+\lambda\epsilon_{\lambda'},\\
F(\theta_{\lambda'})+\lambda'\epsilon_{\lambda'}&\le F(\theta_\lambda)+\lambda'\epsilon_\lambda.
\end{align*}
Adding the two inequalities and cancelling $F(\theta_\lambda)+F(\theta_{\lambda'})$ gives
$\lambda\epsilon_\lambda+\lambda'\epsilon_{\lambda'}\le\lambda\epsilon_{\lambda'}+\lambda'\epsilon_\lambda$, i.e.,
$(\lambda'-\lambda)(\epsilon_{\lambda'}-\epsilon_\lambda)\le0$. Since $\lambda'-\lambda>0$, $\epsilon_{\lambda'}\le\epsilon_\lambda$:
the drift does not increase with $\lambda$. The first inequality then gives
$F(\theta_\lambda)\le F(\theta_{\lambda'})+\lambda(\epsilon_{\lambda'}-\epsilon_\lambda)\le F(\theta_{\lambda'})$, because
$\lambda\ge0$ and $\epsilon_{\lambda'}-\epsilon_\lambda\le0$: the objective $F$ does not decrease with $\lambda$.}

{\noindent\emph{(c)} Let $\theta^\star$ solve \eqref{A:eq:P} at $\epsilon$ with the
budget active, $U_\cT(\theta^\star)=\epsilon$, so that $F(\theta^\star)=P^\star(\epsilon)$, and suppose that $\theta^\star$
minimises $F+\lambda U_\cT$ for some $\lambda\ge0$. We show that $(\epsilon,P^\star(\epsilon))$ lies on the lower convex hull
of the trade-off curve, i.e., that $h(\epsilon)=P^\star(\epsilon)$, where $h$ is the largest convex function with
$h\le P^\star$. Let $\epsilon'\ge0$ and let $\theta$ be any point with $U_\cT(\theta)\le\epsilon'$. Since $\lambda\ge0$ and
$\theta^\star$ minimises $F+\lambda U_\cT$,
\[F(\theta)+\lambda\epsilon'\ge F(\theta)+\lambda U_\cT(\theta)\ge F(\theta^\star)+\lambda U_\cT(\theta^\star)
=P^\star(\epsilon)+\lambda\epsilon.\]
Define the affine function $\ell(\epsilon')=P^\star(\epsilon)-\lambda(\epsilon'-\epsilon)$. Moving $\lambda\epsilon'$ to the
right-hand side, the inequality reads $F(\theta)\ge\ell(\epsilon')$. Taking the infimum over all $\theta$ with
$U_\cT(\theta)\le\epsilon'$, which is $P^\star(\epsilon')$, gives $P^\star(\epsilon')\ge\ell(\epsilon')$ for every $\epsilon'\ge0$. As $\ell$ is convex and lies below $P^\star$,
$\ell\le h$, and at $\epsilon$ this gives $P^\star(\epsilon)=\ell(\epsilon)\le h(\epsilon)\le P^\star(\epsilon)$, hence
$h(\epsilon)=P^\star(\epsilon)$, i.e., $(\epsilon,P^\star(\epsilon))$ lies on the lower convex hull of the trade-off curve.
The condition $U_\cT(\theta^\star)=\epsilon$ is needed: if the budget is not active, the same
argument places the point $(U_\cT(\theta^\star),P^\star(\epsilon))$, not $(\epsilon,P^\star(\epsilon))$, on the lower convex
hull of the trade-off curve.}
\end{proof}

\begin{remark}
{All statements above concern exact (or $\delta$-) minimisers; trained networks are approximate minimisers
of a non-convex problem, so the monotonicity of Proposition~2 holds up to optimisation error. The duality gap
$P^\star(\epsilon)-D^\star(\epsilon)$, with the dual optimum $D^\star(\epsilon)=\sup_{\mu\ge0}\inf_\theta\Lambda(\theta,\mu)$, is small
for rich parametrisations~\cite{chamon2023constrained}, which we do not reprove; our guarantees do not need it, since
Theorem~\ref{A:thm:lagr} bounds each returned model directly.}
\end{remark}

\subsection{What the contrastive guidance controls}\label{A:sec:nce}
{We use the notation of the exemplar guidance in Sec.~\ref{sec:methodpart}. Fix a novel
class $c$ and an object $k\in O_c$ with guided vector $u_{c,k}$. A positive $p\in P_{c,k}$ is the detector feature at an
anchor assigned to the object, and the negatives $n\in\mathcal Q_c$ are the highest-scoring unassigned anchors that the
source detector does not score as a base object, together with the positives of the other novel classes. With the
scores $\zeta_{c,k}(z)=\cos(u_{c,k},z)/\tau$, the contrastive loss of a positive is
\[\ell_{c,k}(p)=-\log\frac{e^{\zeta_{c,k}(p)}}{e^{\zeta_{c,k}(p)}+\sum_{n\in\mathcal Q_c}e^{\zeta_{c,k}(n)}},\]
and $\cL_{\rm con}$ is its average over classes, objects and positives. The alignment loss without negatives is
$\ell^{\rm align}_{c,k}(p)=1-\cos(u_{c,k},p)$. We say that a negative outranks the positive $p$ if
$\zeta_{c,k}(n)\ge\zeta_{c,k}(p)$.}

\begin{proposition}[InfoNCE bounds mis-ranking; alignment does not]\label{A:prop:nce}
{With the notation above, the following hold.
\begin{enumerate}
\item[(a)] For each positive $p\in P_{c,k}$ and each $\gamma\ge0$,
\begin{equation}\label{A:eq:nce-ind}
\mathbf 1\Big[\zeta_{c,k}(p)-\max_{n\in\mathcal Q_c}\zeta_{c,k}(n)\le\gamma\Big]\;\le\;\frac{\ell_{c,k}(p)}{\log(1+e^{-\gamma})}.
\end{equation}
\item[(b)] If $(c,k,p)$ is drawn with the weights of the average that defines $\cL_{\rm con}$, then
\begin{equation}\label{A:eq:nce-prob}
\Pr\Big[\zeta_{c,k}(p)\le\max_{n\in\mathcal Q_c}\zeta_{c,k}(n)\Big]\le\frac{\cL_{\rm con}}{\log2}.
\end{equation}
\item[(c)] No function of the alignment loss bounds the probability in \eqref{A:eq:nce-prob}: there are configurations
with $\ell^{\rm align}_{c,k}(p)=0$ for every positive and mis-ranking probability~$1$.
\end{enumerate}}
\end{proposition}
\begin{proof}
{\emph{(a)} Let $n^\star=\arg\max_{n\in\mathcal Q_c}\zeta_{c,k}(n)$. Dropping all negatives but $n^\star$ from the
denominator of $\ell_{c,k}(p)$ can only decrease it, so $\ell_{c,k}(p)\ge\log\big(1+e^{\zeta_{c,k}(n^\star)-\zeta_{c,k}(p)}\big)$.
If $\zeta_{c,k}(n^\star)\ge\zeta_{c,k}(p)-\gamma$, this gives $\ell_{c,k}(p)\ge\log(1+e^{-\gamma})$, and \eqref{A:eq:nce-ind} holds
with the indicator equal to 1; otherwise the indicator is 0 and $\ell_{c,k}(p)\ge0$.

\noindent\emph{(b)} Take $\gamma=0$ in \eqref{A:eq:nce-ind}, so that $\log(1+e^{-\gamma})=\log2$, and average both sides with
the weights of $\cL_{\rm con}$: the average of the indicator is the probability in \eqref{A:eq:nce-prob}, and the average
of $\ell_{c,k}(p)$ is $\cL_{\rm con}$.

\noindent\emph{(c)} Let every positive and every negative feature equal $u_{c,k}$. Then $\ell^{\rm align}_{c,k}(p)=0$ for every
positive, while $\zeta_{c,k}(p)=\zeta_{c,k}(n)$ for every negative, so every positive is outranked and the probability in
\eqref{A:eq:nce-prob} is~1.}
\end{proof}
\begin{remark}
{Empirically, replacing the contrastive loss by the alignment loss, with everything else unchanged, turns the
mean gain of $+3.8$ nAP over LwF on PASCAL VOC (YOLO11s, $\epsilon=0.5$) into a mean loss of $2.2$
(Sec.~\ref{A:guidance}), consistent with the proposition: only the negatives push background features away from
$u_{c,k}$.}
The proposition concerns feature-space ranking; the detector's novel logit is a linear read-out of the same features,
so separation in feature space is necessary for, but does not by itself guarantee, separation of the logits.
\end{remark}

%% file: app_results.tex
\section{DBOD: Implementation details}\label{A:budgetimpl}
{We provide implementation details of our DBOD below. Our code is available at \url{https://github.com/dtnguyen0304/DBOD}.}

\subsection{Trained parameters and schedules}
{\paragraph{YOLO11s.} The backbone $\psi$ is layers 0--10 of YOLO11s (5.4\,M parameters), frozen
together with all batch-normalisation statistics. The trunk $\phi$ is the neck and the detection head (4.0\,M
parameters), which are trained; the novel rows are added to the last classification convolution of each detection
scale. The rest of the recipe is given in Sec.~\ref{sec:exp}.}

{\paragraph{Deformable DETR.}\label{A:detr} On VOC every instance of Deformable DETR was trained for 750
iterations (Sec.~\ref{sec:exp}). On COCO, 750 iterations left every method at nAP below 1, so all
methods there used 3000 iterations and a learning rate of $10^{-3}$ on the class layers, with the VOC recipe otherwise.
All instances of Deformable DETR trained the same parameters, the encoder input projections and the class layers (about 5.8\,M
parameters), which are the trainable parts of Incremental-DETR.}

\begin{figure}[!htbp]
\centering
\resizebox{\linewidth}{!}{\input{fig_guidance}}
\caption{The guidance module $g$, on the one-shot cow of PASCAL VOC split~1, with the conventions of Fig.~\ref{fig:pipeline} (blue: frozen, orange: trained, green: loss). Step 1: the exemplar tokens of a labelled object. The frozen
MAE encoder sees only the $n_k$ patches that are at least half covered by the object crop (outlined; the faded patches
contain only canvas); $n_k$ varies from object to object. Because the encoder is frozen, the tokens are computed once,
before the adaptation. Step 2: $g$ maps the $n_k$ tokens to the guided vector $u_{c,k}$ in the detector's feature
space ($d=128$ for YOLO11s, 256 for Deformable DETR); padding to 196 positions with masked attention makes the output
independent of $n_k$. Step 3: the contrastive loss $\mathcal{L}_{\rm con}$ pulls the detector's features of object $k$
towards $u_{c,k}$ and away from the negatives; $g$ and the detector are updated in alternation on this loss.}\label{fig:guidance}
\end{figure}
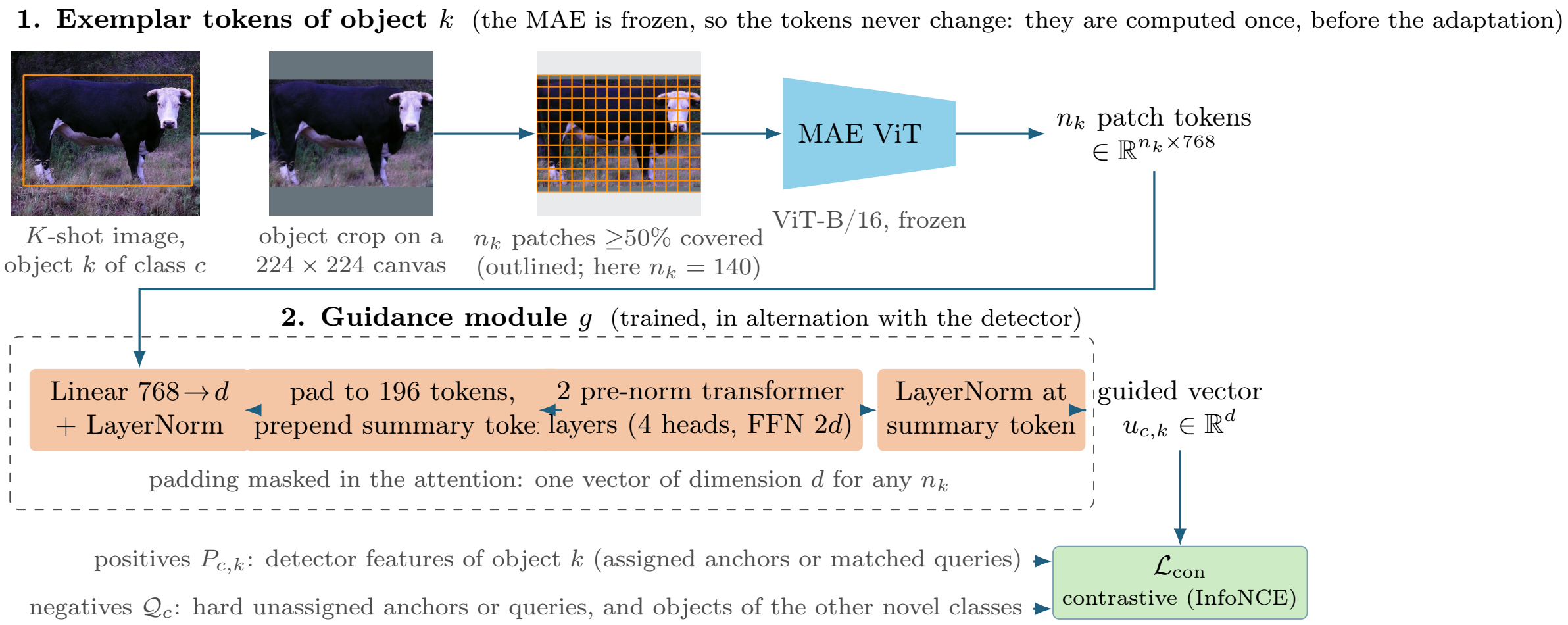

\paragraph{Guidance module.} Figure~\ref{fig:guidance} shows the design of the guidance module $g$. Each annotated
novel object is cropped and placed on a $224\times224$ canvas as described
in the paragraph ``Exemplar guidance'' (Sec.~\ref{sec:guidance}); the canvas is filled with the
ImageNet mean colour. The frozen MAE ViT-B/16 encoder processes only the $16\times16$ patches that are at least half
covered by the crop (at least four patches) and returns their 768-d output tokens after its final layer normalisation.
The number $n_k$ of these tokens depends on the size and shape of object $k$ in the canvas, between 4 and 196. Since
the MAE encoder is frozen, the tokens of an object never change; they are computed once, before the adaptation. In $g$, every token is projected to $d$ dimensions by a
linear layer followed by layer normalisation. The token sequences of all objects are padded to 196 positions, a learnt summary token is prepended, and the sequence
passes through two pre-norm transformer layers (four heads, feed-forward width $2d$, dropout $0.1$), in which the padding
positions are masked. Every object therefore gives one vector of the same dimension, whatever its $n_k$. The output at the summary token, after a final layer normalisation, is the guided vector $u_{c,k}$. The width $d$
is that of the detector's object features: for YOLO11, the input of the last classification convolution ($d=64$, 128,
256, 256 and 384 for YOLO11n, s, m, l and x); for Deformable DETR, the final decoder output of a query ($d=256$). To fit
$g$, the detector is frozen and the positives and negatives of eight training batches are collected; $g$ is then
trained on $\cL_{\rm con}$ for 500 steps before training and 100 steps every 25 iterations afterwards. Each step uses 512
positives and 2048 negatives sampled from the collected sets, and AdamW with learning rate $10^{-3}$ and weight decay
$10^{-2}$.

\subsection{Drift budget and outer search}
{The drift $U$ compares the class logits and the box outputs of the base classes (for YOLO11, the
distribution-focal box logits), weighted by the source detector's base-object confidence
(Remark~\ref{A:rem:weighted}). We observed that, on VOC split~1 with $K=10$, runs that meet a uniform-weight
budget of $0.25$ drift about $14\times$ more on base-object anchors than on average. Therefore, a uniform budget would
hide most of the change on base objects.

Algorithm~\ref{alg:train} summarises the method. The outer search trains one model to completion at each $\mu$ it
tries, with $\mu$ fixed during training, and looks for the smallest $\mu$ that meets the budget by bisection on
$\log\mu$, i.e., by repeatedly halving an interval of $\log\mu$ that contains it. Starting from a bracket
$[\mu_{\rm lo},\mu_{\rm hi}]$ ($[0.1,10]$ in our experiments), it trains a model at the geometric midpoint
$\mu=\sqrt{\mu_{\rm lo}\mu_{\rm hi}}$. If this model meets the budget, $U_\cT\le\epsilon$, the smallest feasible $\mu$ is
at most $\mu$, and $\mu$ becomes the new upper end $\mu_{\rm hi}$; otherwise it becomes the new lower end $\mu_{\rm lo}$.
Each run thus halves the bracket on a logarithmic scale; after four runs, the search returns the feasible model with
the smallest $\mu$ tried. If no $\mu$ tried meets the budget, it trains and returns a model at the top of the initial
bracket. The search is run on one training seed. The other seeds are trained at the selected $\mu$,
raised by one further step ($\times1.33$, the ratio of the final bracket) if they exceed the budget.

\begin{algorithm}[!htb]
\caption{{DBOD: drift-budgeted few-shot adaptation}}\label{alg:train}
\begin{algorithmic}[1]
\Require source detector $\thS$; $K$-shot set $\cT$; budget $\epsilon$; bracket $[\mu_{\rm lo},\mu_{\rm hi}]$; $\alpha$
\Function{Train}{$\mu$}
  \State $\theta\gets\thS$; add $C_N$ novel rows (zero weights, prior bias); freeze backbone $\psi$ and BN statistics
  \State encode every $K$-shot object crop with the frozen MAE into patch tokens
  \For{each epoch}
    \State \textbf{guidance step:} fit $g$ to the current object features (detector frozen); $u_{c,k}\gets g(\text{tokens of object }k)$
    \For{each batch $x$ of augmented $K$-shot images}
      \State $F\gets \cL^{\cT}_{N}(\theta;x)+\alpha \cL_{\rm con}(\theta;x)$;\quad $U\gets$ drift \eqref{eq:drift} of $\theta$ from $\thS$ on $x$
      \State gradient step on $F+\mu U$, i.e., on $\Lambda(\cdot,\mu)$ \Comment{base rows: no gradient from $F$}
    \EndFor
  \EndFor
  \State \Return $\theta$, $U_\cT(\theta)$ on the un-augmented $K$-shot images
\EndFunction
\For{four iterations} \Comment{bisection on $\log\mu$}
  \State $\mu\gets\sqrt{\mu_{\rm lo}\mu_{\rm hi}}$;\quad $(\theta_\mu,U_\mu)\gets$ \Call{Train}{$\mu$}
  \State \textbf{if} $U_\mu\le\epsilon$ \textbf{then} $\mu_{\rm hi}\gets\mu$ \textbf{else} $\mu_{\rm lo}\gets\mu$
\EndFor
\If{no $\mu$ tried meets the budget} \Comment{$\mu_{\rm hi}$ is then the top of the initial bracket}
  \State $(\theta_{\mu_{\rm hi}},U_{\mu_{\rm hi}})\gets$ \Call{Train}{$\mu_{\rm hi}$}
\EndIf
\State \Return $\theta_{\mu_{\rm hi}}$ \Comment{otherwise $\mu_{\rm hi}$ is the smallest feasible $\mu$ tried}
\end{algorithmic}
\end{algorithm}

Four runs narrow the bracket to a factor of $100^{1/16}\approx1.33$ around the smallest feasible $\mu$. This
is comparable to the variation between training seeds: at the selected $\mu$, the other seeds sometimes exceed the
budget slightly and need one further step of this size. A finer search would cost a full training run per step
without making the selected $\mu$ more reliable.
Table~\ref{tab:nruns} replays the search on seed~0 of our method's cells in Tables~\ref{tab:voc} and~\ref{tab:coco}, stopping it
after one to four runs; no model was trained for this, since every model the shorter searches return was among the
four runs. From three to four runs, the share of the budget used rises from 0.89 to 0.94 on VOC (0.94 to 0.97 on
COCO), while the returned model changes by only 0.33 bAP50 and 0.25 nAP50 on average (0.10 and 0.04 AP on COCO).

{The guarantee of Theorem~\ref{thm:drift} concerns the returned model, whose drift is measured after training, so it
holds whether or not a training run reaches a minimiser of the Lagrangian. The $\delta$-minimiser assumption of
Theorem~\ref{A:thm:lagr} enters only its statement that the returned model is close to the best feasible one, and the
bisection relies on the drift falling as $\mu$ grows; for trained networks we establish this empirically, not by
Proposition~\ref{A:prop:everett}, at every $K$ and for both detectors (Sec.~\ref{A:mucontrol}). One training at a fixed
$\mu$ takes 750 iterations, about 9 minutes for YOLO11s at $K=1$ and 12 at $K=10$ on one GPU in our runs, so a search of
four trainings takes under an hour per setting, comparable to sweeping LwF over four values of $\lambda$.}
\begin{table}[!htbp]
\centering\small
\caption{The outer search stopped after one to four runs, on seed~0 of our method's cells in Tables~\ref{tab:voc} and~\ref{tab:coco} (VOC splits 1--3 at $\epsilon\in\{1,0.5\}$ and COCO at $\epsilon\in\{0.5,0.25\}$, every $K$). Feasible:
cells in which a model meeting the budget has been found; drift$/\epsilon$: share of the budget used by the returned
model; $|\Delta\mathrm{bAP}|$, $|\Delta\mathrm{nAP}|$: mean absolute difference from the model returned after four
runs, over the feasible cells.}\label{tab:nruns}
\input{tab_supp_nruns}
\end{table}

Bisection relies on the drift not increasing with $\mu$. Then a model that meets the budget at $\mu$ also meets it at
every larger $\mu$, and one that violates it at $\mu$ also violates it at every smaller $\mu$, so the discarded half of
the bracket cannot contain the smallest feasible $\mu$. For exact minimisers, this follows from
Proposition~\ref{A:prop:everett}(b) with $\lambda=\mu$ (see the beginning of its proof). It also implies that, among the
feasible models tried, the one with the smallest $\mu$ has the largest drift, hence the smallest slack $\xi$ and the
smallest bound $\mu\,\xi$ in Theorem~\ref{A:thm:lagr}(a).}

{Within one run, the term $\mu U$ plays the same role as the LwF penalty: it keeps the base outputs of the
adapted detector close to those of the source. It uses a weighted $L_1$ distance on both class and box outputs, whereas
LwF uses a temperature-scaled KL divergence on the class scores only. The two differ in how the strength is set: $\mu$ is
not a weight tuned by the user but the multiplier that meets the budget $\epsilon$, found by the search.}

\section{Additional results}\label{A:results}

{
\subsection{Compared methods}\label{A:methods}
The tables of this section compare the methods of Sec.~\ref{sec:baselines}. All of them were run by us
from the same source model, on the same $K$-shot images and with the same schedule, so that differences come from the
methods alone.
\begin{itemize}
\item \emph{Fine-tune all}: the shared trunk and the novel rows were trained on the novel loss with no protection of the
base classes; the high-forgetting end of every trade-off curve.
\item \emph{Frozen (iTFA)}~\cite{wang2020tfa,choi2023itfa}: only the final classification layer was trained, and its base
rows were reset after every step, so the base outputs were exactly preserved ($\epsilon=0$). Its learning rate was tuned
over $\{4\times10^{-4},\dots,4\times10^{-1}\}$ ($4\times10^{-2}$ selected), since it trains far fewer parameters.
\item \emph{LwF}~\cite{li2018lwf}\phantomsection\label{A:lwfdet}: LwF was designed for image classification: it keeps the outputs of the old classes close to those of the
original model by distilling the original model's softmax outputs at temperature $T=2$ on the new-task images, with a
fixed weight $\lambda=1$, after a warm-up stage in which only the new head is trained. We adapted it to the two
detectors (YOLO11 and Deformable DETR) with as few changes as possible. (i)~Both detectors score each class with its own sigmoid, so the soft
targets, the source model's base-class outputs at $T=2$, and the cross-entropy are binary per base class and summed
over the base classes, instead of one softmax over the classes. (ii)~The penalty is applied at every anchor (YOLO11) or
query (Deformable DETR) and averaged over anchors and images, where LwF averages over images. (iii)~LwF's old-task
outputs are the base rows of the classification layer and its new head is the added novel rows; its new-task loss is
the detector's novel detection loss, as for our method. As in LwF, only the class outputs are distilled: the box
outputs, which LwF does not have, are not protected, whereas our drift includes them. The comparison at equal base AP
accounts for this, since base boxes that LwF lets move lower its base AP. The warm-up stage was not used: LwF shared the
schedule, the trained parameters and the $K$-shot images of every other method.
Finally, instead of a single weight, $\lambda$ was swept over $\{1,10,100,1000\}$ on VOC, over $\{10,100,1000,10000\}$
on COCO, and over $\{10,100,1000\}$ for Deformable DETR, which traces LwF's whole trade-off curve,
so that each of our models can be compared with LwF at the same base AP.
\item \emph{iDETR-KD} (Deformable DETR only): the incremental-stage distillation of Incremental-DETR~\cite{dong2023idetr},
run source-free with its masked feature distillation, class distillation on the source's pseudo-labels and its
trainable parts; its self-supervised base stage requires the source data and was not used. A common scale $s$ on its two
distillation weights was swept.
\item \emph{Budget without guidance}: ours without the guidance loss ($\alpha=0$), with the same budget and search, which
isolates the contribution of the exemplars.
\item \emph{Ours}: the model returned by the search of Algorithm~\ref{alg:train} at each budget $\epsilon$; for
Deformable DETR, fixed values of $\mu$ as in Sec.~\ref{sec:exp}.
\end{itemize}
Where a table reports a gain, it compares a model with LwF at the same base AP (Sec.~\ref{sec:baselines}). Each LwF weight $\lambda$ gives one point (bAP, nAP). We drop the points that another weight beats on both bAP
and nAP, and join the remaining points by straight lines; this is the LwF curve. The gain of a model with base AP $b$ is
its novel AP minus the novel AP of the curve at $b$. If $b$ is below every LwF point, the curve's value is that of the
LwF point with the lowest base AP, which keeps more base AP than the model. If $b$ is above every LwF point, no LwF
weight keeps that much base AP, no comparison at equal base AP is possible, and the table shows a dash.
}

\subsection{Per-split results on PASCAL VOC}
{Table~\ref{tab:voc_splits} gives the results of Table~\ref{tab:voc} for each of the three
VOC splits; Table~\ref{tab:voc} averages them.}
\begin{table}[!htbp]
\centering\small
\caption{YOLO11s: bAP / nAP on PASCAL VOC per split, mean over three seeds.}\label{tab:voc_splits}
\input{tab_supp_voc_splits}
\end{table}

{
\subsection{Standard deviations over seeds}\label{A:std}
Tables~\ref{tab:std_voc}--\ref{tab:std_detr} give the sample standard deviation over the three training seeds of every
setting in Tables~\ref{tab:voc}, \ref{tab:coco} and \ref{tab:detr}: YOLO11s on PASCAL VOC, per split
(Table~\ref{tab:std_voc}), YOLO11s on COCO (Table~\ref{tab:std_coco}), and Deformable DETR on VOC split~1 and COCO
(Table~\ref{tab:std_detr}). With YOLO11s, the base AP of a setting varies by at most 2.2 points between seeds and the
novel AP by at most 3.1 on VOC, and by at most 1.2 and 0.5 on COCO; with Deformable DETR, by at most 0.4 and 1.5.
\begin{table}[!htbp]
\centering\small\setlength{\tabcolsep}{4pt}
\caption{YOLO11s on PASCAL VOC: standard deviation over three seeds of bAP50 / nAP50, per split.}\label{tab:std_voc}
\input{tab_supp_std_voc}
\end{table}
\begin{table}[!htbp]
\centering\small\setlength{\tabcolsep}{4pt}
\caption{YOLO11s on COCO 60/20: standard deviation over three seeds of bAP / nAP (COCO AP).}\label{tab:std_coco}
\input{tab_supp_std_coco}
\end{table}
\begin{table}[!htbp]
\centering\small\setlength{\tabcolsep}{4pt}
\caption{Deformable DETR: standard deviation over three seeds of bAP / nAP (VOC split 1: AP50; COCO: COCO AP).}\label{tab:std_detr}
\input{tab_supp_std_detr}
\end{table}

\subsection{Variation over $K$-shot samples}\label{A:samples}
Our experiments (Sec.~\ref{sec:exp}) follow the protocol of TFA~\cite{wang2020tfa} and adapt on the standard $K$-shot list of each setting;
the three seeds change only the training. With so few annotated objects, the results can also depend on which images
are drawn. We therefore repeated the experiments on VOC split~1 at $K=1$ and $K=10$ on five further random $K$-shot
lists, with training seed~0 and the same settings as in Sec.~\ref{sec:exp} for both
detectors. For YOLO11s, these are our method and the budget without guidance at $\epsilon=0.5$ with the same search over
$\mu$, LwF at its four weights, Fine-tune all and Frozen. For Deformable DETR, they are those of Table~\ref{tab:detr}: Frozen, LwF at $\lambda\in\{10,100,1000\}$ and our method at the three middle values of its sweep,
$\mu\in\{0.316,1,3.16\}$. All methods of a sample and $K$ were trained on the same machine.
Tables~\ref{tab:samples} (YOLO11s) and~\ref{tab:samples_detr} (Deformable DETR) give the mean and standard deviation over
the five samples and, per sample, the nAP50 gain over LwF at equal bAP50, computed as in Sec.~\ref{sec:baselines}.

With YOLO11s, the budget without guidance falls below LwF on all 10 pairs of sample and $K$ ($-4.1$ nAP50 on
average at $K=1$ and $-3.8$ at $K=10$), whereas our method, at the same $\epsilon$, is above LwF on all five samples at
$K=1$ ($+1.8$ on average) and on four of the five at $K=10$ ($+1.9$). The guidance thus raises the nAP50 gain over the
budget without guidance on every sample.
\begin{table}[!htbp]
\centering\small\setlength{\tabcolsep}{4pt}
\caption{YOLO11s on VOC split~1 over five random $K$-shot samples (training seed~0),
Sec.~\ref{A:samples}. Top: mean {\scriptsize$\pm$} standard deviation over the samples of bAP50 / nAP50 on VOC2007 test.
Bottom: per sample, the nAP50 gain over LwF at equal bAP50 for the budget without guidance and our method
($\epsilon=0.5$); the means are computed before rounding.}\label{tab:samples}
\input{tab_supp_samples}
\end{table}

With Deformable DETR, at $K=10$, our method is above LwF at equal bAP50 on all five samples at $\mu=0.316$
and $\mu=1$ ($+0.8$ and $+1.2$ nAP50 on average) and, at $\mu=3.16$, on three of the four samples with a defined gain
($+0.7$); on the remaining sample (sample~2), it keeps more base AP than every LwF model, so the gain is not defined, and its nAP50
is above that of the LwF model with the highest bAP50. These mean gains are in the range found on the standard
list (Sec.~\ref{sec:results}, 0.7 to 1.9). At $K=1$, as on the standard list, the methods do not separate: the mean gain is
$-0.1$, $+0.5$ and $+0.2$ for the three values of $\mu$, and our method is above LwF on two to four of the five samples.
\begin{table}[!htbp]
\centering\small\setlength{\tabcolsep}{4pt}
\caption{Deformable DETR on VOC split~1 over five random $K$-shot samples (training seed~0), Sec.~\ref{A:samples}. Top: mean {\scriptsize$\pm$} standard deviation over the samples of bAP50 /
nAP50 on VOC2007 test. Bottom: per sample, the nAP50 gain of our method over LwF ($\lambda\in\{10,100,1000\}$) at
equal bAP50; n/a: no LwF model reaches the model's bAP50, so the gain is not defined; the model's nAP50 is above
that of the LwF model with the highest bAP50. The means are over the samples with a defined gain.}\label{tab:samples_detr}
\input{tab_supp_samples_detr}
\end{table}

\subsection{Where the drift goes: drift and interference, and the margin profiles}\label{A:where}
{This section details results (i) and (iii) of ``Where the drift goes'' in Sec.~\ref{sec:results}. We used the 75 VOC models of Table~\ref{tab:driftrank}: splits 1--3, every $K$ and seed~0,
for three methods. These were ours and the budget without guidance at $\epsilon\in\{0.5,1\}$, and LwF at
$\lambda\in\{100,1000\}$. All models were evaluated on VOC2007 test with all-point AP50. These analyses use the test
images and their labels, so they serve only to interpret the results: DBOD uses none of them, neither in training nor
when the outer search selects $\mu$.}

\paragraph{(i) Drift and interference.} Scoring every box with the base rows only (bAP$_B$) splits the loss of base AP
into the two parts of~\eqref{A:eq:split}. Averaged over the models of each method, the loss is 7.1 points for ours,
of which 6.6 are drift and 0.5 interference; 11.6 for the budget without guidance (11.6 drift, 0.0 interference); and
2.8 for LwF (2.6 drift, 0.2 interference). Almost all of the loss is therefore drift, the part the budget acts on.
Ours has the most interference, as expected when the novel rows score higher, but on average it is less than a
tenth of the loss.
{Table~\ref{tab:interf} gives the split per $K$: the interference part is at most 0.9 points in every
setting. The losses are not comparable across methods, since the models reach different novel AP; the comparison at
equal base AP is that of Sec.~\ref{sec:results}. At the same budgets, ours loses less base AP than the budget without guidance
at every $K$.}
\begin{table}[!htbp]
\centering\small\setlength{\tabcolsep}{3pt}
\caption{{Loss of base AP (all-point AP50 on VOC2007 test, source minus adapted) split into its drift and
interference parts, loss $=$ drift $+$ interference, mean over the 75 VOC models of Table~\ref{tab:driftrank} (splits 1--3, seed~0; ours and the budget without guidance at $\epsilon\in\{0.5,1\}$, LwF at
$\lambda\in\{100,1000\}$).}}\label{tab:interf}
\ifsupp\input{tab_supp_interf}\else\resizebox{\linewidth}{!}{\input{tab_supp_interf}}\fi
\end{table}

\paragraph{(iii) Margin profiles.} Recall from Proposition~\ref{A:prop:margin} that the margin profile $m_c(\gamma)$ of a
base class $c$ is the fraction of (true positive, false positive) pairs of the source model whose logit margin
$z_p-z_n$ is at most $\gamma$. Its value at $\gamma=0$ is the fraction of pairs that the source ranks wrongly,
$1-\mathrm{AUC}$; its values at $\gamma=1$ and $\gamma=2$ are the fractions of pairs that a drift of one or two logits
could reorder. Averaged over the base classes, the source models rank their detections well: $m_c(0)=0.03$ (AUC 0.97
on every split), $m_c(1)=0.05$ and $m_c(2)=0.08$. The false positives that matter most are those with a score of at
least 0.05, since only these can become detections; their pairs are closer: $m_c(0)=0.13$--$0.14$,
$m_c(1)=0.20$--$0.22$ and $m_c(2)=0.31$--$0.33$ (splits 1--3).

The adaptation changes the logits of the source detections by 0.8--2.3 on average (mean $|\eta_i|$): by 1.3 on the true
and 0.8 on the false positives for LwF, and by about 2 on both for ours and the budget without guidance. Although these
changes exceed one logit, the adapted models reorder only 1.5--4.5\% of the pairs, i.e., the AUC falls by only
0.015--0.045 (LwF 0.015, ours 0.037, no guidance 0.045). The bound of Proposition~\ref{A:prop:margin}, minimised over $t$,
is much larger: 0.83 for LwF and 0.97--0.98 for ours and the budget without guidance. The reason is that most of the
drift moves the true and false positives of a class in the same direction, which does not reorder them; the bound holds
for any drift and cannot use this. Proposition~\ref{A:prop:margin} therefore explains the mechanism, that only the drift
on pairs with small margins costs AP, but it does not predict the size of the loss.
}

{
\subsection{Which drift predicts the loss of base AP}\label{A:driftap}
{Sec.~\ref{A:where} shows that Proposition~\ref{A:prop:margin} explains the mechanism of the loss of base AP
but does not predict its size; this section asks which part of the drift does.}
{Table~\ref{tab:driftap} relates parts of the drift on the $K$-shot images to the loss of base AP (bAP of the
source minus bAP of the adapted model), by Spearman correlations over the 75 VOC models of Sec.~\ref{A:where}: splits
1--3, seed 0, $K\in\{1,2,3,5,10\}$, ours and the budget without guidance at $\epsilon\in\{0.5,1\}$, and LwF at
$\lambda\in\{100,1000\}$. Within each method, a larger drift $U_\cT$ goes with a larger loss (correlations 0.50--0.82).
When the models of all three methods are taken together, however, $U_\cT$ no longer orders the loss ($-0.19$). The reason
is that LwF changes two kinds of output far more than ours, and neither costs base AP: the box logits, and the class
logits of classes that are confidently absent (source logit below $-5$, score below $0.007$). Changing these does not
reorder the detections. The class drift on the remaining entries orders the loss across all three methods (0.67), as
Proposition~\ref{A:prop:margin} predicts. The LwF loss (KL at $T=2$) orders it best across methods (0.87), because by
construction it is insensitive to logit changes at saturated scores. Used as the budget instead of $U_\cT$, however, it
gained only $+0.6$ to $+1.4$ nAP over LwF at equal base AP on VOC (mean over the settings of splits 1--3 with a gain, at budgets of $2\times10^{-4}$ and $8\times10^{-4}$), against $+3.8$ for $U_\cT$ at $\epsilon=0.5$.}

{The lower part of Table~\ref{tab:driftap} follows the chain of Proposition~\ref{A:prop:margin} on the 4952
images of VOC2007 test, which the method never sees. Here a \emph{detection} is a box that the source model outputs for
a base class after the score threshold and non-maximum suppression, whether it is a true or a false positive. We kept
these detections fixed, labelled them true or false positives, and read the adapted model's class logit for each of
them. The change of a detection's class logit, adapted minus source, is the $\eta_i$ of
Proposition~\ref{A:prop:margin}, and its mean absolute value over the true and false positives is $\bar\eta_\cP$ and
$\bar\eta_\cN$. These mean changes, the margin bound evaluated with them, the
measured loss of AUC and the AP loss from re-scoring the fixed detections all order the base-AP loss across the three
methods. On these detections LwF drifts less than ours ($\bar\eta_\cP$ 1.35 versus 2.06 and $\bar\eta_\cN$ 0.79
versus 2.25), although its $U_\cT$ is several times larger. Its larger drift on the $K$-shot
images therefore lies mostly in outputs that do not affect the detections: the box logits of anchors that are not
detections, and the class logits of classes that are confidently absent. The base-only AP loss, the drift part of
\eqref{A:eq:split}, orders the total loss with correlation 1.00, so the interference part is small for all three
methods. The bound itself held in all 1125 (model, class) pairs but is loose, 0.83--0.98 against a measured AUC loss of
0.015--0.045, because the mean changes $\bar\eta_\cP$ and $\bar\eta_\cN$ in it are about one logit or more: it orders the loss but does not predict its size.}

}

\begin{table}[!htbp]
\centering\small
\caption{Spearman correlation with the loss of base AP over the 75 VOC models of Table~\ref{tab:driftrank} {(splits 1--3, every $K$, seed 0; ours and the budget without guidance at
$\epsilon\in\{0.5,1\}$, LwF at $\lambda\in\{100,1000\}$; number of models in brackets)}. Top: parts of the
drift on the $K$-shot images; unsure class logits are entries whose source logit is at least $-5$. Bottom: quantities on
the source model's fixed detections on held-out images (analysis only). {$\bar\eta_\cP$, $\bar\eta_\cN$: mean
change of the class logit on the true and false positives, as in Proposition~\ref{A:prop:margin}.}}\label{tab:driftap}
\begin{tabular}{lcccc}
\toprule
Drift measure & Ours (25) & No guidance (20) & LwF (30) & All (75)\\
\midrule
$U_\cT$ (class $+$ box logits) & 0.82 & 0.50 & 0.69 & $-0.19$\\
Box logits & 0.82 & 0.57 & $-0.56$ & $-0.31$\\
Class logits & 0.71 & 0.59 & 0.81 & 0.25\\
Class logits, unsure entries & 0.80 & 0.69 & 0.72 & 0.67\\
LwF loss (KL, $T=2$) & 0.74 & 0.82 & 0.79 & 0.87\\
\midrule
\multicolumn{5}{l}{\emph{On the source model's detections, held-out VOC2007 test images}}\\
Mean logit change on true positives, $\bar\eta_\cP$ & 0.85 & 0.73 & 0.74 & 0.80\\
Mean logit change on false positives, $\bar\eta_\cN$ & 0.73 & 0.78 & 0.83 & 0.86\\
$\bar\eta_\cN$, false positives with score $\ge0.05$ & 0.78 & 0.73 & 0.88 & 0.90\\
Margin bound (Proposition~\ref{A:prop:margin}), score $\ge0.05$ & 0.82 & 0.70 & 0.85 & 0.90\\
Measured AUC loss, score $\ge0.05$ & 0.94 & 0.86 & 0.95 & 0.96\\
AP loss, detections fixed and re-scored & 0.94 & 0.91 & 0.94 & 0.98\\
Base-only AP loss (drift part of \eqref{A:eq:split}) & 0.95 & 0.99 & 0.99 & 1.00\\
\bottomrule
\end{tabular}
\end{table}
\begin{table}[!htbp]
\centering\small
\caption{YOLO11s, $\epsilon=0.5$: nAP50 gain on PASCAL VOC over the LwF curve at the same bAP50 (a dash marks a
model with more base AP than any LwF setting){, and the bAP50 / nAP50 of the alignment variant, mean over three
seeds; the rows of the other two variants are in Table~\ref{tab:voc_splits}. Mean: over the settings with a gain;
wins: settings with a positive gain}.}\label{tab:supp_guidance}
\input{tab_supp_guidance}
\end{table}
\subsection{Contrastive versus alignment guidance}\label{A:guidance}
{The guidance uses a contrastive loss because, unlike an alignment loss, it bounds the probability that a
negative outranks the object (Proposition~\ref{A:prop:nce}(b) and~(c)). The alignment variant replaces the contrastive
loss $\ell_{c,k}(p)$ by $\ell^{\rm align}_{c,k}(p)=1-\cos(u_{c,k},p)$ between each positive $p$ of an object and the guided
vector $u_{c,k}$ of that object, with no negatives; everything else (budget, search over $\mu$, encoder, exemplars,
$\alpha$) was unchanged. On PASCAL VOC (Table~\ref{tab:supp_guidance}), alignment lowers the mean gain over the LwF curve
at equal base AP from $+3.8$ to $-2.2$ nAP50, and it is above the curve in only 1 of 14 settings, against 13 of 15 for
the contrastive loss; without guidance, the mean gain is $-4.0$.}
\ifsupp\else The guidance keeps one vector per object rather than one prototype per class.\fi{}
{On COCO (Table~\ref{tab:supp_coco_align}), where the guidance losses are compared at the same budget
$\epsilon=0.5$, each with its own search over $\mu$, the picture is different.} Alignment guidance is no better than no guidance at all: the two
rows agree to within 0.2 AP everywhere. Contrastive guidance keeps 0.5--2.0 more base AP for 0.1--0.5 less novel AP,
and it has the highest AP over all 80 classes at every $K$: under the same drift budget, it spends less of the
budget on forgetting.
\begin{table}[!htbp]
\centering\small
\caption{YOLO11s on COCO 60/20 at $\epsilon=0.5$, each row with its own search over $\mu$: bAP / nAP, and AP over
all 80 classes, $(60\,\mathrm{bAP}+20\,\mathrm{nAP})/80$; mean over three seeds. At $K=30$ the alignment search
reached $\mu=1.33$ on the first two seeds and $\mu=1.77$ on the third seed.}\label{tab:supp_coco_align}
\begin{tabular}{lcccc}
\toprule
Guidance & $K{=}1$ & $K{=}5$ & $K{=}10$ & $K{=}30$ \\
\midrule
None & 35.9 / 4.4 & 36.8 / 10.1 & 37.2 / 11.3 & 39.2 / 16.0 \\
\quad all classes & 28.1 & 30.1 & 30.7 & 33.4 \\
Alignment & 36.0 / 4.5 & 36.9 / 9.9 & 37.3 / 11.4 & 39.3 / 15.8 \\
\quad all classes & 28.2 & 30.1 & 30.8 & 33.4 \\
\textbf{Contrastive (ours)} & 36.5 / 4.1 & 38.3 / 9.6 & 39.2 / 11.1 & 40.2 / 15.7 \\
\quad all classes & 28.4 & 31.1 & 32.2 & 34.1 \\
\bottomrule
\end{tabular}
\end{table}

{
\subsection{Sensitivity to the guidance weight \texorpdfstring{$\alpha$}{alpha}}\label{A:alpha}
In \eqref{eq:P}, $\alpha$ weights the guidance loss $\cL_{\rm con}$ against the detection loss $\cL^{\cT}_{N}$ of the
novel classes. Our experiments (Sec.~\ref{sec:exp}) set $\alpha=0.5$ once, before any benchmark experiment, and keep it for every
benchmark, detector, split and $K$. To check whether this value is a good choice, we repeated the VOC split-1
experiments at $K=1$ and $K=10$ with $\alpha\in\{0.25,0.75,1\}$, at $\epsilon=0.5$ and with the same budget search over
$\mu$ as in Sec.~\ref{sec:budget}. Table~\ref{tab:alpha} reports these runs together with $\alpha=0$, the budget without
guidance, and $\alpha=0.5$, the current setting; both are rows of Table~\ref{tab:voc_splits}.

The guidance is what turns the drift budget into novel AP. Without it ($\alpha=0$), the model is 9.3 ($K=1$) and 4.1
($K=10$) nAP50 below the LwF curve at the same base AP, and with $\alpha=0.25$ it is already above the curve at both
$K$. Beyond $\alpha=0.5$ the gain changes little: from $\alpha=0.5$ to $\alpha=1$, it changes by at most 0.7 nAP50 at
either $K$, which is comparable to the standard deviation over seeds (0.1--1.2 nAP50 for $\alpha\geq0.25$). The
current setting therefore lies on the flat part of the curve, within 0.6 ($K=1$) and 0.7 ($K=10$) nAP50 of the
largest gain in the table. At $K=1$ it also has the highest base AP (77.6, shared with $\alpha=0.75$) and a smaller
spread over seeds than the larger weights (0.7 against 1.1 and 1.2 nAP50).

Base AP varies by less than 1 point across $\alpha\geq0.25$ (77.3--77.6 at $K=1$ and 78.2--78.5 at $K=10$). This is
expected: the budget, not $\alpha$, determines how far the base outputs may drift, and $\alpha$ only decides how the
allowed drift is used for the novel classes. A stronger guidance pulls the outputs further, so the search returns a
larger $\mu$ to meet the same budget ($\mu=1.33$ for $\alpha\leq0.5$ and $\mu=1.78$ for $\alpha\geq0.75$ at $K=10$).

These results show that $\alpha=0.5$ is a good choice: smaller weights give up novel AP, and larger weights bring no
gain beyond the variation over seeds. As these runs were made on the test set after $\alpha$ had been fixed, we report
them as a sensitivity analysis and did not change $\alpha$.
\begin{table}[!htbp]
\centering\small
\caption{Sensitivity to the guidance weight $\alpha$ in \eqref{eq:P}. YOLO11s on VOC split 1 at $\epsilon=0.5$, each
row with the budget search of Sec.~\ref{sec:budget}. bAP50 / nAP50: mean over three seeds; sd: standard deviation of nAP50
over the seeds; gain: nAP50 over the LwF curve at the same bAP50 ({\ifsupp Sec.~\ref{A:methods}\else Sec.~\ref{sec:baselines}\fi}). The rows $\alpha=0$ and
$\alpha=0.5$ are ``Budget w/o guidance'' and ``Ours'' at $\epsilon=0.5$ in Table~\ref{tab:voc_splits}.}\label{tab:alpha}
\input{tab_supp_alpha}
\end{table}
}

\subsection{Which negatives the contrastive loss should use}\label{A:negatives}
\begin{table}[!htbp]
\centering\small
\caption{Share of hard negatives on base objects (anchor centre inside a ground-truth base box), seed 0, on the
$K$-shot images. {Base boxes: number of ground-truth base boxes in these images (analysis only). No filter:
without the exclusion of anchors scored as base; $T$: the score threshold of that exclusion.} Chance: the share of all
candidate anchors inside base boxes.}\label{tab:neg_audit}
\begin{tabular}{lcccccc}
\toprule
& base boxes & no filter & $T{=}0.25$ (ours) & $T{=}0.1$ & $T{=}0.05$ & chance \\
\midrule
VOC split 1, $K{=}1$ & 0 & 0\% & 0\% & 0\% & 0\% & 0\% \\
VOC split 1, $K{=}10$ & 15 & 9.1\% & 7.7\% & 7.6\% & 7.5\% & 1.1\% \\
COCO $K{=}1$ & 15 & 19.8\% & 17.6\% & 17.2\% & 17.0\% & 6.9\% \\
COCO $K{=}10$ & 101 & 18.9\% & 15.6\% & 15.2\% & 15.0\% & 8.8\% \\
\bottomrule
\end{tabular}
\end{table}
\begin{table}[!htbp]
\centering\small
\caption{{Alternatives for the negative pool (Sec.~\ref{A:negatives}), seed-matched: every pool is trained at the $\mu$ that the
budget search selected for our method in the same setting and seed. COCO: nAP on val2k, 2000 train2017 images held out
from every $K$-shot list and from the test set val2017; VOC: nAP50 on VOC2007 test, split~1.}
$^\ast$one seed, compared with the same seed of ours (VOC: 30.64 and 41.64); otherwise three seeds. Dash (--): no object to exclude, so the result is identical to ours.}\label{tab:neg_variants}
\begin{tabular}{lcccc}
\toprule
Negatives & COCO $K{=}1$ & COCO $K{=}10$ & VOC $K{=}1$ & VOC $K{=}10$ \\
\midrule
Ours (background + other classes) & 4.17 & 10.43 & 30.64$^\ast$ & 41.55 \\
(i) Complete labels for the novel objects & 4.52 & -- & -- & -- \\
(ii) Complete labels for all objects & 4.42 & 10.71 & -- & 41.08 \\
(iii) Other classes only & 4.27 & 10.71 & 28.29$^\ast$ & 36.38$^\ast$ \\
\bottomrule
\end{tabular}
\end{table}
{The contrastive loss pushes the feature of an object away from its negatives (Sec.~\ref{A:sec:nce}). In Sec.~\ref{sec:methodpart}, the negatives of a novel object are the highest-scoring unassigned anchors outside
every labelled box, minus those that the source detector scores $\ge0.25$ for a base class, together with the positives
of the other novel classes. Because the $K$-shot lists label only novel objects, some of these anchors may still lie on
real objects: novel objects that a list leaves unlabelled, and base objects that the source detector scores low. If such
anchors were frequent, the loss would push novel features away from real objects. This section checks how often this
happens and whether a different pool of negatives helps. It is an analysis of the method as published: the threshold
0.25 and the pool were not changed as a result.}

\paragraph{What the negative pool contains.} {We first counted the unlabelled novel objects. In the $K$-shot images of a novel class, every object of that class is labelled, but an
object of another novel class is labelled only if the image is also listed for that class. As a result, some novel
objects in COCO have no label: 12 of the 32 novel objects in the $K=1$ images and 24 of the 124 in the $K=5$
images. Those unlabelled novel objects can therefore enter the negatives only on COCO at $K=1$ and $K=5$. At every other $K$, no
novel object lies among the negatives, so labelling the novel objects completely changes nothing there.} {Table~\ref{tab:neg_audit} reports, for our trained model (seed~0), the percentage of hard negatives that lie on
a base object, i.e., whose anchor centre falls inside a ground-truth base box. The negatives were collected on the
$K$-shot images as they are, without the mosaic, scaling, translation and colour jitter applied to them in training
(paragraph ``Adaptation'' in Sec.~\ref{sec:exp}), and
the base boxes come from the full annotations of these images, which DBOD itself never uses.} On COCO about one negative in six is a base object, about twice the chance
rate and twice the rate on VOC. {A lower threshold would barely change this, because the source detector
scores most anchors on base objects low.}
\paragraph{Alternatives for the negative pool.} {We tested four alternatives for the negative pool.
(i)~\emph{Complete labels for the novel objects}: every novel object in the $K$-shot images is labelled, so no
unlabelled novel object can enter the pool. Since unlabelled novel objects exist only on COCO at $K=1$ and $K=5$,
(i) differs from ours only at COCO $K=1$ among the settings of Table~\ref{tab:neg_variants}.
(ii)~\emph{Complete labels for all objects}: like~(i), but every base object in the $K$-shot images is also kept out of
the pool. In both (i) and (ii), the labelled boxes added to the standard $K$-shot annotations are used only to remove
negatives from the pool, never as positives, so each novel class still has $K$ labelled examples. (iii)~\emph{Other classes
only} drops the background negatives and keeps only the labelled objects of the other novel classes. (iv)~\emph{Filtered
pool}: the negative pool used in our current implementation, minus the negatives that may be unlabelled novel objects. We tested two filters.
The first removes every negative that the model being adapted scores at least 0.1 or 0.25 for some novel class. The
second removes every negative whose feature has a cosine similarity of at least 0.2, 0.3 or 0.5 with some guided vector
$u_{c,k}$. Every pool in Table~\ref{tab:neg_variants} is trained without a budget search, at the $\mu$ that the budget
search selected for our method at $\epsilon=0.5$ in the same setting and seed, so that the models differ only in their
negatives: on VOC, $\mu=1$ at $K=1$ and $\mu=1.33$ at $K=10$; on COCO, $\mu=0.504$, 0.67 and 0.67 for the three seeds at
$K=1$, and $\mu=1.78$ at $K=10$.

Table~\ref{tab:neg_variants} gives the results for (i)--(iii). The filters~(iv) are not included in the table because they were tested only in a pilot on COCO, with one seed and five thresholds (two for the score filter and three for the similarity filter), whereas the other rows are evaluated on both benchmarks, mostly with three seeds. Compared with the same seed of ours, at the same $\mu$ ($1.33$), the filters changed COCO nAP by at most 0.3.
\emph{Complete labels for the novel objects} raises COCO nAP at $K=1$ by 0.35 (4.17 to 4.52), and every seed improves:
the unlabelled novel objects of the COCO $K=1$ images cost novel AP when they enter the negatives.
\emph{Complete labels for all objects} raises COCO nAP by about 0.3 at both $K$, but costs 0.5 nAP50 on VOC
at $K=10$, where base objects such as person, horse and sheep resemble the novel classes of split~1 (cow, bird).
\emph{Other classes only} raises COCO nAP by 0.1--0.3 but costs VOC up to 5.3 nAP50: with five novel classes and few
objects, VOC has few object negatives, and telling objects from background is what the new class rows must learn first.
Repeated runs of the same seed on VOC differ by up to 0.7 nAP50, so smaller differences on VOC need several seeds.
Among the pools that use only the standard $K$-shot labels, none improves on ours on both COCO and VOC: (ii) and (iii)
raise nAP on COCO but lower nAP50 on VOC. Labelling the novel objects completely, (i), helps where such objects are left
unlabelled, at the cost of extra annotation. These results show that the negative pool used in our current
implementation is the most consistent choice across the two benchmarks.}

{
\subsection{Ablation of the source--target term \texorpdfstring{$D_\cG(\cS,\cT)$}{D\_G(S,T)}}\label{A:copypaste}
Theorem~\ref{thm:drift} bounds forgetting by the drift on the $K$-shot images plus the source--target term
$D_\cG(\cS,\cT)$, and the budget controls only the first. $D_\cG$ can be assessed without source data under the
assumption that the $K$-shot images contain unlabelled base objects: the drift on these images then constrains the base
outputs on base objects, and $D_\cG$ is expected to be small (Remark~\ref{A:rem:thm1}). To see what happens when the drift is measured on images that do not represent what the
detector is trained on, we ran a copy-paste experiment. In particular, we collected 36 background images from
Wikimedia Commons in which none of our source detectors finds an object of any COCO class. Every training image of the novel loss and
the guidance was then replaced by a composite: the $K$-shot objects, cropped by their boxes and augmented (scale,
rotation, perspective, occlusion, photometric jitter), and pasted onto one of these background images. The drift was still measured, and budgeted, on the original $K$-shot images ($\epsilon=0.5$, same search over
$\mu$), so the budget no longer sees the images the model is trained on.

Table~\ref{tab:copypaste} compares training on the composites with training on the original images, for our method,
the budget without guidance and LwF at every $\lambda$ of Sec.~\ref{sec:baselines}. Every returned model of the two budgeted
methods met the budget. On VOC, training on the composites costs base AP for every method: ours keeps 58.0, 74.2 and
75.8 bAP50 at $K=1$, 5 and 10, against 77.6, 77.6 and 78.2 with the original images, and LwF loses up to 20.9 points
(at $\lambda_1$, $K=1$). The penalty, whether our drift or the LwF loss, is computed on the original $K$-shot images,
so it cannot see how the composites move the base outputs; this is what the source--target term accounts for. The
guarantee is therefore only as good as the match between the images the model is trained on and the images on which
the drift is measured. In DBOD both are the $K$-shot images, so the budget is measured on the training images
themselves, and the remaining gap to the source data is $D_\cG$. On COCO, the composites cost much less base AP: at $K=10$ it is unchanged or higher for every
method (ours: 39.3 against 39.2 bAP), and at $K=1$ ours loses 1.7 bAP (34.8 against 36.5), the budget without guidance
none, and LwF up to 6.4 (at $\lambda_1$). Novel AP
collapses for every method on both benchmarks, to at most 12.9 nAP50 on VOC and 0.5 nAP on COCO, so box crops pasted
onto unrelated scenes are not a usable substitute for the $K$-shot images. LwF with a large $\lambda$ keeps most of its
base AP with the composites because it barely adapts: at $\lambda_4$ it reaches at most 6.2 nAP50 on VOC.
\begin{table}[!htbp]
\centering\small
\caption{Training on copy-paste composites (box crops of the $K$-shot objects pasted onto 36 photos without objects of
any COCO class) against training on the original $K$-shot images, Sec.~\ref{A:copypaste}. $\epsilon=0.5$ for ours and
the budget without guidance, with the drift measured on the original $K$-shot images in both cases; LwF at the four
values of $\lambda$ of Sec.~\ref{sec:baselines} ($\lambda_1,\dots,\lambda_4$: 1, 10, 100, 1000 on VOC; 10, 100, 1000, $10^4$ on
COCO). Mean over three seeds; VOC split~1: bAP50 / nAP50 on VOC2007 test; COCO: bAP / nAP on val2017.}\label{tab:copypaste}
\input{tab_supp_copypaste}
\end{table}
}

\subsection{The penalty weight as a control of drift and forgetting}\label{A:mucontrol}
\begin{figure}[!htbp]
\centering
\includegraphics[width=\linewidth]{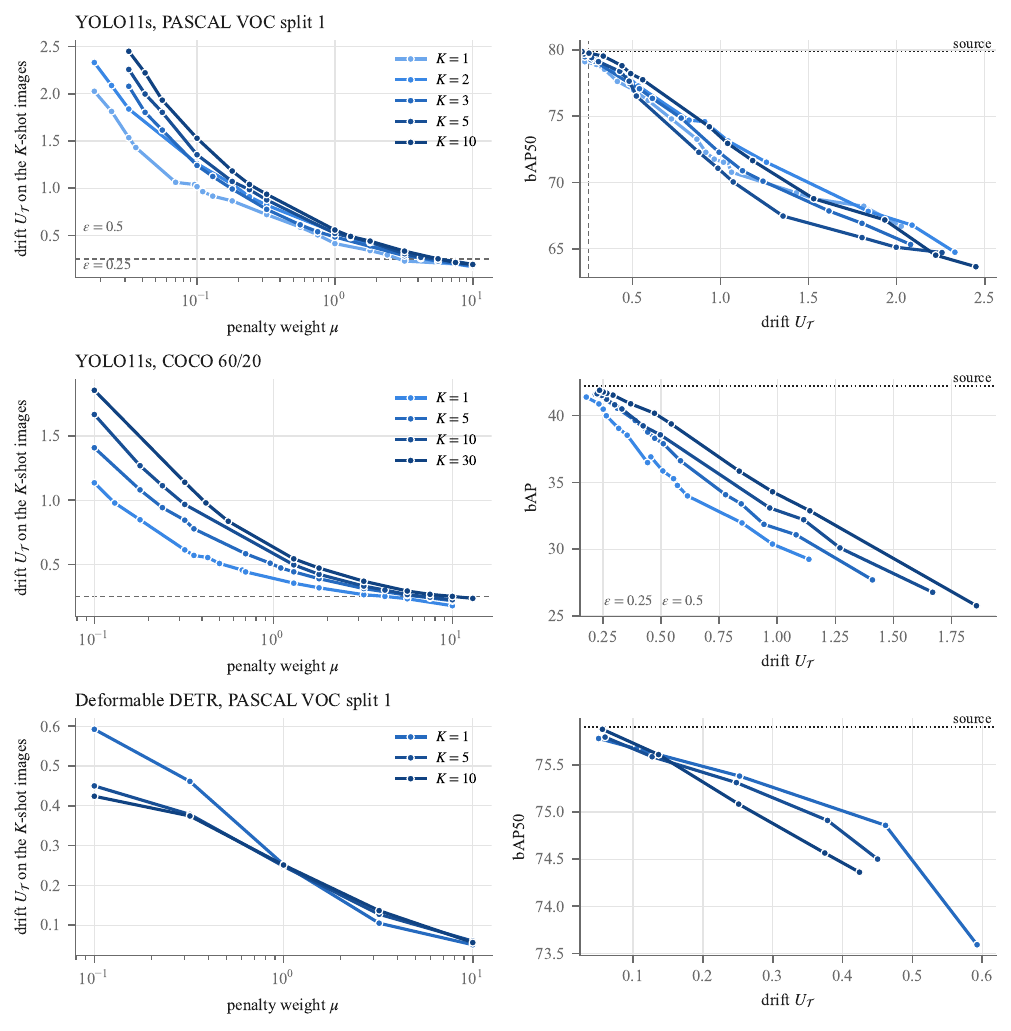}
\caption{Our method at fixed penalty weights $\mu$ (mean over the seeds run at each $\mu$). {Top and middle:
YOLO11s; bottom: Deformable DETR.} Left: drift on
the $K$-shot images against $\mu$. Right: base AP on the test set
against that drift; dotted, the source detector. Dashed lines in both panels mark the budgets $\epsilon=0.25$ and $0.5$ {(YOLO11s only; Deformable DETR
uses fixed $\mu$ without a budget)}.}\label{fig:mucontrol}
\end{figure}

The outer search of Algorithm~\ref{alg:train} assumes that the final drift falls as $\mu$ grows. Figure~\ref{fig:mucontrol}
plots every run of our method at a fixed $\mu$, from all budget searches and seeds, with YOLO11s on VOC split 1 and COCO
(top and middle rows). At every $K$ the drift on the $K$-shot images falls steadily with $\mu$ (left), and the base AP on the test set rises as the
drift falls (right), so a smaller budget gives a model that forgets less. The same $\epsilon$ needs a larger $\mu$ at
larger $K$ (on COCO, about 0.5 at $K=1$ and 1.8 at $K=30$ for $\epsilon=0.5$), which is why $\mu$ is searched per setting rather than fixed.
{The bottom row shows Deformable DETR on VOC split 1, from the runs of Table~\ref{tab:detr} at the fixed weights
$\mu\in\{0.1,0.316,1,3.16,10\}$ (three seeds each; {\ifsupp Sec.~\ref{A:detr}\else Sec.~\ref{sec:exp}\fi}). The same pattern holds: the drift falls
as $\mu$ grows, and at $\mu=10$ the base AP is within 0.2 of the source detector at every $K$.}

\subsection{Published methods with their own base training}\label{A:published}
{Our experiments (Secs.~\ref{sec:exp} and~\ref{sec:results}) compare every method from the same source model, so that differences in the results come
from the methods alone. Published methods for incremental few-shot detection cannot be compared in this way, because
each of them changes how the base model is trained: ONCE~\cite{perezrua2020once} and Sylph~\cite{yin2022sylph}
meta-train their base models, iMTFA~\cite{ganea2021imtfa} modifies base training, Incremental-DETR~\cite{dong2023idetr}
adds a self-supervised stage on the base data before any novel class is added, and NIFF~\cite{guirguis2023niff}
records statistics of the base features on the base data, from which it later generates base features. Each of them
also uses its own detector. For completeness, Table~\ref{tab:published} lists the COCO results that these methods
report, next to ours. The numbers are copied from the papers, not reproduced, and are given for reference only: the
rows differ in detector and in base model, and the base AP of the base model before adaptation sets an upper limit on
bAP, so the rows should not be compared with each other.

The table shows what the settings have in common and where they differ. None of these methods uses base images when the
novel classes are learned, so working without old data is common to all of them. What separates them from ours is that
each needs its own stage on the base data before adaptation, whereas DBOD adapts a released checkpoint as it is. For
the same reason, the iDETR-KD baseline of Sec.~\ref{sec:baselines}, the incremental-stage distillation of
Incremental-DETR~\cite{dong2023idetr}, starts from the same plain checkpoint as every other method,
without the self-supervised base stage. Our rows use unchanged base models, so a higher bAP partly reflects a stronger
starting detector. Methods that fine-tune with the base data, such as TFA~\cite{wang2020tfa} and
DeFRCN~\cite{qiao2021defrcn}, and foundation-model detectors such as DE-ViT~\cite{zhang2023devit}, which builds its
class prototypes from the base data with a large self-supervised backbone, assume that the base data remain available
(Sec.~\ref{sec:related_work}) and are therefore not listed.

NIFF reports a higher novel AP than our rows. It builds on DeFRCN~\cite{qiao2021defrcn}, a two-stage Faster R-CNN~\cite{ren2015faster} detector designed for
few-shot transfer. In NIFF's own results, DeFRCN fine-tuned on the novel classes without base data already reaches 15.6
and 17.4 nAP at $K=5$ and 10, while its bAP drops to 26.3 and 18.5; NIFF recovers the base AP. Its novel AP therefore
mainly reflects the detector and its fine-tuning, not how forgetting is controlled. The comparison that isolates the
latter is the one in Sec.~\ref{sec:results}, where every method starts from the same source model. {The table therefore shows a
trade-off rather than a ranking: when the base data are available for a base stage, methods that use them, such as
NIFF, can reach a higher novel AP; when only a trained checkpoint is available, as in our setting, they do not apply,
and DBOD does.}}
\begin{table}[h]
\centering\small\setlength{\tabcolsep}{3.8pt}
\caption{{Published methods with their own base training: COCO results reported in the papers, for reference
only (copied, not reproduced). The rows differ in detector and base model and should not be compared with each other;
Sec.~\ref{A:published}.} Ours: the models of Sec.~\ref{sec:results}. {Dash (--): not reported (NIFF reports $K=5$, 10
and 30 only).}}\label{tab:published}
\ifsupp\input{tab_published}\else\resizebox{\linewidth}{!}{\input{tab_published}}\fi
\end{table}
\begin{table}[!htbp]
\centering\small\setlength{\tabcolsep}{3pt}
\caption{{Evaluation on various versions of YOLO11. Results are on VOC split 1:} bAP50 / nAP50, mean over three seeds, and the nAP50 gain of ours over the LwF
curve at the same bAP50 ({\ifsupp Sec.~\ref{A:methods}\else Sec.~\ref{sec:baselines}\fi}). YOLO11s: the split-1 models of Sec.~\ref{sec:results}. Frozen keeps the base
outputs, so its bAP50 is the source detector's{, up to 0.1 from the novel rows}.}\label{tab:size}
\input{tab_supp_size}
\end{table}

{
\subsection{Evaluation on various versions of YOLO11}\label{A:size}
{In Sec.~\ref{sec:results}, we report the results of our method on YOLO11s. Here, we provide the results on other
variants of YOLO11, including YOLO11n, YOLO11m, YOLO11l and YOLO11x. In this evaluation,
we repeated the VOC split-1 experiments with YOLO11n, s, m, l and x (about 2.6, 9.4, 20.1, 25.3 and 56.9\,M
parameters), at $K\in\{1,5,10\}$ with three seeds. Each source detector was trained as the YOLO11s one (100 epochs,
batch 16, $640$-pixel images, backbone initialised on ImageNet-1k) and reaches 76.3, 79.9, 81.2, 82.1 and 82.3 bAP.
The adaptation, the guidance and the budget search were unchanged; only the width of the object feature followed the
detector. Table~\ref{tab:size} compares ours at $\epsilon\in\{0.5,1\}$ with Frozen and LwF at
$\lambda\in\{1,10,100,1000\}$.

At equal base AP, ours is above the LwF curve in 27 of the 30 size, budget and $K$ cells. The mean gain is +1.8 /
+2.9 nAP50 (at $\epsilon=1$ / $0.5$) for YOLO11n, +3.7 / +7.3 for YOLO11s, +5.0 / +5.6 for YOLO11m, +5.4 / +5.4 for
YOLO11l and +1.3 / +3.3 for YOLO11x. The method therefore carries over to every variant of YOLO11, with the three
exceptions below.

The first exception is YOLO11n at $\epsilon=1$, $K=10$ ($-0.1$). The other two are YOLO11x at $K=1$, where ours is
3.5 ($\epsilon=1$) and 2.5 ($\epsilon=0.5$) nAP50 below the LwF curve. The search explains why. It returns the
smallest $\mu$ that meets the budget, on the premise that using more of the budget buys novel accuracy. For YOLO11x
with one example per class, this premise fails: on seed 0, the model at $\mu=1$ (drift 0.31) reaches 80.0 / 26.3
bAP50 / nAP50, about 11 nAP50 above the LwF curve, while the models at $\mu=0.316$ (drift 0.40) and $\mu=0.178$
(drift 0.47) reach 78.7 / 19.2 and 76.6 / 17.6. Beyond a drift of about 0.3, this detector loses novel AP as well as
base AP, so the budget $\epsilon=0.5$ is too loose for it at $K=1$, and a tighter budget would avoid the loss.

Larger detectors drift less for the same $\mu$. For YOLO11m, YOLO11l and YOLO11x, the budget $\epsilon=1$ is not
binding: even the smallest $\mu$ that the search can reach, $\mu=0.133$, meets it. The search therefore returns this
$\mu$, and the final drift stays below the budget (YOLO11l: 0.62--0.68 at $K=1$, 0.79--0.92 at $K=5$ and~10). The
guarantee holds, but these models do not use the whole budget; a search range that includes smaller values of $\mu$
would let them. At $\epsilon=0.5$, two YOLO11l seeds and one YOLO11x seed end slightly over the budget after the extra
search step (YOLO11l: drift 0.53 at $K=1$ and 0.51 at $K=5$; YOLO11x: 0.502 at $K=5$); all other returned models meet
their budgets.}
}

%% file: fig_guidance.tex
\definecolor{gfrozen}{HTML}{8ECFEA}
\definecolor{gtrain}{HTML}{F5C6A5}
\definecolor{gloss}{HTML}{CDEBC4}
\definecolor{garrow}{HTML}{1F5F7F}
\providecommand{\gtrap}[7]{%
  \fill[#7] ({#2-#4/2},{#3-#5/2}) -- ({#2+#4/2},{#3-#6/2}) -- ({#2+#4/2},{#3+#6/2}) -- ({#2-#4/2},{#3+#5/2}) -- cycle;
  \coordinate (#1) at (#2,#3); \coordinate (#1-w) at ({#2-#4/2},#3); \coordinate (#1-e) at ({#2+#4/2},#3);
  \coordinate (#1-n) at (#2,{#3+(#5+#6)/4}); \coordinate (#1-s) at (#2,{#3-(#5+#6)/4});}
\begin{tikzpicture}[x=1cm, y=1cm, font=\small,
    arr/.style={-{Latex[length=2mm]}, garrow, line width=0.7pt},
    note/.style={font=\footnotesize, text=black!70, align=center},
    blk/.style={fill=gtrain, rounded corners=2pt, align=center, inner sep=3pt, minimum height=0.95cm},
    lossbox/.style={draw=garrow!60, fill=gloss, rounded corners=2pt, align=center, inner sep=3pt},
    frame/.style={draw=black!70, dashed, rounded corners=3pt}]
  \node[anchor=west, font=\small] at (0,3.05) {\textbf{1. Exemplar tokens of object $k$}
    \;\footnotesize(the MAE is frozen, so the tokens never change: they are computed once, before the adaptation)};
  \node[inner sep=0] (img) at (1.15,1.75) {\includegraphics[height=1.9cm]{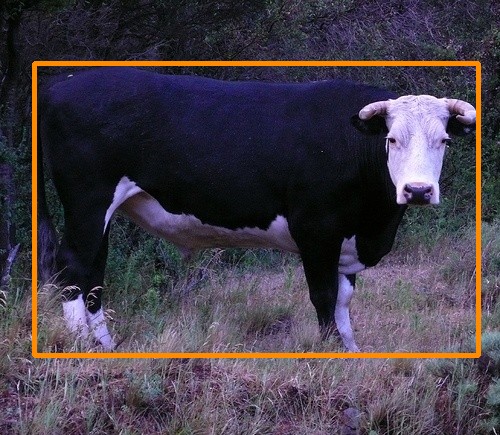}};
  \node[note, anchor=north] at (img.south) {$K$-shot image,\\object $k$ of class $c$};
  \node[inner sep=0] (can) at (4.0,1.75) {\includegraphics[height=1.9cm]{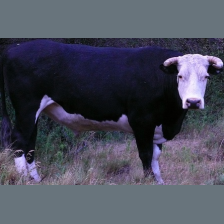}};
  \node[note, anchor=north] at (can.south) {object crop on a\\$224\times224$ canvas};
  \node[inner sep=0] (pat) at (7.1,1.75) {\includegraphics[height=1.9cm]{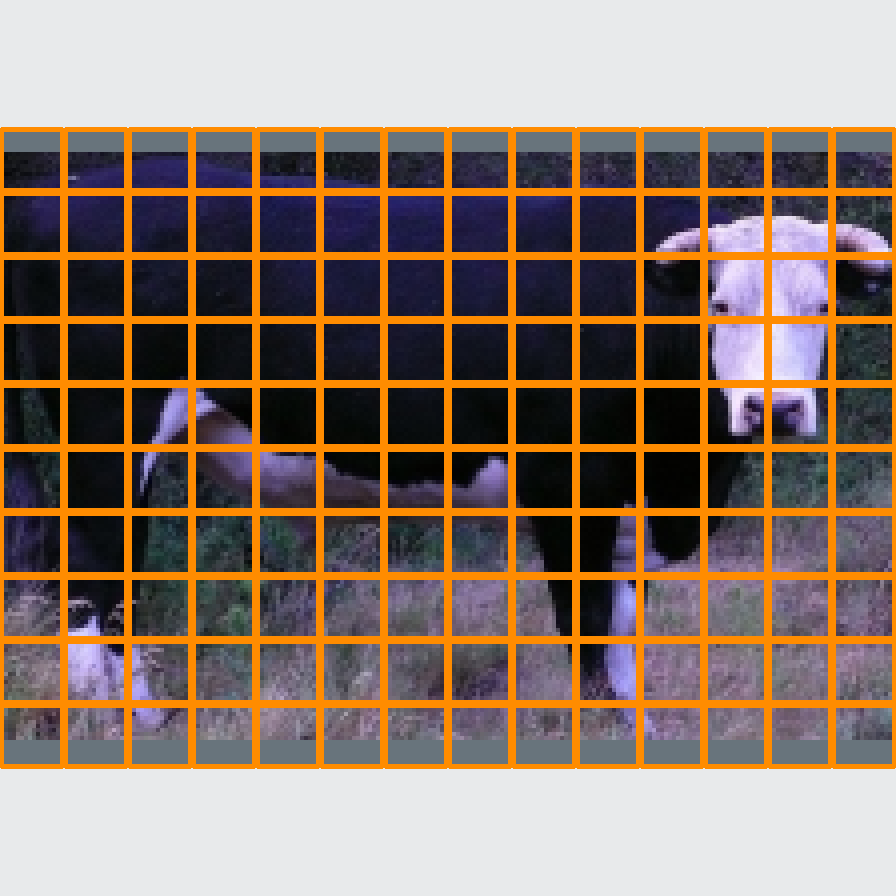}};
  \node[note, anchor=north] at (pat.south) {$n_k$ patches $\ge$50\% covered\\(outlined; here $n_k=140$)};
  \gtrap{mae}{10.0}{1.75}{2.0}{1.3}{0.75}{gfrozen}
  \node at (mae) [xshift=-3pt] {MAE ViT};
  \node[note, anchor=north] at (10.0,1.0) {ViT-B/16, frozen};
  \node[align=center] (tok) at (13.3,1.75) {$n_k$ patch tokens\\$\in\mathbb{R}^{n_k\times768}$};
  \draw[arr] (img.east) -- (can.west); \draw[arr] (can.east) -- (pat.west);
  \draw[arr] (pat.east) -- (mae-w); \draw[arr] (mae-e) -- (tok.west);
  \node[anchor=east, font=\small] at (12.6,-0.4) {\textbf{2. Guidance module $g$} \;\footnotesize(trained, in alternation with the detector)};
  \node[blk, minimum width=2.55cm] (proj) at (1.55,-1.45) {Linear $768\!\to\!d$\\+ LayerNorm};
  \node[blk, minimum width=2.55cm] (cat) at (4.6,-1.45) {pad to 196 tokens,\\prepend summary token};
  \node[blk, minimum width=3.3cm] (tf) at (8.05,-1.45) {2 pre-norm transformer\\layers (4 heads, FFN $2d$)};
  \node[blk, minimum width=2.3cm] (ln) at (11.3,-1.45) {LayerNorm at\\summary token};
  \node[align=center] (u) at (13.6,-1.45) {guided vector\\$u_{c,k}\in\mathbb{R}^{d}$};
  \draw[arr] (tok.south) |- (8.0,-0.05) -| (proj.north);
  \draw[arr] (proj) -- (cat); \draw[arr] (cat) -- (tf); \draw[arr] (tf) -- (ln); \draw[arr] (ln) -- (u);
  \node[note, anchor=north] at (6.3,-2.02) {padding masked in the attention: one vector of dimension $d$ for any $n_k$};
  \draw[frame] (0.05,-2.6) rectangle (12.6,-0.6);
  \node[lossbox] (loss) at (13.6,-3.45) {$\mathcal{L}_{\rm con}$\\[-1pt]\scriptsize contrastive (InfoNCE)};
  \node[note, anchor=east] (pos) at (11.9,-3.2) {positives $P_{c,k}$: detector features of object $k$ (assigned anchors or matched queries)};
  \node[note, anchor=east] (neg) at (11.9,-3.75) {negatives $\mathcal{Q}_c$: hard unassigned anchors or queries, and objects of the other novel classes};
  \draw[arr] (u.south) -- (loss.north);
  \draw[arr] (pos.east) -- (loss.west |- pos.east); \draw[arr] (neg.east) -- (loss.west |- neg.east);
\end{tikzpicture}

%% file: tab_supp_nruns.tex
\begin{tabular}{ccccccccc}
\toprule
 & \multicolumn{4}{c}{PASCAL VOC (AP50)} & \multicolumn{4}{c}{COCO (AP)} \\
\cmidrule(lr){2-5}\cmidrule(lr){6-9}
Runs & feasible & drift$/\epsilon$ & $|\Delta\mathrm{bAP}|$ & $|\Delta\mathrm{nAP}|$ & feasible & drift$/\epsilon$ & $|\Delta\mathrm{bAP}|$ & $|\Delta\mathrm{nAP}|$ \\
\midrule
1 & 19/30 & 0.67 & 2.74 & 0.80 & 4/6 & 0.77 & 0.71 & 1.11 \\
2 & 25/30 & 0.79 & 0.96 & 1.08 & 5/6 & 0.84 & 0.55 & 0.28 \\
3 & 26/30 & 0.89 & 0.33 & 0.25 & 5/6 & 0.94 & 0.10 & 0.04 \\
4 & 30/30 & 0.94 & 0.00 & 0.00 & 6/6 & 0.97 & 0.00 & 0.00 \\
\bottomrule
\end{tabular}

%% file: tab_supp_voc_splits.tex
\begin{tabular}{lccccc}
\toprule
Method & $K{=}1$ & $K{=}2$ & $K{=}3$ & $K{=}5$ & $K{=}10$ \\
\midrule
\multicolumn{6}{l}{\textit{Split 1}} \\
Fine-tune all & 3.6 / 20.9 & 7.4 / 18.6 & 8.7 / 23.8 & 9.9 / 30.7 & 11.2 / 38.3 \\
Frozen (iTFA) & 79.9 / 13.6 & 79.9 / 5.1 & 79.9 / 13.1 & 79.9 / 6.8 & 79.9 / 11.6 \\
LwF $\lambda{=}1$ & 65.7 / 22.1 & 66.3 / 21.4 & 62.9 / 26.2 & 62.8 / 37.5 & 64.1 / 42.4 \\
LwF $\lambda{=}10$ & 72.0 / 24.7 & 71.4 / 23.6 & 68.8 / 29.0 & 67.5 / 37.7 & 68.7 / 42.9 \\
LwF $\lambda{=}100$ & 76.8 / 23.8 & 77.0 / 20.7 & 76.4 / 23.8 & 76.0 / 31.6 & 76.1 / 40.9 \\
LwF $\lambda{=}1000$ & 79.3 / 21.5 & 79.1 / 14.7 & 79.1 / 22.1 & 79.1 / 22.9 & 79.5 / 36.6 \\
Budget w/o guidance, $\epsilon{=}1$ & 70.2 / 13.9 & 66.9 / 12.0 & 68.4 / 18.8 & 68.3 / 27.5 & 71.4 / 35.9 \\
Budget w/o guidance, $\epsilon{=}0.5$ & 75.8 / 14.7 & 76.6 / 12.0 & 77.4 / 17.1 & 77.2 / 23.8 & 79.0 / 33.2 \\
\textbf{Ours}, $\epsilon{=}2$ & 68.2 / 26.7 & 67.8 / 19.2 & 66.9 / 28.3 & 65.6 / 33.7 & 67.2 / 42.1 \\
\textbf{Ours}, $\epsilon{=}1$ & 71.8 / 26.9 & 74.6 / 28.7 & 72.3 / 32.1 & 71.5 / 40.2 & 74.2 / 44.9 \\
\textbf{Ours}, $\epsilon{=}0.5$ & 77.6 / 30.1 & 77.9 / 27.3 & 77.5 / 31.6 & 77.6 / 38.4 & 78.2 / 41.8 \\
\textbf{Ours}, $\epsilon{=}0.25$ & 79.1 / 25.6 & 79.6 / 17.8 & 79.5 / 27.6 & 79.7 / 28.9 & 79.9 / 34.0 \\
\midrule
\multicolumn{6}{l}{\textit{Split 2}} \\
Fine-tune all & 1.6 / 8.6 & 4.1 / 10.3 & 6.7 / 20.1 & 6.4 / 19.2 & 5.8 / 26.9 \\
Frozen (iTFA) & 79.9 / 4.3 & 79.9 / 3.0 & 79.9 / 9.8 & 79.9 / 3.3 & 80.0 / 4.0 \\
LwF $\lambda{=}1$ & 60.5 / 10.3 & 60.5 / 12.1 & 59.2 / 22.4 & 56.3 / 20.8 & 55.4 / 29.7 \\
LwF $\lambda{=}10$ & 69.2 / 8.2 & 67.8 / 12.0 & 65.8 / 22.9 & 64.9 / 20.3 & 64.9 / 28.4 \\
LwF $\lambda{=}100$ & 76.7 / 8.2 & 75.6 / 10.9 & 74.7 / 20.7 & 75.0 / 22.9 & 75.0 / 31.1 \\
LwF $\lambda{=}1000$ & 78.5 / 12.1 & 78.0 / 8.9 & 78.4 / 17.9 & 78.4 / 19.2 & 78.7 / 30.8 \\
Budget w/o guidance, $\epsilon{=}1$ & 69.1 / 8.4 & 62.2 / 10.5 & 62.3 / 18.5 & 66.1 / 17.6 & 69.5 / 24.3 \\
Budget w/o guidance, $\epsilon{=}0.5$ & 76.4 / 9.4 & 75.4 / 11.1 & 74.4 / 20.2 & 77.6 / 18.5 & 78.9 / 24.3 \\
\textbf{Ours}, $\epsilon{=}2$ & 58.9 / 6.3 & 56.2 / 8.0 & 56.5 / 16.9 & 60.0 / 23.4 & 62.4 / 31.1 \\
\textbf{Ours}, $\epsilon{=}1$ & 68.0 / 9.1 & 67.5 / 10.4 & 65.0 / 23.0 & 71.1 / 26.4 & 71.7 / 32.9 \\
\textbf{Ours}, $\epsilon{=}0.5$ & 77.0 / 11.5 & 75.4 / 11.1 & 74.6 / 23.3 & 77.1 / 24.7 & 78.5 / 29.5 \\
\textbf{Ours}, $\epsilon{=}0.25$ & 79.1 / 10.7 & 79.0 / 9.1 & 78.9 / 19.0 & 79.6 / 13.3 & 79.8 / 21.4 \\
\midrule
\multicolumn{6}{l}{\textit{Split 3}} \\
Fine-tune all & 3.5 / 14.7 & 7.6 / 17.1 & 7.3 / 24.8 & 6.6 / 26.4 & 9.4 / 32.7 \\
Frozen (iTFA) & 80.9 / 7.3 & 80.9 / 5.2 & 80.9 / 4.5 & 80.9 / 4.1 & 80.9 / 3.0 \\
LwF $\lambda{=}1$ & 67.0 / 17.5 & 66.6 / 19.2 & 62.4 / 24.4 & 64.2 / 29.6 & 63.4 / 34.7 \\
LwF $\lambda{=}10$ & 73.4 / 17.4 & 72.4 / 21.5 & 69.5 / 22.1 & 69.9 / 27.8 & 68.8 / 33.8 \\
LwF $\lambda{=}100$ & 78.4 / 15.3 & 78.2 / 19.5 & 77.6 / 24.9 & 77.6 / 31.7 & 77.3 / 34.7 \\
LwF $\lambda{=}1000$ & 79.9 / 11.9 & 80.2 / 15.6 & 79.9 / 20.8 & 80.1 / 23.8 & 80.2 / 32.4 \\
Budget w/o guidance, $\epsilon{=}1$ & 69.1 / 10.7 & 69.1 / 17.3 & 62.4 / 16.6 & 66.3 / 23.9 & 67.9 / 31.3 \\
Budget w/o guidance, $\epsilon{=}0.5$ & 77.5 / 11.6 & 78.1 / 15.0 & 73.1 / 21.8 & 78.3 / 25.3 & 78.9 / 30.4 \\
\textbf{Ours}, $\epsilon{=}2$ & 63.7 / 16.6 & 65.4 / 18.0 & 62.7 / 26.5 & 65.7 / 33.6 & 65.5 / 36.5 \\
\textbf{Ours}, $\epsilon{=}1$ & 72.6 / 17.5 & 73.7 / 19.4 & 73.1 / 28.2 & 73.4 / 30.7 & 73.6 / 36.8 \\
\textbf{Ours}, $\epsilon{=}0.5$ & 78.4 / 20.9 & 78.1 / 19.9 & 77.3 / 27.8 & 79.0 / 29.6 & 79.2 / 33.9 \\
\textbf{Ours}, $\epsilon{=}0.25$ & 80.4 / 23.8 & 80.6 / 17.3 & 80.5 / 21.7 & 80.8 / 20.2 & 80.7 / 26.2 \\
\bottomrule
\end{tabular}

%% file: tab_supp_std_voc.tex
\begin{tabular}{lccccc}
\toprule
Method & $K{=}1$ & $K{=}2$ & $K{=}3$ & $K{=}5$ & $K{=}10$ \\
\midrule
\multicolumn{6}{l}{\textit{Split 1}} \\
Fine-tune all & 1.6 / 0.9 & 0.2 / 2.0 & 1.3 / 1.1 & 0.7 / 1.1 & 0.7 / 0.5 \\
Frozen (iTFA) & 0.0 / 0.1 & 0.0 / 0.7 & 0.0 / 0.6 & 0.0 / 0.3 & 0.0 / 0.4 \\
LwF $\lambda{=}1$ & 0.6 / 2.2 & 0.3 / 1.4 & 0.6 / 0.9 & 1.1 / 2.0 & 0.8 / 3.1 \\
LwF $\lambda{=}10$ & 0.1 / 1.7 & 0.3 / 2.0 & 0.3 / 2.1 & 0.9 / 0.6 & 0.4 / 0.9 \\
LwF $\lambda{=}100$ & 0.2 / 1.3 & 0.2 / 1.0 & 0.2 / 1.8 & 0.1 / 0.9 & 0.1 / 0.4 \\
LwF $\lambda{=}1000$ & 0.0 / 1.4 & 0.2 / 0.9 & 0.2 / 0.5 & 0.1 / 0.9 & 0.1 / 1.4 \\
Budget w/o guidance, $\epsilon{=}1$ & 1.1 / 2.2 & 1.3 / 1.1 & 0.7 / 0.9 & 1.2 / 0.6 & 0.2 / 1.2 \\
Budget w/o guidance, $\epsilon{=}0.5$ & 0.7 / 3.1 & 0.2 / 0.7 & 0.1 / 0.7 & 0.8 / 1.7 & 0.2 / 0.7 \\
\textbf{Ours}, $\epsilon{=}2$ & 0.4 / 1.2 & 0.7 / 1.2 & 0.7 / 1.7 & 1.0 / 1.0 & 1.5 / 2.0 \\
\textbf{Ours}, $\epsilon{=}1$ & 0.3 / 1.1 & 0.4 / 0.5 & 0.2 / 0.8 & 0.7 / 0.6 & 0.3 / 0.9 \\
\textbf{Ours}, $\epsilon{=}0.5$ & 0.0 / 0.7 & 0.2 / 1.1 & 0.1 / 1.0 & 0.1 / 1.2 & 0.3 / 0.5 \\
\textbf{Ours}, $\epsilon{=}0.25$ & 0.1 / 0.5 & 0.0 / 0.9 & 0.1 / 1.9 & 0.1 / 0.8 & 0.0 / 1.1 \\
\midrule
\multicolumn{6}{l}{\textit{Split 2}} \\
Fine-tune all & 0.3 / 0.5 & 0.7 / 1.1 & 0.6 / 0.2 & 1.8 / 1.0 & 0.5 / 1.5 \\
Frozen (iTFA) & 0.0 / 0.1 & 0.0 / 0.1 & 0.0 / 0.5 & 0.0 / 0.1 & 0.0 / 0.2 \\
LwF $\lambda{=}1$ & 0.7 / 0.4 & 0.3 / 0.3 & 0.5 / 0.5 & 1.1 / 1.8 & 0.4 / 1.3 \\
LwF $\lambda{=}10$ & 0.3 / 0.7 & 0.3 / 0.5 & 0.5 / 0.2 & 0.5 / 0.9 & 0.6 / 1.4 \\
LwF $\lambda{=}100$ & 0.1 / 0.9 & 0.2 / 1.3 & 0.3 / 0.7 & 0.1 / 0.6 & 0.4 / 0.3 \\
LwF $\lambda{=}1000$ & 0.1 / 0.7 & 0.3 / 0.6 & 0.1 / 0.3 & 0.2 / 1.4 & 0.2 / 0.7 \\
Budget w/o guidance, $\epsilon{=}1$ & 1.1 / 1.2 & 0.5 / 0.6 & 0.4 / 0.4 & 0.5 / 1.2 & 0.5 / 1.2 \\
Budget w/o guidance, $\epsilon{=}0.5$ & 0.2 / 1.6 & 0.4 / 0.5 & 0.1 / 1.2 & 0.0 / 1.5 & 0.1 / 1.6 \\
\textbf{Ours}, $\epsilon{=}2$ & 1.6 / 1.4 & 0.3 / 0.8 & 0.9 / 1.1 & 0.8 / 1.7 & 1.1 / 2.0 \\
\textbf{Ours}, $\epsilon{=}1$ & 0.3 / 0.7 & 1.7 / 0.5 & 0.5 / 0.9 & 0.6 / 0.6 & 0.4 / 1.2 \\
\textbf{Ours}, $\epsilon{=}0.5$ & 0.2 / 0.4 & 0.8 / 0.4 & 0.1 / 1.5 & 0.1 / 1.0 & 0.1 / 1.3 \\
\textbf{Ours}, $\epsilon{=}0.25$ & 0.2 / 1.1 & 0.0 / 0.8 & 0.2 / 0.9 & 0.1 / 1.5 & 0.0 / 1.2 \\
\midrule
\multicolumn{6}{l}{\textit{Split 3}} \\
Fine-tune all & 1.1 / 1.4 & 0.4 / 1.1 & 1.9 / 1.1 & 0.9 / 0.9 & 0.6 / 0.2 \\
Frozen (iTFA) & 0.0 / 0.1 & 0.0 / 0.2 & 0.0 / 0.2 & 0.0 / 0.1 & 0.0 / 0.2 \\
LwF $\lambda{=}1$ & 0.5 / 2.4 & 0.2 / 1.3 & 0.9 / 1.5 & 1.2 / 0.5 & 0.0 / 0.9 \\
LwF $\lambda{=}10$ & 0.3 / 0.7 & 0.2 / 1.2 & 0.4 / 0.5 & 0.4 / 1.3 & 0.5 / 1.4 \\
LwF $\lambda{=}100$ & 0.1 / 1.0 & 0.2 / 1.3 & 0.1 / 1.5 & 0.2 / 0.9 & 0.2 / 1.7 \\
LwF $\lambda{=}1000$ & 0.1 / 0.2 & 0.2 / 0.5 & 0.1 / 1.0 & 0.1 / 1.1 & 0.1 / 1.5 \\
Budget w/o guidance, $\epsilon{=}1$ & 0.5 / 1.0 & 2.2 / 0.6 & 1.8 / 0.9 & 1.6 / 1.7 & 0.5 / 0.5 \\
Budget w/o guidance, $\epsilon{=}0.5$ & 0.3 / 1.5 & 0.3 / 0.6 & 0.9 / 0.5 & 0.4 / 0.8 & 0.2 / 0.3 \\
\textbf{Ours}, $\epsilon{=}2$ & 1.3 / 1.3 & 0.3 / 0.8 & 0.2 / 1.4 & 1.0 / 0.3 & 1.3 / 1.3 \\
\textbf{Ours}, $\epsilon{=}1$ & 0.5 / 0.9 & 0.3 / 0.4 & 0.4 / 0.5 & 0.1 / 0.2 & 0.8 / 0.9 \\
\textbf{Ours}, $\epsilon{=}0.5$ & 0.2 / 0.8 & 0.4 / 1.2 & 0.1 / 1.3 & 0.1 / 0.5 & 0.3 / 1.4 \\
\textbf{Ours}, $\epsilon{=}0.25$ & 0.1 / 1.0 & 0.1 / 1.2 & 0.0 / 1.6 & 0.1 / 0.3 & 0.0 / 0.1 \\
\bottomrule
\end{tabular}

%% file: tab_supp_std_coco.tex
\begin{tabular}{lcccc}
\toprule
Method & $K{=}1$ & $K{=}5$ & $K{=}10$ & $K{=}30$ \\
\midrule
Fine-tune all & 0.1 / 0.4 & 1.2 / 0.3 & 0.3 / 0.2 & 0.5 / 0.1 \\
Frozen (iTFA) & 0.1 / 0.1 & 0.0 / 0.1 & 0.1 / 0.1 & 0.0 / 0.1 \\
LwF $\lambda{=}10$ & 0.3 / 0.3 & 0.6 / 0.5 & 0.3 / 0.5 & 0.1 / 0.1 \\
LwF $\lambda{=}100$ & 0.3 / 0.2 & 0.2 / 0.2 & 0.3 / 0.2 & 0.2 / 0.1 \\
LwF $\lambda{=}1000$ & 0.1 / 0.1 & 0.2 / 0.3 & 0.1 / 0.2 & 0.2 / 0.1 \\
LwF $\lambda{=}10000$ & 0.3 / 0.2 & 0.3 / 0.3 & 0.4 / 0.2 & 0.3 / 0.2 \\
Budget w/o guidance, $\epsilon{=}0.5$ & 0.2 / 0.4 & 0.5 / 0.2 & 0.2 / 0.2 & 0.1 / 0.0 \\
\textbf{Ours}, $\epsilon{=}0.5$ & 0.7 / 0.2 & 0.2 / 0.1 & 0.1 / 0.1 & 0.1 / 0.2 \\
\textbf{Ours}, $\epsilon{=}0.25$ & 0.3 / 0.1 & 0.0 / 0.2 & 0.0 / 0.1 & 0.0 / 0.5 \\
\bottomrule
\end{tabular}

%% file: tab_supp_std_detr.tex
\begin{tabular}{lcccccc}
\toprule
 & \multicolumn{3}{c}{VOC split 1 (bAP / nAP)} & \multicolumn{3}{c}{COCO (bAP / nAP)} \\
\cmidrule(lr){2-4}\cmidrule(lr){5-7}
Method & $K{=}1$ & $K{=}5$ & $K{=}10$ & $K{=}1$ & $K{=}5$ & $K{=}10$ \\
\midrule
Frozen (iTFA) & 0.0 / 0.2 & 0.0 / 0.1 & 0.0 / 0.1 & 0.0 / 0.0 & 0.0 / 0.0 & 0.0 / 0.1 \\
LwF $\lambda{=}10$ & 0.1 / 1.2 & 0.1 / 0.3 & 0.1 / 0.2 & 0.1 / 0.0 & 0.0 / 0.0 & 0.1 / 0.1 \\
LwF $\lambda{=}100$ & 0.0 / 0.5 & 0.0 / 0.4 & 0.1 / 0.5 & 0.0 / 0.0 & 0.0 / 0.1 & 0.0 / 0.1 \\
LwF $\lambda{=}1000$ & 0.0 / 0.1 & 0.0 / 0.5 & 0.0 / 0.7 & 0.0 / 0.0 & 0.0 / 0.0 & 0.0 / 0.0 \\
iDETR-KD $s{=}1$ & 0.1 / 0.3 & 0.0 / 0.9 & 0.0 / 0.5 & 0.1 / 0.0 & 0.1 / 0.0 & 0.1 / 0.1 \\
iDETR-KD $s{=}10$ & 0.0 / 0.1 & 0.0 / 0.1 & 0.1 / 0.2 & 0.0 / 0.0 & 0.0 / 0.0 & 0.1 / 0.1 \\
\textbf{Ours} $\mu{=}0.1$ & 0.4 / 0.5 & 0.2 / 0.9 & 0.1 / 0.6 & 0.1 / 0.1 & 0.0 / 0.1 & 0.3 / 0.1 \\
\textbf{Ours} $\mu{=}0.316$ & 0.0 / 0.6 & 0.1 / 0.4 & 0.1 / 0.5 & 0.1 / 0.0 & 0.2 / 0.0 & 0.1 / 0.1 \\
\textbf{Ours} $\mu{=}1$ & 0.1 / 0.4 & 0.0 / 0.7 & 0.1 / 0.3 & 0.0 / 0.1 & 0.1 / 0.1 & 0.1 / 0.1 \\
\textbf{Ours} $\mu{=}3.16$ & 0.0 / 0.1 & 0.0 / 0.6 & 0.0 / 0.2 & 0.0 / 0.0 & 0.0 / 0.1 & 0.0 / 0.2 \\
\textbf{Ours} $\mu{=}10$ & 0.0 / 0.0 & 0.1 / 1.5 & 0.0 / 0.3 & 0.0 / 0.0 & 0.0 / 0.1 & 0.0 / 0.1 \\
\bottomrule
\end{tabular}

%% file: tab_supp_samples.tex
\begin{tabular}{lcccc}
\toprule
 & \multicolumn{2}{c}{$K{=}1$} & \multicolumn{2}{c}{$K{=}10$} \\
\cmidrule(lr){2-3}\cmidrule(lr){4-5}
Method & bAP50 & nAP50 & bAP50 & nAP50 \\
\midrule
Fine-tune all & 4.0\,{\scriptsize$\pm$2.4} & 18.8\,{\scriptsize$\pm$7.5} & 8.7\,{\scriptsize$\pm$2.8} & 37.7\,{\scriptsize$\pm$3.9} \\
Frozen (iTFA) & 79.8\,{\scriptsize$\pm$0.2} & 12.5\,{\scriptsize$\pm$3.5} & 79.9\,{\scriptsize$\pm$0.0} & 16.0\,{\scriptsize$\pm$1.7} \\
LwF $\lambda{=}1$ & 66.3\,{\scriptsize$\pm$0.3} & 21.4\,{\scriptsize$\pm$8.2} & 60.4\,{\scriptsize$\pm$2.4} & 40.2\,{\scriptsize$\pm$4.9} \\
LwF $\lambda{=}10$ & 72.2\,{\scriptsize$\pm$0.9} & 23.3\,{\scriptsize$\pm$8.6} & 68.6\,{\scriptsize$\pm$2.7} & 43.8\,{\scriptsize$\pm$4.4} \\
LwF $\lambda{=}100$ & 76.6\,{\scriptsize$\pm$0.8} & 24.3\,{\scriptsize$\pm$7.7} & 76.4\,{\scriptsize$\pm$0.8} & 44.4\,{\scriptsize$\pm$3.2} \\
LwF $\lambda{=}1000$ & 78.5\,{\scriptsize$\pm$0.4} & 23.4\,{\scriptsize$\pm$6.3} & 78.9\,{\scriptsize$\pm$0.5} & 43.2\,{\scriptsize$\pm$2.7} \\
Budget w/o guidance, $\epsilon{=}0.5$ & 70.5\,{\scriptsize$\pm$3.0} & 20.9\,{\scriptsize$\pm$6.7} & 77.1\,{\scriptsize$\pm$1.0} & 40.2\,{\scriptsize$\pm$2.3} \\
\textbf{Ours}, $\epsilon{=}0.5$ & 73.6\,{\scriptsize$\pm$3.1} & 26.8\,{\scriptsize$\pm$6.3} & 77.3\,{\scriptsize$\pm$0.7} & 45.9\,{\scriptsize$\pm$3.1} \\
\bottomrule
\end{tabular}

\vspace{6pt}

\setlength{\tabcolsep}{3pt}
\begin{tabular}{llrrrrrc}
\toprule
 & & \multicolumn{5}{c}{Sample} & \\
\cmidrule(lr){3-7}
$K$ & Method & 1 & 2 & 3 & 4 & 5 & Mean \\
\midrule
1 & w/o guidance & $-3.6$ & $-4.6$ & $-3.1$ & $-4.6$ & $-4.8$ & $-4.1$ \\
 & Ours & $+3.7$ & $+1.7$ & $+1.5$ & $+0.6$ & $+1.2$ & $+1.8$ \\
\midrule
10 & w/o guidance & $-3.7$ & $-3.1$ & $-4.2$ & $-2.8$ & $-5.2$ & $-3.8$ \\
 & Ours & $+5.1$ & $+1.0$ & $+1.5$ & $+2.1$ & $-0.1$ & $+1.9$ \\
\bottomrule
\end{tabular}

%% file: tab_supp_samples_detr.tex
\begin{tabular}{lcccc}
\toprule
 & \multicolumn{2}{c}{$K{=}1$} & \multicolumn{2}{c}{$K{=}10$} \\
\cmidrule(lr){2-3}\cmidrule(lr){4-5}
Method & bAP50 & nAP50 & bAP50 & nAP50 \\
\midrule
Frozen (iTFA) & 75.9\,{\scriptsize$\pm$0.0} & 6.4\,{\scriptsize$\pm$2.7} & 75.8\,{\scriptsize$\pm$0.0} & 17.6\,{\scriptsize$\pm$2.2} \\
\midrule
LwF $\lambda{=}10$ & 74.1\,{\scriptsize$\pm$0.7} & 9.3\,{\scriptsize$\pm$2.5} & 74.3\,{\scriptsize$\pm$0.2} & 17.4\,{\scriptsize$\pm$1.8} \\
LwF $\lambda{=}100$ & 75.5\,{\scriptsize$\pm$0.3} & 8.6\,{\scriptsize$\pm$2.5} & 75.5\,{\scriptsize$\pm$0.1} & 16.2\,{\scriptsize$\pm$1.5} \\
LwF $\lambda{=}1000$ & 75.8\,{\scriptsize$\pm$0.1} & 7.7\,{\scriptsize$\pm$3.0} & 75.7\,{\scriptsize$\pm$0.1} & 12.8\,{\scriptsize$\pm$0.6} \\
\midrule
\textbf{Ours} $\mu{=}0.316$ & 73.7\,{\scriptsize$\pm$0.2} & 9.2\,{\scriptsize$\pm$2.7} & 74.5\,{\scriptsize$\pm$0.2} & 18.0\,{\scriptsize$\pm$1.8} \\
\textbf{Ours} $\mu{=}1$ & 75.0\,{\scriptsize$\pm$0.2} & 9.3\,{\scriptsize$\pm$2.6} & 75.1\,{\scriptsize$\pm$0.1} & 17.7\,{\scriptsize$\pm$1.9} \\
\textbf{Ours} $\mu{=}3.16$ & 75.7\,{\scriptsize$\pm$0.1} & 8.1\,{\scriptsize$\pm$2.5} & 75.6\,{\scriptsize$\pm$0.2} & 15.9\,{\scriptsize$\pm$1.5} \\
\bottomrule
\end{tabular}

\vspace{6pt}

\setlength{\tabcolsep}{3pt}
\begin{tabular}{llrrrrrc}
\toprule
 & & \multicolumn{5}{c}{Sample} & \\
\cmidrule(lr){3-7}
$K$ & Ours & 1 & 2 & 3 & 4 & 5 & Mean \\
\midrule
1 & $\mu{=}0.316$ & $+0.3$ & $-0.2$ & $-0.8$ & $-0.1$ & $+0.1$ & $-0.1$ \\
 & $\mu{=}1$ & $+0.2$ & $+0.5$ & $+0.8$ & $-0.3$ & $+1.4$ & $+0.5$ \\
 & $\mu{=}3.16$ & $-0.2$ & $+1.3$ & $-0.1$ & $-0.7$ & $+0.7$ & $+0.2$ \\
\midrule
10 & $\mu{=}0.316$ & $+0.1$ & $+1.7$ & $+0.6$ & $+0.6$ & $+1.2$ & $+0.8$ \\
 & $\mu{=}1$ & $+0.2$ & $+1.9$ & $+2.0$ & $+0.3$ & $+1.4$ & $+1.2$ \\
 & $\mu{=}3.16$ & $+0.5$ & n/a & $+0.8$ & $-0.4$ & $+1.9$ & $+0.7$ \\
\bottomrule
\end{tabular}

%% file: tab_supp_interf.tex
\begin{tabular}{lcccccc}
\toprule
Method & $K{=}1$ & $K{=}2$ & $K{=}3$ & $K{=}5$ & $K{=}10$ & Mean \\
\midrule
\textbf{Ours} & 7.6 = 7.2 + 0.4 & 7.1 = 6.7 + 0.4 & 8.7 = 8.5 + 0.2 & 6.6 = 5.7 + 0.9 & 5.7 = 5.0 + 0.8 & 7.1 = 6.6 + 0.5 \\
Budget w/o guidance & 10.4 = 10.4 + 0.0 & 12.6 = 12.6 + 0.0 & 14.3 = 14.3 + 0.0 & 11.6 = 11.6 + 0.0 & 9.1 = 9.1 + 0.0 & 11.6 = 11.6 + 0.0 \\
LwF & 2.4 = 2.3 + 0.1 & 2.7 = 2.6 + 0.2 & 2.9 = 2.8 + 0.1 & 3.0 = 2.8 + 0.2 & 2.9 = 2.6 + 0.2 & 2.8 = 2.6 + 0.2 \\
\bottomrule
\end{tabular}

%% file: tab_supp_guidance.tex
\begin{tabular}{cccccc}
\toprule
 & & \multicolumn{3}{c}{nAP50 gain over LwF} & Alignment \\
\cmidrule(lr){3-5}\cmidrule(lr){6-6}
Split & $K$ & No guidance & Alignment & \textbf{Contrastive (ours)} & bAP50 / nAP50 \\
\midrule
1 & 1 & $-9.3$ & $-4.8$ & $+7.0$ & 76.9 / 18.9 \\
 & 2 & $-8.9$ & $-5.7$ & $+9.2$ & 77.5 / 13.5 \\
 & 3 & $-6.1$ & $-4.3$ & $+8.4$ & 77.9 / 18.5 \\
 & 5 & $-4.3$ & $-1.9$ & $+11.4$ & 77.6 / 25.3 \\
 & 10 & $-4.1$ & $-3.4$ & $+3.5$ & 78.7 / 34.3 \\
\midrule
2 & 1 & $-2.7$ & $-1.7$ & $-0.6$ & 76.0 / 10.3 \\
 & 2 & $+0.2$ & $+0.1$ & $+0.2$ & 75.8 / 10.8 \\
 & 3 & $-0.6$ & $-0.9$ & $+2.6$ & 74.5 / 19.9 \\
 & 5 & $-1.5$ & $-0.2$ & $+4.2$ & 78.1 / 19.2 \\
 & 10 & -- & -- & $-1.4$ & 79.1 / 24.7 \\
\midrule
3 & 1 & $-4.1$ & $-0.4$ & $+5.6$ & 77.3 / 15.4 \\
 & 2 & $-4.5$ & $-2.6$ & $+0.4$ & 78.4 / 16.5 \\
 & 3 & $-3.1$ & $-1.9$ & $+2.9$ & 73.2 / 23.1 \\
 & 5 & $-4.2$ & $-0.9$ & $+2.3$ & 79.0 / 26.5 \\
 & 10 & $-3.0$ & $-2.5$ & $+0.7$ & 79.1 / 30.7 \\
\midrule
\multicolumn{2}{l}{Mean} & $-4.0$ & $-2.2$ & $+3.8$ & \\
\multicolumn{2}{l}{Wins} & 1/14 & 1/14 & 13/15 & \\
\bottomrule
\end{tabular}

%% file: tab_supp_alpha.tex
\begin{tabular}{lcccccc}
\toprule
 & \multicolumn{3}{c}{$K{=}1$} & \multicolumn{3}{c}{$K{=}10$} \\
\cmidrule(lr){2-4}\cmidrule(lr){5-7}
$\alpha$ & bAP50 / nAP50 & sd & gain & bAP50 / nAP50 & sd & gain \\
\midrule
0 (budget w/o guidance) & 75.8 / 14.7 & 3.1 & $-9.3$ & 79.0 / 33.2 & 0.7 & $-4.1$ \\
0.25 & 77.4 / 29.3 & 0.6 & $+6.0$ & 78.5 / 38.9 & 0.1 & $+1.0$ \\
0.5 (current setting) & 77.6 / 30.1 & 0.7 & $+7.0$ & 78.2 / 41.8 & 0.5 & $+3.5$ \\
0.75 & 77.6 / 30.2 & 1.1 & $+7.2$ & 78.5 / 41.2 & 0.2 & $+3.3$ \\
1 & 77.3 / 30.9 & 1.2 & $+7.6$ & 78.5 / 42.1 & 0.4 & $+4.2$ \\
\bottomrule
\end{tabular}

%% file: tab_supp_copypaste.tex
\begin{tabular}{llccccc}
\toprule
 & & \multicolumn{3}{c}{VOC split 1 (bAP50 / nAP50)} & \multicolumn{2}{c}{COCO (bAP / nAP)} \\
\cmidrule(lr){3-5}\cmidrule(lr){6-7}
Method & Training images & $K{=}1$ & $K{=}5$ & $K{=}10$ & $K{=}1$ & $K{=}10$ \\
\midrule
Ours & original & 77.6 / 30.1 & 77.6 / 38.4 & 78.2 / 41.8 & 36.5 / 4.1 & 39.2 / 11.1 \\
 & copy-paste & 58.0 / 3.8 & 74.2 / 7.9 & 75.8 / 8.7 & 34.8 / 0.2 & 39.3 / 0.5 \\
\midrule
Budget w/o guidance & original & 75.8 / 14.7 & 77.2 / 23.8 & 79.0 / 33.2 & 35.9 / 4.4 & 37.2 / 11.3 \\
 & copy-paste & 53.5 / 4.9 & 74.0 / 8.6 & 75.4 / 9.6 & 36.2 / 0.2 & 40.5 / 0.3 \\
\midrule
LwF, $\lambda_1$ & original & 65.7 / 22.1 & 62.8 / 37.5 & 64.1 / 42.4 & 29.6 / 3.5 & 28.3 / 11.3 \\
 & copy-paste & 44.8 / 5.8 & 52.9 / 12.2 & 51.5 / 12.9 & 23.2 / 0.2 & 28.8 / 0.5 \\
\midrule
LwF, $\lambda_2$ & original & 72.0 / 24.7 & 67.5 / 37.7 & 68.7 / 42.9 & 35.4 / 4.1 & 35.7 / 12.0 \\
 & copy-paste & 54.4 / 5.4 & 60.1 / 10.6 & 62.6 / 11.2 & 31.2 / 0.2 & 37.0 / 0.4 \\
\midrule
LwF, $\lambda_3$ & original & 76.8 / 23.8 & 76.0 / 31.6 & 76.1 / 40.9 & 38.4 / 4.3 & 39.0 / 10.8 \\
 & copy-paste & 69.6 / 5.4 & 73.2 / 8.9 & 74.7 / 9.9 & 38.4 / 0.3 & 40.8 / 0.5 \\
\midrule
LwF, $\lambda_4$ & original & 79.3 / 21.5 & 79.1 / 22.9 & 79.5 / 36.6 & 37.1 / 3.4 & 37.7 / 7.3 \\
 & copy-paste & 75.9 / 5.2 & 78.2 / 5.5 & 78.5 / 6.2 & 41.1 / 0.5 & 41.5 / 0.4 \\
\bottomrule
\end{tabular}

%% file: tab_published.tex
\begin{tabular}{llccccc}
\toprule
 & & Source data & Base & \multicolumn{3}{c}{bAP / nAP} \\
\cmidrule(lr){5-7}
Method & Detector & in adaptation & training & $K{=}1$ & $K{=}5$ & $K{=}10$ \\
\midrule
ONCE~\cite{perezrua2020once} & CenterNet & no & meta-training & 17.9 / 0.7 & 17.9 / 1.0 & 17.9 / 1.2 \\
Sylph~\cite{yin2022sylph} & FCOS & no & meta-training & 29.8 / 0.9 & 35.5 / 1.4 & 35.8 / 1.6 \\
iMTFA~\cite{ganea2021imtfa} & Mask R-CNN & no & modified & 27.8 / 3.2 & 24.1 / 6.1 & 23.4 / 7.0 \\
Incremental-DETR~\cite{dong2023idetr} & Def.\ DETR & no & + self-supervised stage & 29.4 / 1.9 & 30.5 / 8.3 & 27.3 / 14.4 \\
NIFF~\cite{guirguis2023niff} & Faster R-CNN & no & + feature statistics & -- & 36.3 / 15.7 & 36.6 / 19.1 \\
\midrule
\textbf{Ours}, $\epsilon{=}0.5$ & YOLO11s & no & unchanged & 36.5 / 4.1 & 38.3 / 9.6 & 39.2 / 11.1 \\
\textbf{Ours}, $\mu{=}1$ & Def.\ DETR & no & unchanged & 34.3 / 1.5 & 34.2 / 4.6 & 34.0 / 6.4 \\
\bottomrule
\end{tabular}

%% file: tab_supp_size.tex
\begin{tabular}{llcccccc}
\toprule
 & & \multicolumn{3}{c}{bAP50 / nAP50} & \multicolumn{3}{c}{nAP50 gain over LwF} \\
\cmidrule(lr){3-5}\cmidrule(lr){6-8}
Detector & Method & $K{=}1$ & $K{=}5$ & $K{=}10$ & $K{=}1$ & $K{=}5$ & $K{=}10$ \\
\midrule
YOLO11n & Frozen (iTFA) & 76.3 / 12.1 & 76.3 / 6.7 & 76.3 / 6.4 &  &  &  \\
 & LwF $\lambda{=}1$ & 57.8 / 16.3 & 55.1 / 30.8 & 57.1 / 35.6 &  &  &  \\
 & LwF $\lambda{=}10$ & 65.9 / 19.6 & 59.8 / 31.8 & 65.0 / 38.1 &  &  &  \\
 & LwF $\lambda{=}100$ & 71.4 / 16.8 & 71.2 / 29.9 & 72.4 / 38.4 &  &  &  \\
 & LwF $\lambda{=}1000$ & 73.7 / 15.9 & 74.4 / 19.7 & 75.3 / 22.2 &  &  &  \\
 & \textbf{Ours}, $\epsilon{=}1$ & 69.2 / 21.7 & 70.2 / 31.7 & 70.7 / 38.3 & $+3.8$ & $+1.6$ & $-0.1$ \\
 & \textbf{Ours}, $\epsilon{=}0.5$ & 72.8 / 19.8 & 73.1 / 24.2 & 74.0 / 34.3 & $+3.6$ & $+0.4$ & $+4.9$ \\
\midrule
YOLO11s & Frozen (iTFA) & 79.9 / 13.6 & 79.9 / 6.8 & 79.9 / 11.6 &  &  &  \\
 & LwF $\lambda{=}1$ & 65.7 / 22.1 & 62.8 / 37.5 & 64.1 / 42.4 &  &  &  \\
 & LwF $\lambda{=}10$ & 72.0 / 24.7 & 67.5 / 37.7 & 68.7 / 42.9 &  &  &  \\
 & LwF $\lambda{=}100$ & 76.8 / 23.8 & 76.0 / 31.6 & 76.1 / 40.9 &  &  &  \\
 & LwF $\lambda{=}1000$ & 79.3 / 21.5 & 79.1 / 22.9 & 79.5 / 36.6 &  &  &  \\
 & \textbf{Ours}, $\epsilon{=}1$ & 71.8 / 26.9 & 71.5 / 40.2 & 74.2 / 44.9 & $+2.2$ & $+5.3$ & $+3.5$ \\
 & \textbf{Ours}, $\epsilon{=}0.5$ & 77.6 / 30.1 & 77.6 / 38.4 & 78.2 / 41.8 & $+7.0$ & $+11.4$ & $+3.5$ \\
\midrule
YOLO11m & Frozen (iTFA) & 81.1 / 10.6 & 81.2 / 13.1 & 81.2 / 13.2 &  &  &  \\
 & LwF $\lambda{=}1$ & 67.8 / 16.5 & 64.9 / 31.0 & 67.0 / 37.5 &  &  &  \\
 & LwF $\lambda{=}10$ & 73.3 / 15.6 & 69.7 / 32.2 & 72.2 / 37.9 &  &  &  \\
 & LwF $\lambda{=}100$ & 78.4 / 14.7 & 78.2 / 30.2 & 78.5 / 38.2 &  &  &  \\
 & LwF $\lambda{=}1000$ & 80.5 / 26.6 & 80.7 / 28.3 & 80.7 / 40.9 &  &  &  \\
 & \textbf{Ours}, $\epsilon{=}1$ & 73.7 / 31.4 & 70.8 / 36.8 & 74.3 / 46.2 & $+4.8$ & $+4.8$ & $+5.2$ \\
 & \textbf{Ours}, $\epsilon{=}0.5$ & 75.5 / 32.7 & 78.0 / 35.3 & 79.0 / 46.7 & $+6.1$ & $+5.1$ & $+5.7$ \\
\midrule
YOLO11l & Frozen (iTFA) & 82.1 / 6.5 & 82.1 / 5.9 & 82.1 / 6.0 &  &  &  \\
 & LwF $\lambda{=}1$ & 65.6 / 13.0 & 63.6 / 35.8 & 64.3 / 35.4 &  &  &  \\
 & LwF $\lambda{=}10$ & 73.0 / 13.0 & 69.3 / 33.9 & 71.3 / 36.6 &  &  &  \\
 & LwF $\lambda{=}100$ & 78.8 / 17.3 & 78.9 / 34.2 & 79.8 / 37.6 &  &  &  \\
 & LwF $\lambda{=}1000$ & 81.9 / 20.0 & 81.9 / 32.4 & 81.7 / 38.4 &  &  &  \\
 & \textbf{Ours}, $\epsilon{=}1$ & 69.9 / 24.8 & 71.9 / 39.7 & 74.8 / 44.9 & $+4.9$ & $+4.8$ & $+6.5$ \\
 & \textbf{Ours}, $\epsilon{=}0.5$ & 73.6 / 23.4 & 78.7 / 41.6 & 80.8 / 43.9 & $+3.4$ & $+7.3$ & $+5.5$ \\
\midrule
YOLO11x & Frozen (iTFA) & 82.3 / 7.9 & 82.3 / 7.5 & 82.3 / 11.9 &  &  &  \\
 & LwF $\lambda{=}1$ & 65.8 / 15.4 & 61.8 / 29.6 & 63.0 / 36.5 &  &  &  \\
 & LwF $\lambda{=}10$ & 72.1 / 12.9 & 69.6 / 28.5 & 70.9 / 36.2 &  &  &  \\
 & LwF $\lambda{=}100$ & 79.7 / 14.4 & 78.1 / 32.0 & 79.3 / 36.6 &  &  &  \\
 & LwF $\lambda{=}1000$ & 82.1 / 22.5 & 81.7 / 31.2 & 81.8 / 39.3 &  &  &  \\
 & \textbf{Ours}, $\epsilon{=}1$ & 74.6 / 18.9 & 72.0 / 35.8 & 73.4 / 42.9 & $-3.5$ & $+3.8$ & $+3.6$ \\
 & \textbf{Ours}, $\epsilon{=}0.5$ & 76.0 / 20.0 & 79.7 / 39.1 & 81.3 / 44.2 & $-2.5$ & $+7.4$ & $+4.9$ \\
\bottomrule
\end{tabular}